\documentclass[10pt]{article} 
\usepackage[preprint]{tmlr}

\usepackage{amsmath,amsfonts,bm}

\def\eqref#1{equation~\ref{#1}}

\def\1{\bm{1}}

\def\va{{\bm{a}}}

\def\vh{{\bm{h}}}

\def\mA{{\bm{A}}}

\def\mD{{\bm{D}}}

\def\mH{{\bm{H}}}
\def\mI{{\bm{I}}}

\def\mW{{\bm{W}}}

\def\mZ{{\bm{Z}}}

\DeclareMathAlphabet{\mathsfit}{\encodingdefault}{\sfdefault}{m}{sl}
\SetMathAlphabet{\mathsfit}{bold}{\encodingdefault}{\sfdefault}{bx}{n}

\newcommand{\R}{\mathbb{R}}

\usepackage{hyperref}
\usepackage{url}

\usepackage{amssymb}
\usepackage{enumitem}
\usepackage{booktabs}						
\usepackage{multirow}						
\usepackage{amsfonts}						
\usepackage{graphicx}						
\usepackage{subcaption}	
\usepackage{duckuments}						

\usepackage{subcaption}   
\usepackage{xcolor}
\usepackage[section]{placeins} 
\usepackage{comment} 

\title{\centering GNNs: Interpolation at depth}

\author{%
  \begin{tabular*}{\textwidth}{@{\extracolsep{\fill}}llll@{}}
    \name Gabriel Ruge\thanks{Equal contribution.} &
    \name Mikkel Romvig Grøngård\footnotemark[1] &
    \name Martin Christoffersen &
    \name Morten Mørup \\
    \addr s214615@dtu.dk & \addr s214649@dtu.dk & \addr s190464@dtu.dk & \addr mmor@dtu.dk
  \end{tabular*}\\[1.5ex]
  \addr DTU Compute, Technical University of Denmark (DTU)}

\begin{document}

\maketitle
\begin{abstract} 

A surprising discovery of deep learning is that models can generalize better when they are overparameterized beyond the interpolation threshold, where they perfectly fit their training data. 
Deep graph neural networks (GNNs), by contrast, often fail to interpolate, making it difficult to study this regime through depth.
This failure is commonly attributed to oversmoothing or vanishing gradients, but their respective roles remain unclear.
We use \emph{interpolation} as a measure of trainability and systematically evaluate batch normalization and common oversmoothing mitigation strategies across three GNN architectures, seven datasets, and depths of up to 64 layers.
We find that deep GNNs interpolate most consistently when batch normalization is combined with an identity path (residual or mirrored skips), whereas strategies that alter propagation or the graph do not enable interpolation at depth.
Oversmoothing at initialization as measured by rank collapse is common for deep GNNs, but is usually undone early in training when gradients do not vanish.
Once a configuration interpolates, additional depth generally does not improve test accuracy for the considered datasets.
These results support viewing the difficulty of training deep GNNs as an optimization problem rather than as an unavoidable consequence of oversmoothing.

\end{abstract}
\section{Introduction}\label{sec:intro}
Graph Neural Networks (GNNs) have found increasing use in real-world applications. This includes estimated time of arrival (ETA) prediction in Google Maps \citep{Derrow_Pinion_2021}, predicting molecular properties \citep{WIEDER20201} and protein folding in chemistry \& biology \citep{desai2024review, hillis_life_2020,SHI2024100685}, and link prediction in social networks \citep{li_survey_2023}. Consequently, GNNs have attracted substantial attention in recent years and have matured through the many advancements in GNN architectures \citep{morris2019weisfeiler,velickovic2018graphattentionnetworks,ai_two-level_2024}, see also \citep{yuan2025surveygraphtransformersarchitectures, LU2025128761, Wu_2021, sanchez-lengeling_gentle_2021, gao2023surveygraphneuralnetworks, Cai2018, Zhou_2022} for surveys. However, research into their training, optimization, and generalization behavior remains underdeveloped compared to conventional Deep Learning.

GNNs can be seen as a natural extension of deep learning methods to relational data, also known as graphs. GNNs, however, differ from conventional deep learning in terms of \emph{oversmoothing} (OSM), a phenomenon describing how as the depth of GNNs increases, the node embeddings tend to collapse towards a 
low dimensional or even single-vector subspace~\citep{Oono2020, cai2020note, li2018deeperinsightsgraphconvolutional, demystify}. OSM thus leads to a loss of node separability and \textbf{potentially} a loss of discriminative power, depending on the nature of the feature collapse. This has been claimed to contribute to difficulties in training deep GNNs despite the fact that the increased depth provides a higher model capacity \citep{demystify, Oono2020,cai2020note,rusch_survey_2023, zhang2025rank}. Consequently, substantial research has focused on oversmoothing mitigation strategies.
This includes various variants of skip connections \citep{xu2021optimizationgraphneuralnetworks,huang_skipgnn_2020,sun2024how, rusch_survey_2023,jin2025oversmoothing}, random edge dropping~\citep{rong2020dropedge}, signed edges~\citep{wang2025signed}, graph-coupled oscillator networks~\citep{rusch2022graph} and curvature-based rewiring~\mbox{\citep{fesser2024afrc}}. 
A competing explanation attributes the difficulty of training deep GNNs to the optimization process. Deep GNNs suffer from vanishing gradients~\citep{bengio1994learning,glorot2010understanding,pascanu2013difficulty}, zero collapse and poor initialization, and the collapse of the forward representation may be a symptom rather than the cause~\citep{Epping2024, Park2025, Keriven2025, arroyo2025vanishing, peng2024beyond}. Consistent with this, training can itself undo oversmoothing present at initialization~\citep{yang2020revisiting}.
The two accounts make different predictions about which interventions should help and about which quantities should reveal a failure early, but they have rarely been compared on the same grid. 

\begin{figure}[t]
  \centering
  \includegraphics[width=0.75\textwidth]{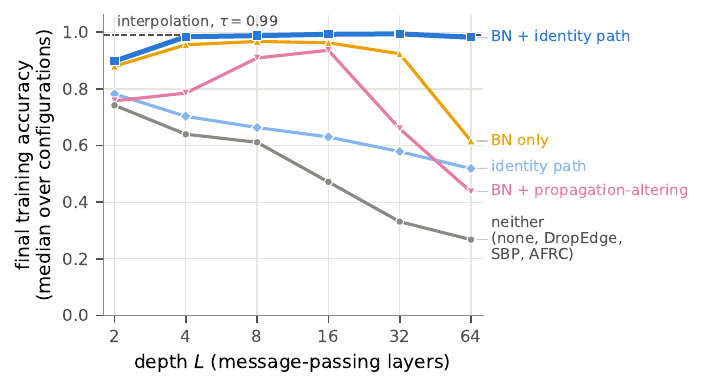}
  \caption{\textbf{Batch normalization combined with an identity path keeps deep GNNs trainable.} A simple summary figure to illustrate the main training accuracy patterns we observe. It shows the median final
  training accuracy against depth for five intervention groups, over configurations (dataset $\times$ architecture
  $\times$ strategy) on Amazon-ratings, ogbn-arxiv and Peptides-func with GraphConv, GCN and GAT.
  Identity path: Residual, mirrored skips or GraphCON. Propagation-altering: DropEdge, SBP or AFRC. Neither: no
  intervention or a propagation-altering one without BN.}
  \label{fig:summary_rq1}
\end{figure}

The optimization account would prescribe normalization layers and identity paths, two standard deep learning tools that make deep neural networks trainable~\citep{he2016deep,ioffe2015batch,ba2016layernormalization,de2020batchnormalizationbiasesresidual}. In GNNs, however, their combination is used inconsistently and is rarely identified as what decides trainability at depth. The canonical node-classification architectures were introduced without normalization layers~\citep{kipf2017semisupervisedclassificationgraphconvolutional,velickovic2018graphattentionnetworks,hamilton_inductive_2017,gasteiger_predict_2018}. By contrast benchmark suites and graph-level models routinely pair normalization with residual connections~\citep{dwivedi_benchmarking_nodate,li2020deepergcn,luo2025classicgraph}, and node-level benchmarks often tune the choice per dataset~\citep{platonov2023critical,luo2024classic}. Methods aimed at training deep GNNS typically adopt one or both tools: DeeperGCN combines them~\citep{li2020deepergcn}, GCNII relies on initial residual connections and identity mappings~\citep{chen2020gcnii}, and PairNorm adapts normalization to counter oversmoothing~\citep{zhao2020pairnorm}. 
Removing either one causes large drops in test performance on most datasets~\citep{luo2025classicgraph}, and it has been theoretically established  that each can prevent complete collapse of the representation~\citep{scholkemper2025residual}.

What has not been measured systematically is how these training interventions, alone and combined, determine whether a deep GNN fits its training data, particularly in the context of interpolation.

The question of what inhibits the training of GNNs matters beyond just trainability. In deep learning more broadly, models that are overparameterized beyond the \emph{interpolation threshold}, where they perfectly fit their training data, often generalize better~\citep{belkin_reconciling_2019,nakkiran_deep_2019}. For GNNs, only limited gains from added capacity have been reported~\citep{chen2022bagtrickstrainingdeeper}, commonly attributed to OSM preventing deep models from fitting their training data and thus from entering the overparameterized regime at all~\citep{Oono2020,shi2024homophily}. Whether depth beyond the interpolation threshold helps GNNs can only be tested once deep GNNs interpolate.

We therefore consider interpolation directly. Rather than presuppose a mechanism, we treat interpolation as an outcome-level, label-aware measure of trainability, and ask:
\begin{enumerate}[leftmargin=1cm, label= RQ\arabic*:,start=1]
    \item \textit{Under a common training paradigm, which training interventions enable GNNs to interpolate their training data at depth?}
     \item \textit{How do representation collapse metrics and signal-propagation metrics relate to whether a deep GNN interpolates?}
     \item \textit{Given that a configuration interpolates, how does additional depth at fixed width affect test performance?}     
\end{enumerate}

To answer these three questions, we train GraphConv, GCN and GAT models at depths 2 to 64 on seven node- and graph-level datasets, and compare five established OSM mitigation strategies (Residual, DropEdge, SBP, GraphCON and AFRC rewiring) and mirrored skips, an exploratory skip-connection variant of our own, with and without batch normalization~\citep{ioffe2015batch}. All models share one training recipe resembling standard deep-learning practice, so that differences in outcome can be attributed to the interventions rather than to per-configuration tuning. Alongside effective rank and four further established representation-collapse metrics, we log per-layer gradient norms from initialization, which lets us relate the outcome of training to both the forward and the backward signal.

The code is available at \url{https://github.com/Dolphus2/deep-gnn-trainability}.

\section{Method}

We study deep GNNs of the form encoder $\to$ $L$ message-passing layers $\to$ decoder, trained under one fixed training paradigm (Section~\ref{sec:setup}). This section defines the outcome we measure (interpolation), the two families of diagnostics we relate it to (representation-collapse metrics and signal-propagation metrics), and the interventions we compare.

\subsection{Interpolation as an outcome-level measure of trainability}\label{sec:interpolation}

A model \emph{interpolates} when it fits its training data. In the deep learning literature, crossing this interpolation threshold marks the entry into the overparameterized regime~\citep{belkin_reconciling_2019,nakkiran_deep_2019}. For the purposes of this study, we say that a configuration (dataset, architecture, intervention, depth) interpolates when its seed mean final training accuracy is greater than $\tau = 0.99$. 
We use $\tau=0.99$ rather than $1$ to tolerate a small number of mislabeled or duplicated nodes, and we report the sensitivity of choices of $\tau\in[0.95,1]$ in (Appendix~\ref{app:tau}). Interpolation is a statement about optimization on the training set and says nothing about a configuration's test performance.

\subsection{Oversmoothing} \label{sec:GNN_oversmoothing}

\begin{figure}[t!]
    \centering
    \includegraphics[width=1\linewidth]{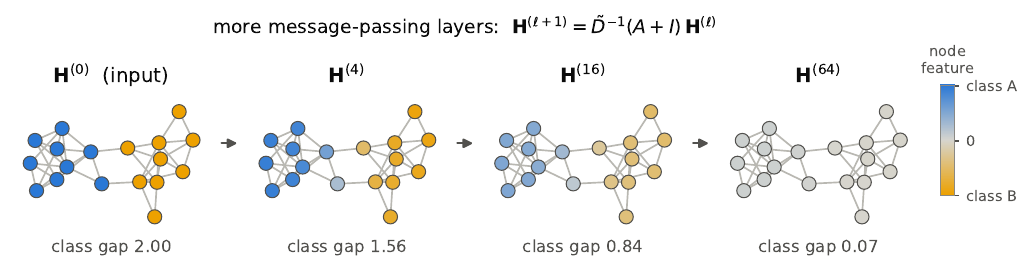}
    \caption{Simple illustration of oversmoothing. As depth increases, node representations converge towards a low dimensional subspace.}
    \label{fig:OSM}
\end{figure}

\textbf{Oversmoothing} refers to the phenomenon of how, as we stack more message-passing layers in a GNN, node representations converge, eventually collapsing towards a low dimensional~\citep{Oono2020} or even single vector subspace~\citep{cai2020note, li2018deeperinsightsgraphconvolutional}. 

Borrowing the definition from~\citep{demystify}, formally, let $\mH^\ell \in \mathbb{R}^{n\times d}$ be the matrix of node representations (also called embeddings) after $\ell$ message-passing layers in a GNN, where $n$ is the number of nodes and $d$ is the hidden dimension. Consider a similarity (or separation) function $\pi\colon \mathcal{H} \to \mathbb{R}$, where $\mathcal{H} = \mathbb{R}^{n\times d}$ is the space of all possible representation matrices. We say that a GNN experiences OSM if
\begin{equation}
\lim_{\ell \to \infty} \pi(\mH^\ell) \;=\; c.   
\end{equation}
where $c$ is some constant indicating a collapse of representations. Deviation metrics (e.g., Dirichlet Energy~\citep{cai2020note}, MAD~\citep{chen_measuring_2020}) and subspace-collapse criteria~\citep{Oono2020, huang_how_2024, roth2023rank} all measure the same intuition: as depth increases, node representations shrink toward a nearly constant subspace or degree-proportional vectors. 

As for why oversmoothing occurs, one can think of message-passing layers as performing repeated averaging over the graph thus removing high frequency information. Under simplifying assumptions, ~\cite{li2018deeperinsightsgraphconvolutional} showed that neighborhood aggregation is equivalent to repeated Laplacian smoothing, and subsequent studies~\cite{Giraldo_2023, maskey2023fractionalgraphlaplacianapproach, fu2024implicitgraphneuraldiffusion} extend this to implicit diffusion models and fractional Laplacians. However, training and common interventions can counteract the collapse~\citep{Epping2024,keriven2022littlemuchtheoreticalanalysis, yang2020revisiting}, and recent work relates the difficulty of training deep GNNs to the backward pass instead, pointing to vanishing gradients, zero collapse, and initialization~\citep{park2025fallacy,Park2025,Keriven2025}.

The presence of OSM need not reduce performance. If representations collapse along label boundaries, then class separability is preserved~\cite{demystify}. Understanding how OSM relates to GNN training and when to apply OSM mitigation strategies is of significant practical interest. 

\subsection{Representation-collapse metrics}\label{sec:collapse_metrics}

Our main metric is the effective rank, reflecting that OSM collapses representations towards low dimensional subspaces~\citep{Oono2020,cai2020note, li2018deeperinsightsgraphconvolutional}. 
For completeness, we also consider four other established OSM metrics: dirichlet energy, mean average distance (MAD), zero fraction and feature norm, defined in Appendix~\ref{app:collapse_metrics}.

\textbf{Effective rank}~\citep{royvetterli2007} measures the dimensionality of the representation as the exponential of the Shannon entropy of the normalized singular values $\sigma_k$ of $\mH$:
\begin{equation}
  \mathrm{erank}(\mH)=\exp\Bigl(-\sum_k p_k\log p_k\Bigr),\qquad p_k=\frac{\sigma_k}{\sum_j\sigma_j}.
\end{equation}
It is a continuous approximation of the discrete rank. Values range from $1$, rank collapse with all embeddings on one line, to full rank with uniformly distributed singular values. Effective rank has the nice property of being scale invariant, eigen-space invariant and capable of tracking gradual rank collapse of the embedding matrix even in shallow networks without requiring exact convergence to rank 1. It is considered more reliable than classical OSM metrics that lack these properties~\citep{zhang2025rank,roth2023rank}. 

\subsection{Signal-propagation metrics}\label{sec:signal_metrics}

Collapse metrics describe the forward signal. Whether a deep network can be trained also depends on the backward signal. We log the gradient norm of every message-passing layer every 100 optimizer steps, starting at the initial weights. Our main signal-propagation metric is the \textbf{gradient ratio at initialization},
\begin{equation}
  g_0 \;=\; \log_{10}\frac{\lVert\nabla_{\mW^{(1)}}\mathcal{L}\rVert_2}{\lVert\nabla_{\mW^{(L)}}\mathcal{L}\rVert_2}\Bigg|_{t=0},
\end{equation}
i.e., the ratio of the gradient norm of the first (input-side) to the last message-passing layer at the first optimizer step. It is a simple analogue of the gradient scale coefficient considered in \citep{philipp2018exploding}, and it measures how much of the training signal reaches the bottom of the network before any learning has taken place. We call a run \emph{vanishing} if $g_0<-2$, \emph{balanced} if $g_0\in[-2,2]$ and \emph{exploding} if $g_0>2$ (see Appendix \ref{app:g0}). In addition, we record the per-layer gradient profile over training, the epoch at which training accuracy first reaches $\tau$, and the effective rank over training, which lets us separate collapse that is present at initialization from collapse that develops or disappears during training.

\subsection{Training interventions and oversmoothing mitigation strategies}\label{sec:interventions}

We introduce the six \emph{oversmoothing mitigation strategies} we consider along with batch normalization. 
Each layer first computes
\begin{equation}\label{eq:layer}
  \tilde{\mH}^{(\ell+1)}=\sigma\bigl(\mathrm{MP}^{(\ell)}(\mH^{(\ell)})\bigr),
\end{equation}
where $\mathrm{MP}$ is a GraphConv, GCN or GAT layer and $\sigma$ is ReLU (followed by dropout when $p>0$). A strategy then maps $\tilde{\mH}^{(\ell+1)}$ and the layer input $\mH^{(\ell)}$ to the layer output $\mH^{(\ell+1)}$. Without any strategy, $\mH^{(\ell+1)}=\tilde{\mH}^{(\ell+1)}$.

\subsection{Normalization}\label{sec:normalization}

Normalization techniques stabilize the training of GNNs by mitigating \textit{internal covariate shift}, where training causes changes in the distribution of node embeddings across layers. This helps induce stable gradient flow and enables training deep neural networks.
Batch normalization (BN)~\citep{ioffe2015batch} and Layer Normalization~\citep{ba2016layernormalization} are both commonly used for GNNs. In this study, we use BN applied after the activation function. 
\begin{equation}
  \mathrm{BN}(\tilde{\mH})_{ic}=\gamma_c\,\frac{\tilde{\mH}_{ic}-\mu_c}{\sqrt{\sigma_c^2+\epsilon}}+\beta_c,\qquad \mH^{(\ell+1)}=\mathrm{BN}\bigl(\tilde{\mH}^{(\ell+1)}\bigr),
\end{equation}
Transductive node-classification datasets are trained full-batch, so the batch is the whole graph. In combination with a given mitigation strategy, BN is applied first and the strategy acts on the normalized output, for example
\begin{equation}
  \mH^{(\ell+1)}=\mathrm{BN}\bigl(\tilde{\mH}^{(\ell+1)}\bigr)+\mH^{(\ell)} \qquad\text{(BN+Residual)}.
\end{equation}

Following \citet{jin2025oversmoothing}, the six OSM strategies considered represent distinct mechanisms as described below.

\begin{figure}[t]
   \centering
    \includegraphics[width=1\linewidth]{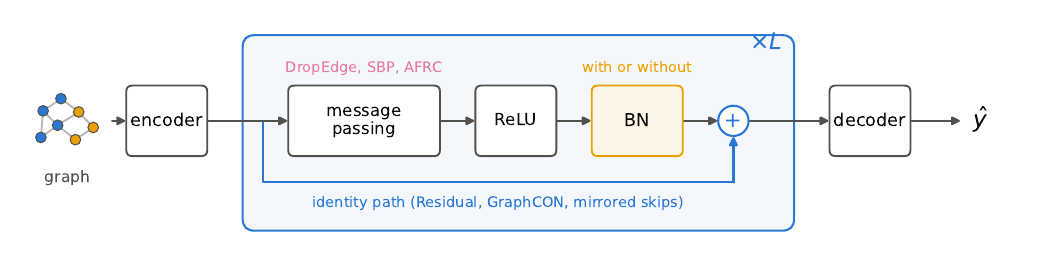}
    \caption{\textbf{The model pipeline.} The trained models are of the form: encoder $\to$ $L$ message-passing layers $\to$ decoder with OSM mitigation strategies applied to all message passing layers.}
    \label{fig:model_diagram}
\end{figure}

\textbf{1. Residual connections}~\citep{he2016deep,xu2021optimizationgraphneuralnetworks}, also called \textbf{skip connections}, add the layer input to the layer output:
\begin{equation}
  \mH^{(\ell+1)}=\tilde{\mH}^{(\ell+1)}+\mH^{(\ell)}.
\end{equation}
Every layer then only needs to learn a correction to its input, and the identity path carries the signal and the gradient past each layer.

\textbf{2. Mirrored skips.} Our own variant of residual connections. We add long skips in a U-Net-like layout~\citep{ronneberger2015unet}, without pooling. For $k=1,\dots,\lfloor L/2\rfloor$, the output of layer $k$ is added to the output of layer $L+1-k$:
\begin{equation}
  \mH^{(L+1-k)}=\tilde{\mH}^{(L+1-k)}+\mH^{(k)},\qquad k=1,\dots,\lfloor L/2\rfloor .
\end{equation}
and all other layers are left unchanged. Unlike residual connections, the skips are long and each spans a different number of layers. We include it to test whether the effect of an identity path depends on its exact form.

\textbf{3. DropEdge}~\citep{rong2020dropedge} removes edges at random during training. At every training step it samples one mask that all layers share:
\begin{equation}
  E^{(t)}=\{e\in E : m_e^{(t)}=1\},\qquad m_e^{(t)}\sim\mathrm{Bernoulli}(1-q),\quad q=0.5 .
\end{equation}
The full graph is used at inference. Sparser propagation slows the mixing of node representations and acts as data augmentation.

\textbf{4. Structurally balanced propagation (SBP)}~\citep{wang2025signed} adds a propagation step over a signed graph:
\begin{equation}
  \mH^{(\ell+1)}=(1-\lambda)\,\tilde{\mH}^{(\ell+1)}+\lambda\,\hat{\mA}_s\tilde{\mH}^{(\ell+1)},\qquad \lambda=0.5 .
\end{equation}
The degree-normalized signed adjacency $\hat{\mA}_s$ is negative on edges with below-average feature similarity and, between two training nodes, is signed by label agreement. Negative edges push representations apart, so SBP counteracts smoothing directly, and it uses training labels in the forward pass.

\textbf{5. GraphCON}~\citep{rusch2022graph} treats the layers as time steps of a system of damped coupled oscillators. A velocity $\mZ$ is carried across layers and updated by one implicit--explicit step:
\begin{equation}
  \mZ^{(\ell+1)}=\frac{\mZ^{(\ell)}+\Delta t\,\bigl(\tilde{\mH}^{(\ell+1)}-\gamma\,\mH^{(\ell)}\bigr)}{1+\Delta t\,\alpha},\qquad
  \mH^{(\ell+1)}=\mH^{(\ell)}+\Delta t\,\mZ^{(\ell+1)},
\end{equation}
with $\mZ^{(0)}=\mathbf{0}$ and $\Delta t=\alpha=\gamma=1$. The position update contains an identity path, and \citet{rusch2022graph} show that the oscillator dynamics keep the Dirichlet energy from vanishing with depth.

\textbf{6. AFRC rewiring}~\citep{fesser2024afrc} edits the graph once before training using the augmented Forman--Ricci curvature~\citep{forman2003bochner} of each edge:
\begin{equation}
  \mathcal{AF}_3(u,v)=4-\deg(u)-\deg(v)+3\,\lvert\mathcal{N}(u)\cap\mathcal{N}(v)\rvert .
\end{equation}
Negatively curved edges mark bottlenecks and positively curved edges dense regions. AFRC preprocesses the graph by, for $n$ iterations, adding the $h$ most negatively curved edges and removing the $l$ most positive curved ones. By adding edges at information flow bottlenecks and deleting the edges that render neighborhoods indistinguishable, AFRC targets the structural source of oversmoothing rather than compensating for it in the forward pass. In our experiments, we set $n = 20$, $h = l = 1$. We report results for $h$ and $l$ chosen according to the heuristic proposed in~\citep{fesser2024afrc} in Appendix \ref{app:afrc}. 

Residual and GraphCON carry an identity path from layer input to layer output, and mirrored skips carry long identity paths between mirrored layers. We refer to these three as \emph{identity-path} strategies, and to DropEdge, SBP and AFRC as \emph{propagation-altering} strategies. Every strategy is run with and without BN.

\section{Experimental Setup}\label{sec:setup}

\begin{table}[t]
  \centering
  \small
  \setlength{\tabcolsep}{4pt}
  \caption{\textbf{Datasets.} $h_\mathrm{e}$: edge homophily, $h_\mathrm{a}$: adjusted homophily~\citep{platonov2023critical}. \emph{Edges} counts undirected edges and \emph{Deg.}\ is $2|E|/|V|$. $^{\dagger}$10-way multilabel classification, statistics are per-graph averages. $^{*}$Chameleon is stored directed with self-loops and \emph{Edges} counts \texttt{edge\_index} entries and \emph{Deg.}\ is their number per node.}
  \label{tab:datasets}
  \begin{tabular}{llrrrrrrrr}
    \toprule
    Dataset & Type & \#Graphs & Nodes & Edges & Feat. & Cls. & Deg. & $h_\mathrm{e}$ & $h_\mathrm{a}$ \\
    \midrule
    \multicolumn{10}{l}{\emph{Node classification (transductive, full-batch)}} \\
    Amazon-ratings     & Co-purchase     & 1 & 24{,}492  & 93{,}050           & 300   & 5  & 7.60  & 0.38 & 0.14 \\
    ogbn-arxiv         & Citation        & 1 & 169{,}343 & 1{,}157{,}799      & 128   & 40 & 13.67 & 0.65 & 0.59 \\
    Chameleon          & Wikipedia       & 1 & 2{,}277   & 36{,}101$^{*}$     & 2{,}325 & 5 & 15.85 & 0.26 & 0.03 \\
    PubMed             & Citation        & 1 & 19{,}717  & 44{,}324           & 500   & 3  & 4.50  & 0.80 & 0.69 \\
    Roman-empire       & Word dependency & 1 & 22{,}662  & 32{,}927           & 300   & 18 & 2.91  & 0.05 & $-0.05$ \\
    Chameleon-filtered & Wikipedia       & 1 & 890       & 8{,}854            & 2{,}325 & 5 & 19.90 & 0.24 & 0.03 \\
    \addlinespace
    \multicolumn{10}{l}{\emph{Graph property prediction (inductive, mini-batch)}} \\
    Peptides-func      & Molecular       & 15{,}535 & 150.9 & 153.7 & 9 & 10$^{\dagger}$ & 2.04 & -- & -- \\
    \bottomrule
  \end{tabular}
\end{table}

\textbf{Grid.} For every dataset we train three message-passing architectures, GraphConv~\citep{morris2019weisfeiler}, GCN~\citep{kipf2017semisupervisedclassificationgraphconvolutional} and GAT~\citep{velickovic2018graphattentionnetworks} with a single attention head, at depths $L\in\{2,4,8,16,32,64\}$ and constant width $128$. We compare 14 intervention settings: a baseline without intervention, the six OSM strategies of Section~\ref{sec:interventions} with and without BN, and BN alone. Each configuration is trained with three seeds. In total the analysis covers 5{,}292 runs considering 1{,}764 configurations (dataset $\times$ architecture $\times$ intervention $\times$ depth). 8 of the 14 intervention settings were run with dropout ($p=0.5$) for a total of 3{,}024 runs reported in Appendix~\ref{app:dropout}.

\textbf{Common training paradigm.} All runs share the same training recipe rather than having individually tuned hyperparameters to keep the number of runs manageable and the runs comparable. This shared recipe was chosen to resemble standard deep-learning practice and uses a linear encoder and decoder with He initialization~\citep{he2015delving} around a message-passing stack with default PyTorch Geometric initialization, AdamW~\citep{loshchilov2019decoupled} without weight decay, a cosine learning-rate schedule with 5\% linear warm-up that decays to zero, cross-entropy loss and bf16 mixed precision. The peak learning rate is set once per dataset ($10^{-2}$ for PubMed and ogbn-arxiv, $10^{-3}$ otherwise) (see learning rate sweep in Appendix \ref{app:lr-sensitivity}). Node-classification models are trained full-batch (the whole graph in one batch) for 2{,}000 epochs. Peptides-func is trained for 100 epochs with mini-batches of 128 graphs and mean-pooling readout. 

\textbf{Datasets.} Table~\ref{tab:datasets} lists the datasets. The main text focuses on three that span scale, homophily and task type: Amazon-ratings~\citep{platonov2023critical} (heterophilous co-purchase graph, 24k nodes), ogbn-arxiv~\citep{hu2020ogb} (homophilous citation graph, 169k nodes) and Peptides-func~\citep{dwivedi2022lrgb} (graph-level multilabel prediction on 15k molecular graphs). 
For Peptides-func, we report the canonical metric average precision (AP) rather than accuracy, which summarizes the trade-off between precision and recall. Chameleon~\citep{rozemberczki2021multi}, PubMed~\citep{sen2008collective} with the Planetoid split~\citep{yang2016revisiting} and Roman-empire~\citep{platonov2023critical} complement them with results and analysis in the appendix.

\section{Results}\label{sec:results}

\begin{figure}[t]
  \centering
  \includegraphics[width=\linewidth]{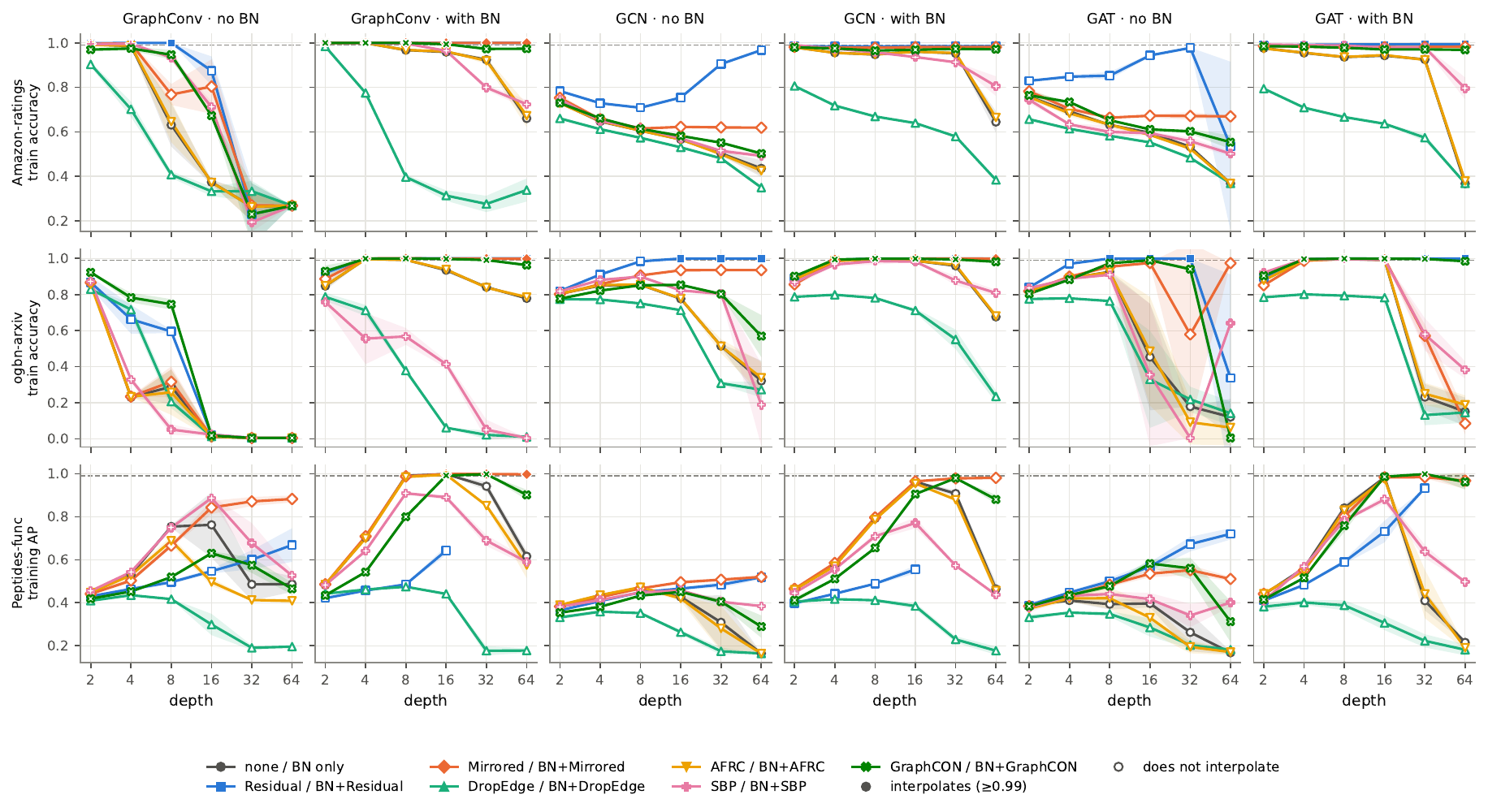}
  \caption{\textbf{Final training accuracy against depth} for main datasets. Columns pair each architecture without and with BN. Filled markers mean the configuration interpolates and bands are $\pm1$ s.d.\ over 3 seeds. The deepest interpolating depth of every configuration on all datasets is summarized in Figure~\ref{fig:app-frontier} (Appendix~\ref{app:rq1}). Peptides-func is reported with average precision (AP) and missing BN + Residual AP values are due to non-finite outputs making ordering and therefore AP undefined.}
  \label{fig:train-focus}
  
\end{figure}

\subsection{RQ1: Which interventions enable deep GNNs to interpolate?}\label{sec:rq1}

\textbf{Deep GNNs most consistently interpolate when BN is combined with an identity path (Residual, Mirrored, GraphCON).}
Figure \ref{fig:train-focus} shows the training accuracy curves of models for increasing depth and Figure \ref{fig:app-frontier} summarizes them for readability. Without BN, the training accuracy of most configurations degrades as depth increases. At depth 64 training accuracy falls far below $\tau$ for nearly every strategy without BN, and no propagation-altering strategy (DropEdge, SBP, AFRC) interpolates beyond depth 4 on any of the main datasets. The exception to buck the trend is residual connections, where the training accuracy improves with depth on peptides-func and on Amazon-ratings and ogbn-arxiv with GCN and GAT, with the exception of depth 64. 
For Amazon-ratings, shallow models of two layers are fully sufficient to perfectly fit the dataset, but deep models appear to loose this capability unless trained with BN and an OSM mitigation strategy that contains an identity path. These models are overspecified in terms of their parameters and so the issue must be either structural as a consequence of the many message passing layers, or related to optimization dynamics.

\textbf{For some datasets interpolation can only be achieved at depth.} For the fixed width of d=128 no configuration interpolates at depth 2 on ogbn-arxiv (training accuracy 0.74–0.93), and the shallowest interpolating depth is 4. On Peptides-func it is 8. For these datasets, the overparameterized regime is only reachable with interventions that keep deeper models trainable.

\textbf{Propagation-altering strategies do not facilitate interpolation at depth.} In our setup, DropEdge, SBP and AFRC both with and without BN do not exhibit a statistically significant increase in training accuracy over the none and BN baselines. In fact, they frequently exhibit lower training accuracy. SBP uses training labels in its signed adjacency, which should make fitting easier, yet it does not enable interpolation at depth either. 
These strategies do sometimes bring gains on the evaluation and test performance as seen in figure \ref{fig:app-test-focus} and appendix \ref{app:rq3}. The low training accuracy of propagation-altering strategies seems to imply that the main hurdles to achieving high training accuracy are not structural.

\subsection{RQ2: How do collapse and signal-propagation metrics relate to interpolation?}\label{sec:rq2}

\begin{figure}[t]
  \centering
  \includegraphics[width=0.82\linewidth]{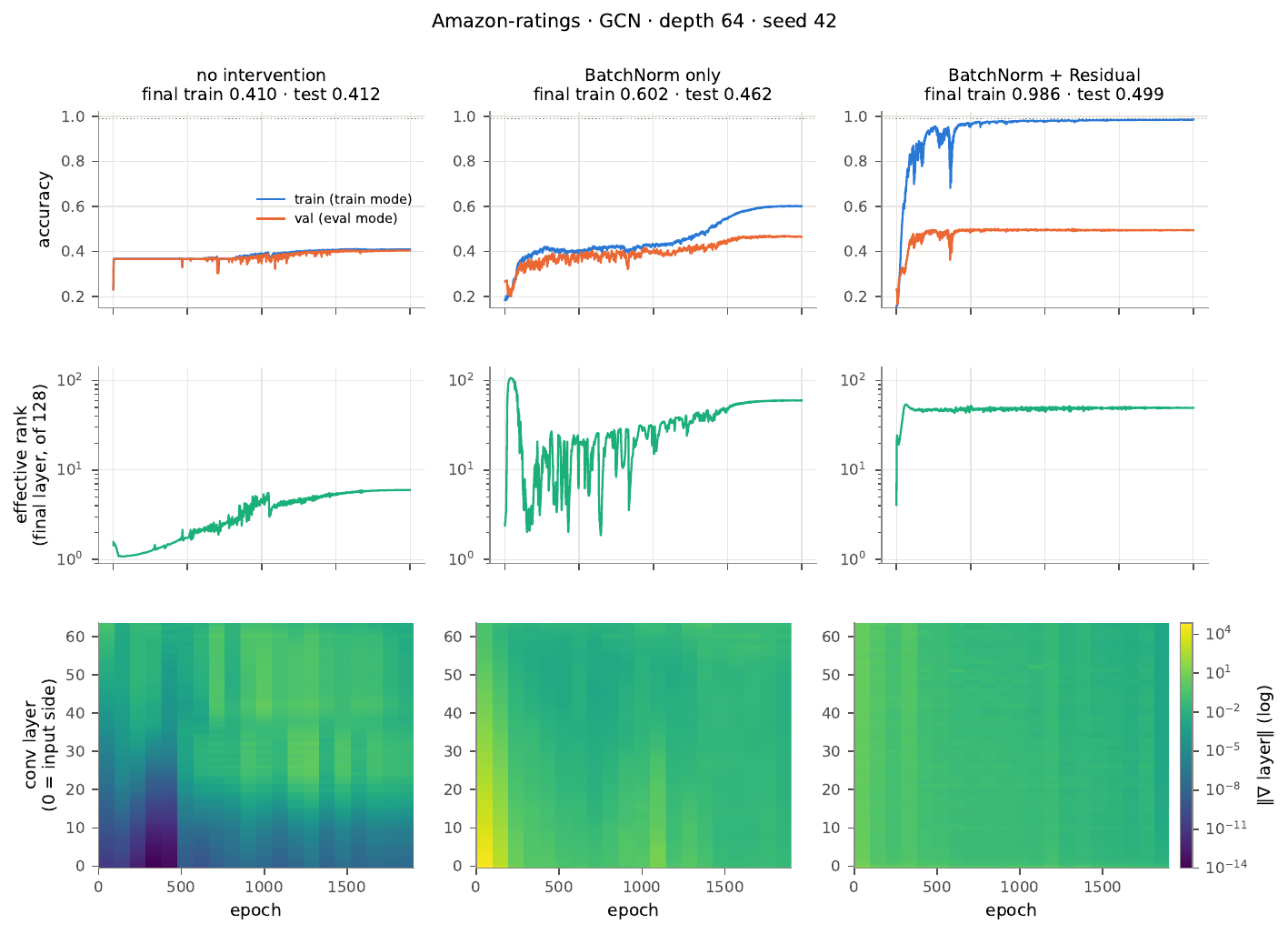}
  \caption{\textbf{Training dynamics.} Visualization of three interventions applied to one configuration: Amazon-ratings, GCN, depth 64, one seed. Top: training accuracy (training mode) and validation accuracy. Middle: effective rank of the final-layer embedding. Bottom: gradient norm of every layer over training (log colour scale, shared across panels. Layer 0 is the input side). Without intervention, the input-side layers receive gradients below $10^{-10}$ for $\sim$400 epochs while the model sits on the majority-class plateau with rank $\approx1$. With BN alone, input-side gradients are $10^{5}\times$ larger than output-side gradients at initialization, and the rank oscillates for $\sim$1{,}000 epochs. With BN+Residual, gradients are balanced, the rank recovers within a few epochs and the model fits.}
  \label{fig:story}
\end{figure}

\textbf{Interpolating runs generally have balanced gradient flow.}
We ask the question of whether representation-collapse metrics track training accuracy.
A high positive correlation could indicate that OSM is preventing fitting. We find, however, that although we observe spearman correlation between final-epoch effective rank and training accuracy, this correlation mainly identifies the intervention family (figure \ref{tab:app-diagnostics}), and within BN + identity, the family that consistently interpolates, the correlation largely disappears. Looking at the effective rank and the gradient ratio at initialization $g_0$ during training tells a different story.
Figure~\ref{fig:story} shows the pattern we find across the grid on a single example. All three models begin with a collapsed final representation (effective rank $\leq3$). They differ in whether the training signal reaches the lower layers, and only the model with balanced gradients fits. Figure~\ref{fig:gradinit} shows $g_0$ for every configuration on the main datasets. The interventions broadly fall into three regimes. Without BN, GCN and GAT gradients at depth 64 vanish towards the input for every strategy except Residual and Mirrored, typically by 5 to 12 orders of magnitude. With BN and no identity path, gradients instead grow towards the input with depth, as mean-field theory of BN predicts~\citep{yang2019meanfield}. With BN and an identity path they generally stay balanced (Table \ref{tab:gradregimes}). 
These regimes broadly line up with whether runs interpolate. For depth $\geq16$, among 212 vanishing gradient runs 0\% interpolate, among 280 exploding runs 6\% do and among 518 balanced runs 25\% do (Table \ref{tab:gradinterpolation}). 
This suggests that configurations capable of interpolating facilitate stable gradient flow.

\begin{figure}[t]
  \centering
  \includegraphics[width=\linewidth]{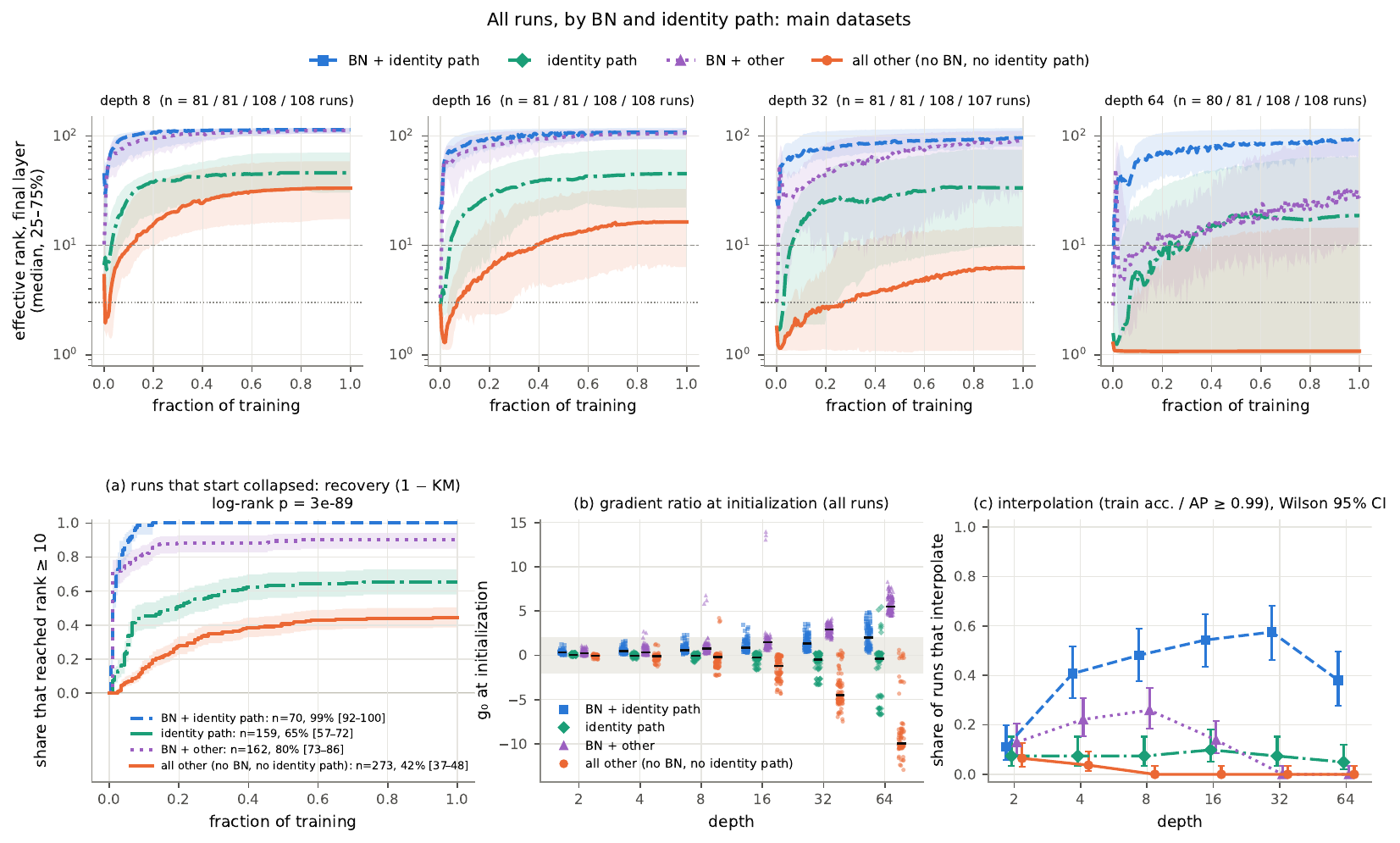}
  \caption{\textbf{Rank collapse of runs by BN and identity path}, main datasets. Top: effective rank of the final-layer embedding over training at depths 8--64 (median, shaded 25--75\%). Dotted line: rank 3 (collapsed); dashed line: rank 10, our recovery criterion. (a) Runs that start collapsed: share that has recovered a rank $\geq10$ over training (1 $-$ Kaplan--Meier), with log-rank test. (b) Gradient ratio $g_0$ at initialization per run; black bars: medians; shaded band: balanced regime $[-2,2]$. (c) Share of runs that interpolate (training accuracy $\geq0.99$), with Wilson 95\% CIs.}
  \label{fig:transient-four}
\end{figure}

\textbf{Rank collapse at initialization is common, and transient when gradients flow.} Of the 1{,}285 main-dataset runs at depth $\geq8$ that remain finite, 668 (52\%) are initialized with an effective rank $\leq3$, and the rate and degree of rank collapse increase with depth as classical OSM theory predicts for deep message passing with random weights (Figure \ref{fig:app-init-collapse}). Figure~\ref{fig:transient-four} then shows what happens next. Deep BN + Residual runs all recover their effective rank, and recovery is fast, at a median of 0.2\% of training. Among deep interpolating runs, 29\% start collapsed, the majority of them being on ogbn-arxiv. Collapse at initialization therefore does not prevent interpolation. 
Nor does rank recovery ensure it. Runs without BN and with balanced gradients recover an effective rank above 10 in 84\% of cases but interpolate in only 7\%. However, as seen in figure~\ref{fig:transient-four}, these runs tend to recover their rank slowly and only partially.
At depth 64, BN without an identity path often recover a high effective rank as in figure~\ref{fig:story}, but the rank oscillates during training and no run interpolates.
Instead, what separates fits from failures in our grid appears to be normalization, especially combined with an identity path (simple \{BN, identity path\} class labels achieve an AUC of 0.92 for predicting whether a run will interpolate as seen in table~\ref{tab:app-diagnostics}), and those interventions often imply balanced gradient flow and swift rank recovery. 

\subsection{RQ3: Given interpolation, does additional depth improve test performance?}\label{sec:rq3}

\begin{figure}[!htb]
  \centering
  \includegraphics[width=\linewidth]{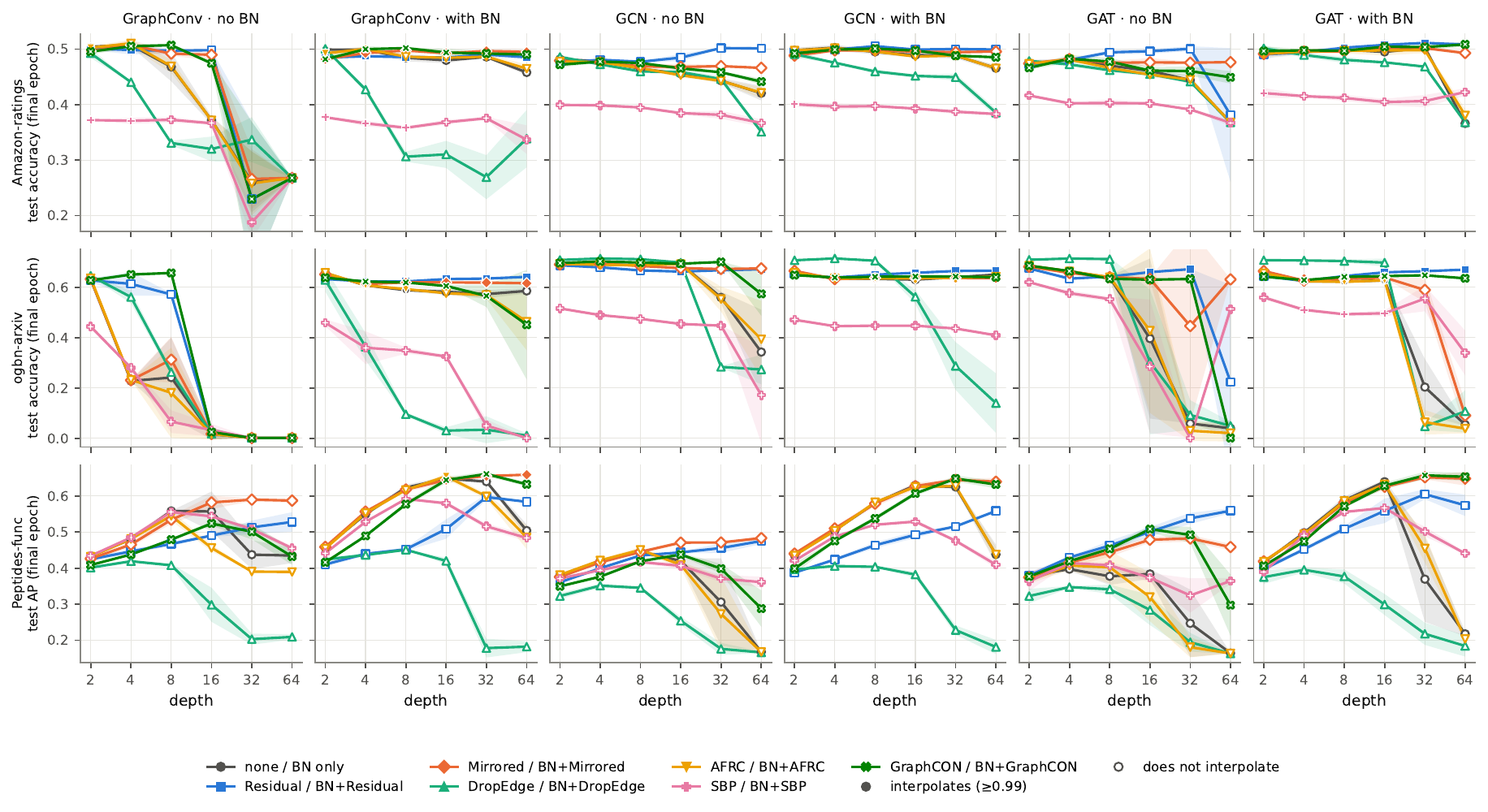}
  \caption{\textbf{Final-epoch test accuracy against depth}, main datasets. Filled markers: the configuration interpolates. Layout as in Figure~\ref{fig:train-focus}. Peptides-func is reported with average precision (AP).}
  \label{fig:app-test-focus}
\end{figure}

\textbf{Depth beyond the interpolation threshold has close to no effect on test accuracy.} For every configuration that interpolates at two or more depths, we compare test accuracy at its deepest and its shallowest interpolating depth. On the main datasets the median change is $+0.004$ (30 configurations, 33\% negative), and none of the three datasets show a significant change. In our setup, depth beyond the interpolation threshold therefore has close to no effect on test accuracy: it neither helps nor hurts. For most configurations the threshold is already at depth 2 (122 of 149), so the comparison mostly concerns depth added to a model that already interpolates.
On the supplementary datasets, depth beyond the threshold does not improve test accuracy either. The median change is close to zero on Chameleon and Chameleon-filtered and negative on PubMed and Roman-empire (Table~\ref{tab:app-rq3}, Appendix~\ref{app:rq3}).
\section{Discussion}\label{sec:discussion}

Our work adds to evidence that GNN training failure may be better seen as an optimization issue rather than a structural issue of oversmoothing by message passing at depth. We point to three main observations. Firstly, the interventions that make deep GNNs interpolate, BN and an identity path, are the two standard tools for conditioning the optimization of deep networks~\citep{he2016deep,ioffe2015batch,de2020batchnormalizationbiasesresidual}, while the strategies designed to change propagation (DropEdge, SBP, AFRC) do not enable interpolation, with or without BN. 
Secondly, the training accuracy of different intervention families is closely related to the gradient ratio at initialization $g_0$ and thirdly, rank collapse of the final representation is common at initialization and is undone early during training when gradients flow~\citep{yang2020revisiting, park2025fallacy}. Rank collapse itself therefore cannot be what is preventing fitting.
For these reasons, optimization difficulty is the more parsimonious explanation of the training failures we observe. 
This agrees with recent arguments that deep GNNs fail through vanishing gradients, backward oversmoothing and zero collapse rather than through forward smoothing alone~\citep{park2025fallacy,Park2025,Keriven2025}, and it extends them in two ways: the failure appears as gradient \emph{explosion} rather than as vanishing gradients when BN is used without an identity path, as mean-field theory predicts~\citep{yang2019meanfield}, and the relevant quantity (gradient ratio) can be measured at the first step. 
Interestingly, since many node-classification baselines omit BN, some of the depth failures reported in the literature may reflect optimization failures rather than limitations of message passing itself~\citep{park2025fallacy,kipf2017semisupervisedclassificationgraphconvolutional,velickovic2018graphattentionnetworks,hamilton_inductive_2017,gasteiger_predict_2018}.

Although effective rank in our setup correlates with final training accuracy, we found that the association is mostly between intervention families. Within the family that consistently interpolates the correlation disappears (Appendix~\ref{app:rq2}). Only non scale-invariant collapse metrics show modest correlation within that family, mainly driven by feature scale. Final-epoch collapse metrics therefore describe the family a model belongs to and are partly consequences of fitting rather than causes of it. 
We ourselves began this study with the common misconception that oversmoothing and the ability to fit the training data were intimately related~\citep{demystify}. Instead, we find that once we control for optimization failures, we cannot identify a clear link. 
For a researcher who wants to claim OSM as the cause of a failure, observed feature collapse is not enough. In addition, the collapse should be shown to persist when gradients flow.

\textbf{Depth beyond interpolation.} In deep learning, capacity beyond the interpolation threshold often improves generalization~\citep{belkin_reconciling_2019,nakkiran_deep_2019}. 
We find no such effect for depth in GNNs under our training paradigm. Depth beyond the threshold is in general neutral on the main datasets and even harmful on the Roman-empire and PubMed datasets. 
Several differences to the deep-learning setting may explain this. In deep learning double descent literature, capacity is usually controlled through width, which we kept fixed, rather than depth. Depth in a GNN changes the receptive field as well as the capacity, so additional depth also changes which nodes inform a prediction. Whether this helps depends on the task and the graph~\citep{duranthon2025statistical, alon2021bottleneck,topping2022understanding, digiovanni2023oversquashing}. For interpolating convolutional neural networks, \citep{nichani2021increasingdepthleadsushaped} find that test error is U-shaped in depth. Our models are trained without explicit regularization and evaluated at the final epoch, and dropout did not change the picture (Appendix~\ref{app:dropout}). Interpolation in our study is thus best understood as a statement about trainability, a prerequisite for studying the overparameterized regime of GNNs, not as a route to better test accuracy by itself.

\section{Conclusion}\label{sec:conclusion}

We studied when deep GNNs interpolate their training data, treating interpolation as an outcome-level measure of trainability, across three architectures, seven datasets, depths up to 64 and 14 intervention settings under one common training paradigm.

\textbf{RQ1.} We find that deep GNNs most consistently interpolate when batch normalization is combined with an identity path. BN + Residual, BN+Mirrored and BN+GraphCON keep training accuracy near 1 at depth 64 across datasets and architectures. Neither BN nor an identity path suffices alone. Strategies that alter propagation or the graph (DropEdge, SBP, AFRC) do not enable interpolation at depth, with or without BN.

\textbf{RQ2.} The gradient ratio at initialization reveals that many non-interpolating configurations experience either vanishing or exploding gradients, and that configurations capable of interpolating, such as BN + Residual, facilitate stable, balanced gradient flow. Representation-collapse metrics correlate with interpolation mainly because they re-identify the intervention family. Within the family that consistently interpolates (BN with an identity path) we find no correlation. Rank collapse at initialization is common and is undone early in training when gradients flow, suggesting that collapse at initialization is mostly transient, and what prevents interpolation is the optimization failure that prevents escaping it.

\textbf{RQ3.} Once a configuration interpolates, additional depth has no positive effect on test accuracy in our setup. It neither helps nor hurts on the main datasets, and harms test accuracy on the Roman Empire and Pubmed datasets considered. 

Together, these results quantify and extend earlier findings that training can undo oversmoothing~\citep{yang2020revisiting} and that the difficulty in training deep GNNs may be more aptly seen as an optimization problem than as an unavoidable structural consequence of message passing~\citep{park2025fallacy}. They also show that confounders such as poor gradient flow should be ruled out before training failure is attributed to oversmoothing, and they support batch normalization combined with residual connections as a default for fitting training data with deep GNNs.

\subsection{Limitations and Future work}\label{sec:future}
Our study has several limitations in scope and design: it uses a fixed network width, a finite training budget for reaching interpolation, a common training protocol for all considered models, and a relaxed definition of interpolation as at least 99\% training accuracy.
Notably, our study does not establish causation but only associations between GNN design choices and interpolation. 
Our work raises questions about how different OSM mitigation strategies interact with optimization and under what conditions they are effective. Future work includes expanding these observations to more realistic training regimes, modern architectures and more datasets as well as expanding the scope of OSM mitigation strategies and relating them to test error. Scaling model capacity through width would also more directly relate the overparameterization results to the deep learning double-descent literature and help answer the question of whether benign overparameterization can benefit generalization in GNNs. It will be interesting to explore the impact of overparameterization on generalization in deep GNNs given that interpolation at depth can be achieved.

\bibliographystyle{unsrtnat}
\bibliography{reference}

@inproceedings{schoenholz2017deep,
  author        = {Schoenholz, Samuel S. and Gilmer, Justin and Ganguli, Surya and Sohl-Dickstein, Jascha},
  title         = {Deep Information Propagation},
  booktitle     = {International Conference on Learning Representations ({ICLR})},
  year          = {2017},
  url           = {https://openreview.net/forum?id=H1W1UN9gg},
  eprint        = {1611.01232},
  archivePrefix = {arXiv}
}

@misc{philipp2018exploding,
  author        = {Philipp, George and Song, Dawn and Carbonell, Jaime G.},
  title         = {The Exploding Gradient Problem Demystified -- Definition, Prevalence, Impact, Origin, Tradeoffs, and Solutions},
  year          = {2018},
  eprint        = {1712.05577},
  archivePrefix = {arXiv},
  primaryClass  = {cs.LG},
  url           = {https://arxiv.org/abs/1712.05577}
}

@inproceedings{abdelfattah2021zero,
  author        = {Abdelfattah, Mohamed S. and Mehrotra, Abhinav and Dudziak, {\L}ukasz and Lane, Nicholas D.},
  title         = {Zero-Cost Proxies for Lightweight {NAS}},
  booktitle     = {International Conference on Learning Representations ({ICLR})},
  year          = {2021},
  url           = {https://openreview.net/forum?id=0cmMMy8J5q},
  eprint        = {2101.08134},
  archivePrefix = {arXiv}
}

@inproceedings{jaiswal2022old,
  author        = {Jaiswal, Ajay and Wang, Peihao and Chen, Tianlong and Rousseau, Justin F. and Ding, Ying and Wang, Zhangyang},
  title         = {Old can be Gold: Better Gradient Flow can Make Vanilla-{GCNs} Great Again},
  booktitle     = {Advances in Neural Information Processing Systems},
  volume        = {35},
  pages         = {7561--7574},
  publisher     = {Curran Associates, Inc.},
  year          = {2022},
  doi           = {10.52202/068431-0549},
  url           = {https://proceedings.neurips.cc/paper_files/paper/2022/hash/31df5479712197232485d4c2387f6033-Abstract-Conference.html},
  eprint        = {2210.08122},
  archivePrefix = {arXiv}
}

@article{bengio1994learning,
  author    = {Bengio, Y. and Simard, P. and Frasconi, P.},
  title     = {Learning Long-Term Dependencies with Gradient Descent is Difficult},
  journal   = {IEEE Transactions on Neural Networks},
  volume    = {5},
  number    = {2},
  pages     = {157--166},
  year      = {1994},
  doi       = {10.1109/72.279181},
  url       = {https://doi.org/10.1109/72.279181}
}

@inproceedings{glorot2010understanding,
  author    = {Glorot, Xavier and Bengio, Yoshua},
  title     = {Understanding the Difficulty of Training Deep Feedforward Neural Networks},
  booktitle = {Proceedings of the Thirteenth International Conference on Artificial Intelligence and Statistics ({AISTATS})},
  series    = {Proceedings of Machine Learning Research},
  volume    = {9},
  pages     = {249--256},
  publisher = {PMLR},
  year      = {2010},
  url       = {https://proceedings.mlr.press/v9/glorot10a.html}
}

@inproceedings{pascanu2013difficulty,
  author        = {Pascanu, Razvan and Mikolov, Tomas and Bengio, Yoshua},
  title         = {On the Difficulty of Training Recurrent Neural Networks},
  booktitle     = {Proceedings of the 30th International Conference on Machine Learning ({ICML})},
  series        = {Proceedings of Machine Learning Research},
  volume        = {28},
  number        = {3},
  pages         = {1310--1318},
  publisher     = {PMLR},
  year          = {2013},
  url           = {https://proceedings.mlr.press/v28/pascanu13.html},
  eprint        = {1211.5063},
  archivePrefix = {arXiv}
}

@inproceedings{arroyo2025vanishing,
  author        = {Arroyo, {\'A}lvaro and Gravina, Alessio and Gutteridge, Benjamin and Barbero, Federico and Gallicchio, Claudio and Dong, Xiaowen and Bronstein, Michael and Vandergheynst, Pierre},
  title         = {On Vanishing Gradients, Over-Smoothing, and Over-Squashing in {GNNs}: Bridging Recurrent and Graph Learning},
  booktitle     = {Advances in Neural Information Processing Systems},
  volume        = {38},
  pages         = {74356--74393},
  publisher     = {Curran Associates, Inc.},
  year          = {2025},
  doi           = {10.52202/085713-2495},
  url           = {https://proceedings.neurips.cc/paper_files/paper/2025/hash/6ba7ebba4d54408b00a2b0275629f625-Abstract-Conference.html},
  eprint        = {2502.10818},
  archivePrefix = {arXiv}
}

@inproceedings{peng2024beyond,
  author        = {Peng, Jie and Lei, Runlin and Wei, Zhewei},
  title         = {Beyond Over-smoothing: Uncovering the Trainability Challenges in Deep Graph Neural Networks},
  booktitle     = {Proceedings of the 33rd {ACM} International Conference on Information and Knowledge Management ({CIKM})},
  pages         = {1878--1887},
  publisher     = {Association for Computing Machinery},
  year          = {2024},
  doi           = {10.1145/3627673.3679776},
  url           = {https://doi.org/10.1145/3627673.3679776},
  eprint        = {2408.03669},
  archivePrefix = {arXiv}
}

@inproceedings{poole2016exponential,
  author        = {Poole, Ben and Lahiri, Subhaneil and Raghu, Maithra and Sohl-Dickstein, Jascha and Ganguli, Surya},
  title         = {Exponential Expressivity in Deep Neural Networks through Transient Chaos},
  booktitle     = {Advances in Neural Information Processing Systems},
  volume        = {29},
  publisher     = {Curran Associates, Inc.},
  year          = {2016},
  url           = {https://proceedings.neurips.cc/paper_files/paper/2016/hash/148510031349642de5ca0c544f31b2ef-Abstract.html},
  eprint        = {1606.05340},
  archivePrefix = {arXiv}
}

@article{wang2025exploring,
  author        = {Wang, Senmiao and Chen, Yupeng and Zhang, Yushun and Sun, Ruoyu and Ding, Tian},
  title         = {Exploring and Improving Initialization for Deep Graph Neural Networks: A Signal Propagation Perspective},
  journal       = {Transactions on Machine Learning Research},
  issn          = {2835-8856},
  year          = {2025},
  url           = {https://openreview.net/forum?id=6Aj0aNXfRy},
  eprint        = {2506.16790},
  archivePrefix = {arXiv}
}

@inproceedings{zhao2020pairnorm,
  author    = {Zhao, Lingxiao and Akoglu, Leman},
  title     = {{PairNorm}: Tackling Oversmoothing in {GNNs}},
  booktitle = {International Conference on Learning Representations ({ICLR})},
  year      = {2020},
  url       = {https://openreview.net/forum?id=rkecl1rtwB}
}

@misc{yang2020revisiting,
  author        = {Yang, Chaoqi and Wang, Ruijie and Yao, Shuochao and Liu, Shengzhong and Abdelzaher, Tarek},
  title         = {Revisiting Over-smoothing in Deep {GCNs}},
  year          = {2020},
  eprint        = {2003.13663},
  archivePrefix = {arXiv},
  url           = {https://arxiv.org/abs/2003.13663}
}

@article{duranthon2025statistical,
  author  = {Duranthon, Odilon and Zdeborov{\'a}, Lenka},
  title   = {Statistical Physics Analysis of Graph Neural Networks: Approaching Optimality in the Contextual Stochastic Block Model},
  journal = {Physical Review X},
  volume  = {15},
  pages   = {041026},
  year    = {2025},
  doi     = {10.1103/lfxj-hbsk}
}

@inproceedings{alon2021bottleneck,
  author    = {Alon, Uri and Yahav, Eran},
  title     = {On the Bottleneck of Graph Neural Networks and its Practical Implications},
  booktitle = {International Conference on Learning Representations ({ICLR})},
  year      = {2021},
  url       = {https://openreview.net/forum?id=i80OPhOCVH2}
}

@inproceedings{digiovanni2023oversquashing,
  author        = {Di Giovanni, Francesco and Giusti, Lorenzo and Barbero, Federico and Luise, Giulia and Li{\`o}, Pietro and Bronstein, Michael M.},
  title         = {On Over-Squashing in Message Passing Neural Networks: The Impact of Width, Depth, and Topology},
  booktitle     = {Proceedings of the 40th International Conference on Machine Learning ({ICML})},
  series        = {Proceedings of Machine Learning Research},
  volume        = {202},
  pages         = {7865--7885},
  publisher     = {PMLR},
  year          = {2023},
  url           = {https://proceedings.mlr.press/v202/di-giovanni23a.html},
  eprint        = {2302.02941},
  archivePrefix = {arXiv}
}

@inproceedings{topping2022understanding,
  author        = {Topping, Jake and Di Giovanni, Francesco and Chamberlain, Benjamin Paul and Dong, Xiaowen and Bronstein, Michael M.},
  title         = {Understanding Over-Squashing and Bottlenecks on Graphs via Curvature},
  booktitle     = {International Conference on Learning Representations ({ICLR})},
  year          = {2022},
  url           = {https://openreview.net/forum?id=7UmjRGzp-A},
  eprint        = {2111.14522},
  archivePrefix = {arXiv}
}

@inproceedings{demystify,
  author     = {Adrian Arnaiz-Rodriguez and Federico Errica},
  title      = {Oversmoothing, Oversquashing, Heterophily, Long-Range, and more: Demystifying Common Beliefs in Graph Machine Learning},
  booktitle  = {International Conference on Learning Representations},
  year       = {2026},
}

@article{li_survey_2023,
  author     = {Li, Xiao and Sun, Li and Ling, Mengjie and Peng, Yan},
  title      = {A survey of graph neural network based recommendation in social networks},
  journal    = {Neurocomputing},
  volume     = {549},
  pages      = {126441},
  year       = {2023},
  doi        = {10.1016/j.neucom.2023.126441},
  url        = {https://linkinghub.elsevier.com/retrieve/pii/S0925231223005647},
}

@inproceedings{Oono2020,
  author     = {Oono, Kenta and Suzuki, Taiji},
  title      = {Graph Neural Networks Exponentially Lose Expressive Power for Node Classification},
  booktitle  = {International Conference on Learning Representations},
  year       = {2020},
  url        = {https://openreview.net/forum?id=S1ldO2EFPr},
}

@article{park2025fallacy,
  author     = {MoonJeong Park and Sunghyun Choi and Jaeseung Heo and Eunhyeok Park and Dongwoo Kim},
  title      = {The Oversmoothing Fallacy: A Misguided Narrative in {GNN} Research},
  journal    = {arXiv preprint arXiv:2506.04653v1},
  year       = {2025},
}

@article{Park2025,
  author     = {MoonJeong Park and Dongwoo Kim},
  title      = {Taming Gradient Oversmoothing and Expansion in Graph Neural Networks},
  journal    = {arXiv preprint arXiv:2410.04824},
  year       = {2024},
}

@inproceedings{Keriven2025,
  author     = {Nicolas Keriven},
  title      = {Backward Oversmoothing: why is it hard to train deep Graph Neural Networks?},
  booktitle  = {Proceedings of the 43rd International Conference on Machine Learning (ICML)},
  series     = {Proceedings of Machine Learning Research},
  volume     = {306},
  publisher  = {PMLR},
  year       = {2026},
}

@inproceedings{royvetterli2007,
  author     = {Roy, Olivier and Vetterli, Martin},
  title      = {The Effective Rank: A Measure of Effective Dimensionality},
  booktitle  = {Proceedings of the 15th European Signal Processing Conference (EUSIPCO)},
  pages      = {606--610},
  address    = {Pozna\'{n}, Poland},
  organization = {IEEE},
  year       = {2007},
  url        = {https://www.eurasip.org/Proceedings/Eusipco/Eusipco2007/Papers/a5p-h05.pdf},
}

@inproceedings{roth2023rank,
  author     = {Andreas Roth and Thomas Liebig},
  title      = {Rank Collapse Causes Over-Smoothing and Over-Correlation in Graph Neural Networks},
  booktitle  = {Proceedings of the Second Learning on Graphs Conference (LoG)},
  series     = {Proceedings of Machine Learning Research},
  volume     = {231},
  publisher  = {PMLR},
  year       = {2024},
}

@inproceedings{Epping2024,
  author     = {Bastian Epping and Alexandre Ren{\'e} and Moritz Helias and Michael T. Schaub},
  title      = {Graph Neural Networks Do Not Always Oversmooth},
  booktitle  = {Advances in Neural Information Processing Systems},
  volume     = {37},
  year       = {2024},
}

@inproceedings{platonov2023critical,
  author     = {Platonov, Oleg and Kuznedelev, Denis and Diskin, Michael and Babenko, Artem and Prokhorenkova, Liudmila},
  title      = {A critical look at the evaluation of {GNNs} under heterophily: Are we really making progress?},
  booktitle  = {International Conference on Learning Representations},
  year       = {2023},
  url        = {https://openreview.net/forum?id=tJbbQfw-5wv},
}

@inproceedings{hu2020ogb,
  author     = {Hu, Weihua and Fey, Matthias and Zitnik, Marinka and Dong, Yuxiao and Ren, Hongyu and Liu, Bowen and Catasta, Michele and Leskovec, Jure},
  title      = {Open Graph Benchmark: Datasets for Machine Learning on Graphs},
  booktitle  = {Advances in Neural Information Processing Systems},
  volume     = {33},
  pages      = {22118--22133},
  year       = {2020},
}

@inproceedings{dwivedi2022lrgb,
  author     = {Dwivedi, Vijay Prakash and Ramp{\'a}{\v{s}}ek, Ladislav and Galkin, Michael and Parviz, Ali and Wolf, Guy and Luu, Anh Tuan and Beaini, Dominique},
  title      = {Long Range Graph Benchmark},
  booktitle  = {Advances in Neural Information Processing Systems Datasets and Benchmarks Track},
  volume     = {35},
  pages      = {22326--22340},
  year       = {2022},
}

@inproceedings{luo2024classic,
  title     = {Classic {GNNs} are Strong Baselines: Reassessing {GNNs} for
               Node Classification},
  author    = {Luo, Yuankai and Shi, Lei and Wu, Xiao-Ming},
  booktitle = {Advances in Neural Information Processing Systems,
               Datasets and Benchmarks Track},
  volume    = {37},
  year      = {2024},
  url       = {https://arxiv.org/abs/2406.08993},
}

@inproceedings{rong2020dropedge,
  author     = {Rong, Yu and Huang, Wenbing and Xu, Tuo and Huang, Junzhou},
  title      = {{DropEdge}: Towards Deep Graph Convolutional Networks on Node Classification},
  booktitle  = {International Conference on Learning Representations},
  year       = {2020},
  url        = {https://openreview.net/forum?id=Hkx1qkrKPr},
}

@article{ai_two-level_2024,
  author     = {Ai, Xing and Sun, Chengyu and Zhang, Zhihong and Hancock, Edwin R.},
  title      = {Two-Level Graph Neural Network},
  journal    = {IEEE Transactions on Neural Networks and Learning Systems},
  volume     = {35},
  number     = {4},
  pages      = {4593--4606},
  year       = {2024},
  doi        = {10.1109/TNNLS.2022.3144343},
  url        = {https://ieeexplore.ieee.org/document/9714153/},
}

@article{rusch_survey_2023,
  author     = {Rusch, T. Konstantin and Bronstein, Michael M. and Mishra, Siddhartha},
  title      = {A Survey on Oversmoothing in Graph Neural Networks},
  journal    = {arXiv preprint arXiv:2303.10993},
  year       = {2023},
}

@article{Cai2018,
  author     = {Hongyun Cai and Vincent W. Zheng and Kevin Chen-Chuan Chang},
  title      = {A Comprehensive Survey of Graph Embedding: Problems, Techniques, and Applications},
  journal    = {IEEE Transactions on Knowledge and Data Engineering},
  volume     = {30},
  number     = {9},
  pages      = {1616--1637},
  year       = {2018},
  doi        = {10.1109/TKDE.2018.2807452},
}

@article{shi2024homophily,
  author     = {Shi, Cheng and Pan, Liming and Hu, Hong and Dokmani{\'c}, Ivan},
  title      = {Homophily modulates double descent generalization in graph convolution networks},
  journal    = {Proceedings of the National Academy of Sciences},
  volume     = {121},
  number     = {8},
  pages      = {e2309504121},
  year       = {2024},
  doi        = {10.1073/pnas.2309504121},
  url        = {https://www.pnas.org/doi/10.1073/pnas.2309504121},
}

@inproceedings{li2018deeperinsightsgraphconvolutional,
  author     = {Qimai Li and Zhichao Han and Xiao-Ming Wu},
  title      = {Deeper Insights into Graph Convolutional Networks for Semi-Supervised Learning},
  booktitle  = {Proceedings of the AAAI Conference on Artificial Intelligence},
  volume     = {32},
  year       = {2018},
}

@inproceedings{keriven2022littlemuchtheoreticalanalysis,
  author     = {Nicolas Keriven},
  title      = {Not too little, not too much: a theoretical analysis of graph (over)smoothing},
  booktitle  = {Advances in Neural Information Processing Systems},
  volume     = {35},
  year       = {2022},
}

@inproceedings{maskey2023fractionalgraphlaplacianapproach,
  author     = {Sohir Maskey and Raffaele Paolino and Aras Bacho and Gitta Kutyniok},
  title      = {A Fractional Graph {Laplacian} Approach to Oversmoothing},
  booktitle  = {Advances in Neural Information Processing Systems},
  volume     = {36},
  year       = {2023},
}

@inproceedings{matrixfactorization,
  author     = {Suriya Gunasekar and Blake Woodworth and Srinadh Bhojanapalli and Behnam Neyshabur and Nathan Srebro},
  title      = {Implicit Regularization in Matrix Factorization},
  booktitle  = {Advances in Neural Information Processing Systems},
  volume     = {30},
  year       = {2017},
}

@article{fu2024implicitgraphneuraldiffusion,
  author     = {Guoji Fu and Mohammed Haroon Dupty and Yanfei Dong and Lee Wee Sun},
  title      = {Implicit Graph Neural Diffusion Networks: Convergence, Generalization, and Over-Smoothing},
  journal    = {arXiv preprint arXiv:2308.03306},
  year       = {2024},
}

@inproceedings{Giraldo_2023,
  author     = {Giraldo, Jhony H. and Skianis, Konstantinos and Bouwmans, Thierry and Malliaros, Fragkiskos D.},
  title      = {On the Trade-off between Over-smoothing and Over-squashing in Deep Graph Neural Networks},
  booktitle  = {Proceedings of the 32nd ACM International Conference on Information and Knowledge Management},
  series     = {CIKM ’23},
  pages      = {566--576},
  publisher  = {ACM},
  year       = {2023},
  doi        = {10.1145/3583780.3614997},
}

@article{ghojogh_theory_2019,
  author     = {Ghojogh, Benyamin and Crowley, Mark},
  title      = {The Theory Behind Overfitting, Cross Validation, Regularization, Bagging, and Boosting: Tutorial},
  journal    = {arXiv preprint arXiv:1905.12787},
  year       = {2019},
}

@inproceedings{hamilton_inductive_2017,
  author     = {Hamilton, William L. and Ying, Rex and Leskovec, Jure},
  title      = {Inductive Representation Learning on Large Graphs},
  booktitle  = {Advances in Neural Information Processing Systems},
  volume     = {30},
  year       = {2017},
}

@article{dwivedi_benchmarking_nodate,
  author     = {Dwivedi, Vijay Prakash and Joshi, Chaitanya K. and Luu, Anh Tuan and Laurent, Thomas and Bengio, Yoshua and Bresson, Xavier},
  title      = {Benchmarking Graph Neural Networks},
  journal    = {Journal of Machine Learning Research},
  volume     = {24},
  number     = {43},
  pages      = {1--48},
  year       = {2023},
  url        = {https://jmlr.org/papers/v24/22-0567.html},
}

@inproceedings{gasteiger_predict_2018,
  author     = {Gasteiger, Johannes and Bojchevski, Aleksandar and G{\"u}nnemann, Stephan},
  title      = {Predict then Propagate: Graph Neural Networks meet Personalized {PageRank}},
  booktitle  = {International Conference on Learning Representations},
  year       = {2019},
}

@book{hillis_life_2020,
  author     = {Hillis, D.M. and Heller, H.C. and Hacker, S.D. and Hall, D.W. and Sadava, D.E. and Laskowski, M.J.},
  title      = {Life: The Science of Biology},
  pages      = {51-74 in PDF from Bioengineering course' compendium at DTU},
  publisher  = {Sinauer Associates/ Macmillan},
  year       = {2020},
  url        = {https://books.google.no/books?id=fmW1xgEACAAJ},
}

@inproceedings{arora_implicit_2019,
  author     = {Arora, Sanjeev and Cohen, Nadav and Hu, Wei and Luo, Yuping},
  title      = {Implicit Regularization in Deep Matrix Factorization},
  booktitle  = {Advances in Neural Information Processing Systems},
  volume     = {32},
  year       = {2019},
}

@inproceedings{nakkiran_deep_2019,
  author     = {Nakkiran, Preetum and Kaplun, Gal and Bansal, Yamini and Yang, Tristan and Barak, Boaz and Sutskever, Ilya},
  title      = {Deep Double Descent: Where Bigger Models and More Data Hurt},
  booktitle  = {International Conference on Learning Representations},
  year       = {2020},
}

@inproceedings{liu_double_2021,
  author     = {Liu, Fanghui and Suykens, Johan A. K. and Cevher, Volkan},
  title      = {On the Double Descent of Random Features Models Trained with {SGD}},
  booktitle  = {Advances in Neural Information Processing Systems},
  volume     = {35},
  year       = {2022},
}

@article{kirsch_implicit_2024,
  author     = {Kirsch, Andreas},
  title      = {{(Implicit)} Ensembles of Ensembles: Epistemic Uncertainty Collapse in Large Models},
  journal    = {Transactions on Machine Learning Research},
  year       = {2025},
  url        = {https://openreview.net/forum?id=ON7dtdEHVQ},
}

@article{belkin_reconciling_2019,
  author     = {Belkin, Mikhail and Hsu, Daniel and Ma, Siyuan and Mandal, Soumik},
  title      = {Reconciling modern machine-learning practice and the classical bias--variance trade-off},
  journal    = {Proceedings of the National Academy of Sciences},
  volume     = {116},
  number     = {32},
  pages      = {15849--15854},
  year       = {2019},
  doi        = {10.1073/pnas.1903070116},
}

@article{dar2021farewell,
  author     = {Dar, Yehuda and Muthukumar, Vidya and Baraniuk, Richard G.},
  title      = {A Farewell to the Bias-Variance Tradeoff? An Overview of the Theory of Overparameterized Machine Learning},
  journal    = {arXiv preprint arXiv:2109.02355},
  year       = {2021},
}

@article{neyshabur_implicit_2017,
  author     = {Neyshabur, Behnam},
  title      = {Implicit Regularization in Deep Learning},
  journal    = {arXiv preprint arXiv:1709.01953},
  year       = {2017},
}

@article{SHI2024100685,
  author     = {Yi Shi},
  title      = {Drug development in the {AI} era: {AlphaFold} 3 is coming!},
  journal    = {The Innovation},
  volume     = {5},
  number     = {5},
  pages      = {100685},
  year       = {2024},
  doi        = {10.1016/j.xinn.2024.100685},
  url        = {https://www.sciencedirect.com/science/article/pii/S2666675824001231},
}

@article{desai2024review,
  author     = {Desai, D. and Kantliwala, S. V. and Vybhavi, J. and Ravi, R. and Patel, H. and Patel, J.},
  title      = {Review of {AlphaFold} 3: Transformative Advances in Drug Design and Therapeutics},
  journal    = {Cureus},
  volume     = {16},
  number     = {7},
  pages      = {e63646},
  year       = {2024},
  doi        = {10.7759/cureus.63646},
}

@article{WIEDER20201,
  author     = {Oliver Wieder and Stefan Kohlbacher and M{\'e}laine Kuenemann and Arthur Garon and Pierre Ducrot and Thomas Seidel and Thierry Langer},
  title      = {A compact review of molecular property prediction with graph neural networks},
  journal    = {Drug Discovery Today: Technologies},
  volume     = {37},
  pages      = {1-12},
  year       = {2020},
  doi        = {10.1016/j.ddtec.2020.11.009},
  url        = {https://www.sciencedirect.com/science/article/pii/S1740674920300305},
}

@inproceedings{nakkiran2021optimalregularizationmitigatedouble,
  author     = {Preetum Nakkiran and Prayaag Venkat and Sham Kakade and Tengyu Ma},
  title      = {Optimal Regularization Can Mitigate Double Descent},
  booktitle  = {International Conference on Learning Representations},
  year       = {2021},
}

@article{sanchez-lengeling_gentle_2021,
  author     = {Sanchez-Lengeling, Benjamin and Reif, Emily and Pearce, Adam and Wiltschko, Alexander B.},
  title      = {A Gentle Introduction to Graph Neural Networks},
  journal    = {Distill},
  volume     = {6},
  number     = {9},
  pages      = {e33},
  year       = {2021},
  doi        = {10.23915/distill.00033},
  url        = {https://distill.pub/2021/gnn-intro},
}

@article{gao2023surveygraphneuralnetworks,
  author     = {Chen Gao and Yu Zheng and Nian Li and Yinfeng Li and Yingrong Qin and Jinghua Piao and Yuhan Quan and Jianxin Chang and Depeng Jin and Xiangnan He and Yong Li},
  title      = {A Survey of Graph Neural Networks for Recommender Systems: Challenges, Methods, and Directions},
  journal    = {ACM Transactions on Recommender Systems},
  volume     = {1},
  number     = {1},
  pages      = {1--51},
  year       = {2023},
  doi        = {10.1145/3568022},
}

@inproceedings{kipf2017semisupervisedclassificationgraphconvolutional,
  author     = {Thomas N. Kipf and Max Welling},
  title      = {Semi-Supervised Classification with Graph Convolutional Networks},
  booktitle  = {International Conference on Learning Representations},
  year       = {2017},
}

@inproceedings{velickovic2018graphattentionnetworks,
  author     = {Veli{\v{c}}kovi{\'c}, Petar and Cucurull, Guillem and Casanova, Arantxa and Romero, Adriana and Li{\`o}, Pietro and Bengio, Yoshua},
  title      = {Graph Attention Networks},
  booktitle  = {International Conference on Learning Representations},
  year       = {2018},
}

@article{chen2022bagtrickstrainingdeeper,
  author     = {Tianlong Chen and Kaixiong Zhou and Keyu Duan and Wenqing Zheng and Peihao Wang and Xia Hu and Zhangyang Wang},
  title      = {Bag of Tricks for Training Deeper Graph Neural Networks: A Comprehensive Benchmark Study},
  journal    = {IEEE Transactions on Pattern Analysis and Machine Intelligence},
  volume     = {45},
  number     = {3},
  pages      = {2769--2781},
  year       = {2023},
}

@article{huang_skipgnn_2020,
  author     = {Huang, Kexin and Xiao, Cao and Glass, Lucas M. and Zitnik, Marinka and Sun, Jimeng},
  title      = {{SkipGNN}: predicting molecular interactions with skip-graph networks},
  journal    = {Scientific Reports},
  volume     = {10},
  number     = {1},
  pages      = {21092},
  year       = {2020},
  doi        = {10.1038/s41598-020-77766-9},
}

@inproceedings{xu2021optimizationgraphneuralnetworks,
  author     = {Keyulu Xu and Mozhi Zhang and Stefanie Jegelka and Kenji Kawaguchi},
  title      = {Optimization of Graph Neural Networks: Implicit Acceleration by Skip Connections and More Depth},
  booktitle  = {Proceedings of the 38th International Conference on Machine Learning (ICML)},
  series     = {Proceedings of Machine Learning Research},
  volume     = {139},
  publisher  = {PMLR},
  year       = {2021},
}

@misc{sun2024how,
  author     = {Jiawei Sun and Hongkang Li and Meng Wang},
  title      = {How do skip connections affect Graph Convolutional networks with graph sampling? A theoretical analysis on generalization},
  howpublished = {OpenReview},
  year       = {2024},
  url        = {https://openreview.net/forum?id=J2pMoN2pon},
}

@article{ONETO2023126227,
  author     = {Luca Oneto and Sandro Ridella and Davide Anguita},
  title      = {Do we really need a new theory to understand over-parameterization?},
  journal    = {Neurocomputing},
  volume     = {543},
  pages      = {126227},
  year       = {2023},
  doi        = {10.1016/j.neucom.2023.126227},
  url        = {https://www.sciencedirect.com/science/article/pii/S0925231223003508},
}

@article{Zhou_2022,
  author     = {Zhou, Yu and Zheng, Haixia and Huang, Xin and Hao, Shufeng and Li, Dengao and Zhao, Jumin},
  title      = {Graph Neural Networks: Taxonomy, Advances, and Trends},
  journal    = {ACM Transactions on Intelligent Systems and Technology},
  volume     = {13},
  number     = {1},
  pages      = {1--54},
  publisher  = {Association for Computing Machinery (ACM)},
  year       = {2022},
  doi        = {10.1145/3495161},
}

@article{Wu_2021,
  author     = {Wu, Zonghan and Pan, Shirui and Chen, Fengwen and Long, Guodong and Zhang, Chengqi and Yu, Philip S.},
  title      = {A Comprehensive Survey on Graph Neural Networks},
  journal    = {IEEE Transactions on Neural Networks and Learning Systems},
  volume     = {32},
  number     = {1},
  pages      = {4--24},
  publisher  = {Institute of Electrical and Electronics Engineers (IEEE)},
  year       = {2021},
  doi        = {10.1109/tnnls.2020.2978386},
}

@article{yuan2025surveygraphtransformersarchitectures,
  author     = {Chaohao Yuan and Kangfei Zhao and Ercan Engin Kuruoglu and Liang Wang and Tingyang Xu and Wenbing Huang and Deli Zhao and Hong Cheng and Yu Rong},
  title      = {A Survey of Graph Transformers: Architectures, Theories and Applications},
  journal    = {ACM Computing Surveys},
  volume     = {58},
  number     = {15},
  pages      = {1--35},
  year       = {2026},
  doi        = {10.1145/3834764},
}

@article{LU2025128761,
  author     = {Haoran Lu and Lei Wang and Xiaoliang Ma and Jun Cheng and Mengchu Zhou},
  title      = {A survey of graph neural networks and their industrial applications},
  journal    = {Neurocomputing},
  volume     = {614},
  pages      = {128761},
  year       = {2025},
  doi        = {10.1016/j.neucom.2024.128761},
  url        = {https://www.sciencedirect.com/science/article/pii/S0925231224015327},
}

@book{hamilton2020a,
  author     = {Hamilton, William L.},
  title      = {Graph Representation Learning},
  series     = {Synthesis Lectures on Artificial Intelligence and Machine Learning},
  volume     = {14},
  publisher  = {Morgan \& Claypool},
  year       = {2020},
  doi        = {10.2200/S01045ED1V01Y202009AIM046},
}

@inproceedings{zhang2017understandingdeeplearningrequires,
  author     = {Chiyuan Zhang and Samy Bengio and Moritz Hardt and Benjamin Recht and Oriol Vinyals},
  title      = {Understanding deep learning requires rethinking generalization},
  booktitle  = {International Conference on Learning Representations},
  year       = {2017},
}

@misc{hegde2022implicit,
  author     = {Hegde, Chinmay},
  title      = {Chapter 7: Implicit Regularization},
  howpublished = {Lecture notes, Foundations of Deep Learning, NYU Tandon},
  year       = {2022},
  url        = {https://chinmayhegde.github.io/fodl/generalization01/},
}

@misc{tibshirani2023ridgeless,
  author     = {Tibshirani, Ryan J.},
  title      = {Overparameterized Regression: Ridgeless Interpolation},
  howpublished = {Lecture notes, Stat 241B / CS 281B, University of California, Berkeley},
  year       = {2023},
  url        = {https://www.stat.berkeley.edu/~ryantibs/statlearn-s23/lectures/ridgeless.pdf},
}

@inproceedings{yang2020rethinkingbiasvariancetradeoffgeneralization,
  author     = {Zitong Yang and Yaodong Yu and Chong You and Jacob Steinhardt and Yi Ma},
  title      = {Rethinking Bias-Variance Trade-off for Generalization of Neural Networks},
  booktitle  = {Proceedings of the 37th International Conference on Machine Learning (ICML)},
  series     = {Proceedings of Machine Learning Research},
  volume     = {119},
  publisher  = {PMLR},
  year       = {2020},
}

@inproceedings{yang2024graphneuralnetworkslearn,
  author     = {Chenxiao Yang and Qitian Wu and David Wipf and Ruoyu Sun and Junchi Yan},
  title      = {How Graph Neural Networks Learn: Lessons from Training Dynamics},
  booktitle  = {Proceedings of the 41st International Conference on Machine Learning (ICML)},
  series     = {Proceedings of Machine Learning Research},
  volume     = {235},
  publisher  = {PMLR},
  year       = {2024},
}

@article{DONGHI2024128281,
  author     = {Giovanni Donghi and Luca Pasa and Luca Oneto and Claudio Gallicchio and Alessio Micheli and Davide Anguita and Alessandro Sperduti and Nicol{\`o} Navarin},
  title      = {Investigating over-parameterized randomized graph networks},
  journal    = {Neurocomputing},
  volume     = {606},
  pages      = {128281},
  year       = {2024},
  doi        = {10.1016/j.neucom.2024.128281},
  url        = {https://www.sciencedirect.com/science/article/pii/S092523122401052X},
}

@article{LIN202377,
  author     = {Yucong Lin and Silu Li and Jiaxing Xu and Jiawei Xu and Dong Huang and Wendi Zheng and Yuan Cao and Junwei Lu},
  title      = {Graph over-parameterization: Why the graph helps the training of deep graph convolutional network},
  journal    = {Neurocomputing},
  volume     = {534},
  pages      = {77-85},
  year       = {2023},
  doi        = {10.1016/j.neucom.2023.02.054},
  url        = {https://www.sciencedirect.com/science/article/pii/S0925231223002047},
}

@inproceedings{NEURIPS2022_69a07672,
  author     = {Huang, Yu and Liang, Yingbin and Huang, Longbo},
  title      = {Provable Generalization of Overparameterized Meta-learning Trained with {SGD}},
  booktitle  = {Advances in Neural Information Processing Systems},
  volume     = {35},
  pages      = {16563--16576},
  publisher  = {Curran Associates, Inc.},
  year       = {2022},
  url        = {https://proceedings.neurips.cc/paper_files/paper/2022/file/69a076724e7228aba0272305bb98727e-Paper-Conference.pdf},
}

@inproceedings{NEURIPS2022_f115f619,
  author     = {Thomas, Valentin},
  title      = {On the role of overparameterization in off-policy Temporal Difference learning with linear function approximation},
  booktitle  = {Advances in Neural Information Processing Systems},
  volume     = {35},
  pages      = {37228--37240},
  publisher  = {Curran Associates, Inc.},
  year       = {2022},
  url        = {https://proceedings.neurips.cc/paper_files/paper/2022/file/f115f619b62833aadc5acb058975b0e6-Paper-Conference.pdf},
}

@inproceedings{NEURIPS2022_690ddbee,
  author     = {Hu, Tianyang and Wang, Jun and Wang, Wenjia and Li, Zhenguo},
  title      = {Understanding Square Loss in Training Overparametrized Neural Network Classifiers},
  booktitle  = {Advances in Neural Information Processing Systems},
  volume     = {35},
  pages      = {16495--16508},
  publisher  = {Curran Associates, Inc.},
  year       = {2022},
  url        = {https://proceedings.neurips.cc/paper_files/paper/2022/file/690ddbee6eef37933f4be0abeb7aff45-Paper-Conference.pdf},
}

@inproceedings{NEURIPS2022_94b472a1,
  author     = {Subramanian, Vignesh and Arya, Rahul and Sahai, Anant},
  title      = {Generalization for multiclass classification with overparameterized linear models},
  booktitle  = {Advances in Neural Information Processing Systems},
  volume     = {35},
  pages      = {23479--23494},
  publisher  = {Curran Associates, Inc.},
  year       = {2022},
  url        = {https://proceedings.neurips.cc/paper_files/paper/2022/file/94b472a1842cd7c56dcb125fb2765fbd-Paper-Conference.pdf},
}

@inproceedings{pmlr-v139-min21c,
  author     = {Min, Hancheng and Tarmoun, Salma and Vidal, Rene and Mallada, Enrique},
  title      = {On the Explicit Role of Initialization on the Convergence and Implicit Bias of Overparametrized Linear Networks},
  booktitle  = {Proceedings of the 38th International Conference on Machine Learning},
  series     = {Proceedings of Machine Learning Research},
  volume     = {139},
  pages      = {7760--7768},
  publisher  = {PMLR},
  year       = {2021},
  url        = {https://proceedings.mlr.press/v139/min21c.html},
}

@inproceedings{pmlr-v97-allen-zhu19a,
  author     = {Allen-Zhu, Zeyuan and Li, Yuanzhi and Song, Zhao},
  title      = {A Convergence Theory for Deep Learning via Over-Parameterization},
  booktitle  = {Proceedings of the 36th International Conference on Machine Learning},
  series     = {Proceedings of Machine Learning Research},
  volume     = {97},
  pages      = {242--252},
  publisher  = {PMLR},
  year       = {2019},
  url        = {https://proceedings.mlr.press/v97/allen-zhu19a.html},
}

@article{JMLR:v22:20-603,
  author     = {Vidya Muthukumar and Adhyyan Narang and Vignesh Subramanian and Mikhail Belkin and Daniel Hsu and Anant Sahai},
  title      = {Classification vs regression in overparameterized regimes: Does the loss function matter?},
  journal    = {Journal of Machine Learning Research},
  volume     = {22},
  number     = {222},
  pages      = {1--69},
  year       = {2021},
  url        = {http://jmlr.org/papers/v22/20-603.html},
}

@article{hochreiter_flat_1997,
  author     = {Hochreiter, Sepp and Schmidhuber, J{\"u}rgen},
  title      = {Flat Minima},
  journal    = {Neural Computation},
  volume     = {9},
  number     = {1},
  pages      = {1--42},
  year       = {1997},
  doi        = {10.1162/neco.1997.9.1.1},
}

@inproceedings{NEURIPS2021_bcb41ccd,
  author     = {Cha, Junbum and Chun, Sanghyuk and Lee, Kyungjae and Cho, Han-Cheol and Park, Seunghyun and Lee, Yunsung and Park, Sungrae},
  title      = {{SWAD}: Domain Generalization by Seeking Flat Minima},
  booktitle  = {Advances in Neural Information Processing Systems},
  volume     = {34},
  pages      = {22405--22418},
  publisher  = {Curran Associates, Inc.},
  year       = {2021},
  url        = {https://proceedings.neurips.cc/paper_files/paper/2021/file/bcb41ccdc4363c6848a1d760f26c28a0-Paper.pdf},
}

@inproceedings{pmlr-v119-mulayoff20a,
  author     = {Mulayoff, Rotem and Michaeli, Tomer},
  title      = {Unique Properties of Flat Minima in Deep Networks},
  booktitle  = {Proceedings of the 37th International Conference on Machine Learning},
  series     = {Proceedings of Machine Learning Research},
  volume     = {119},
  pages      = {7108--7118},
  publisher  = {PMLR},
  year       = {2020},
  url        = {https://proceedings.mlr.press/v119/mulayoff20a.html},
}

@inproceedings{fesser2024afrc,
  author     = {Fesser, Lukas and Weber, Melanie},
  title      = {Mitigating Over-Smoothing and Over-Squashing using Augmentations of {Forman-Ricci} Curvature},
  booktitle  = {Proceedings of the Second Learning on Graphs Conference (LoG)},
  series     = {Proceedings of Machine Learning Research},
  volume     = {231},
  publisher  = {PMLR},
  year       = {2024},
}

@article{forman2003bochner,
  author     = {Forman, Robin},
  title      = {Bochner's Method for Cell Complexes and Combinatorial {Ricci} Curvature},
  journal    = {Discrete \& Computational Geometry},
  volume     = {29},
  number     = {3},
  pages      = {323--374},
  year       = {2003},
}

@inproceedings{smith2025rethinkingaleatoricepistemicuncertainty,
  author     = {Bickford Smith, Freddie and Jannik Kossen and Eleanor Trollope and Mark van der Wilk and Adam Foster and Tom Rainforth},
  title      = {Rethinking Aleatoric and Epistemic Uncertainty},
  booktitle  = {Proceedings of the 42nd International Conference on Machine Learning (ICML)},
  series     = {Proceedings of Machine Learning Research},
  volume     = {267},
  pages      = {4345--4359},
  publisher  = {PMLR},
  year       = {2025},
}

@article{H_llermeier_2021,
  author     = {H{\"u}llermeier, Eyke and Waegeman, Willem},
  title      = {Aleatoric and epistemic uncertainty in machine learning: an introduction to concepts and methods},
  journal    = {Machine Learning},
  volume     = {110},
  number     = {3},
  pages      = {457--506},
  publisher  = {Springer Science and Business Media LLC},
  year       = {2021},
  doi        = {10.1007/s10994-021-05946-3},
}

@inproceedings{gilmer2017neuralmessagepassingquantum,
  author     = {Justin Gilmer and Samuel S. Schoenholz and Patrick F. Riley and Oriol Vinyals and George E. Dahl},
  title      = {Neural Message Passing for Quantum Chemistry},
  booktitle  = {Proceedings of the 34th International Conference on Machine Learning (ICML)},
  series     = {Proceedings of Machine Learning Research},
  volume     = {70},
  publisher  = {PMLR},
  year       = {2017},
}

@inproceedings{morris2019weisfeiler,
  author     = {Christopher Morris and Martin Ritzert and Matthias Fey and William L. Hamilton and Jan Eric Lenssen and Gaurav Rattan and Martin Grohe},
  title      = {{Weisfeiler} and {Leman} Go Neural: Higher-order Graph Neural Networks},
  booktitle  = {Proceedings of the AAAI Conference on Artificial Intelligence},
  volume     = {33},
  pages      = {4602--4609},
  year       = {2019},
}

@inproceedings{arora2019fine,
  author     = {Arora, Sanjeev and Du, Simon S. and Hu, Wei and Li, Zhiyuan and Wang, Ruosong},
  title      = {Fine-Grained Analysis of Optimization and Generalization for Overparameterized Two-Layer Neural Networks},
  booktitle  = {Proceedings of the 36th International Conference on Machine Learning},
  volume     = {97},
  pages      = {477--502},
  publisher  = {PMLR},
  year       = {2019},
}

@inproceedings{jacot2018neural,
  author     = {Jacot, Arthur and Gabriel, Franck and Hongler, Cl{\'e}ment},
  title      = {Neural Tangent Kernel: Convergence and Generalization in Neural Networks},
  booktitle  = {Advances in Neural Information Processing Systems},
  volume     = {31},
  pages      = {8571--8580},
  publisher  = {Curran Associates, Inc.},
  year       = {2018},
}

@inproceedings{allen2018learning,
  author     = {Zeyuan Allen-Zhu and Yuanzhi Li and Yingyu Liang},
  title      = {Learning and Generalization in Overparameterized Neural Networks, Going Beyond Two Layers},
  booktitle  = {Advances in Neural Information Processing Systems},
  volume     = {32},
  year       = {2019},
}

@article{duzgun2024how,
  author     = {Ahmet Cagri Duzgun and Samy Jelassi and Yuanzhi Li},
  title      = {How Does Overparameterization Affect Features?},
  journal    = {arXiv preprint arXiv:2407.00968},
  year       = {2024},
}

@article{models2020mathematical,
  author     = {Fang, Cong and Dong, Hanze and Zhang, Tong},
  title      = {Mathematical Models of Overparameterized Neural Networks},
  journal    = {Proceedings of the IEEE},
  volume     = {109},
  number     = {5},
  pages      = {683--703},
  publisher  = {Institute of Electrical and Electronics Engineers (IEEE)},
  year       = {2021},
  doi        = {10.1109/jproc.2020.3048020},
}

@article{soudry2018implicit,
  author     = {Soudry, Daniel and Hoffer, Elad and Nacson, Mor Shpigel and Gunasekar, Suriya and Srebro, Nathan},
  title      = {The Implicit Bias of Gradient Descent on Separable Data},
  journal    = {The Journal of Machine Learning Research},
  volume     = {19},
  number     = {1},
  pages      = {2822--2878},
  publisher  = {JMLR.org},
  year       = {2018},
}

@inproceedings{smith2021origin,
  author     = {Smith, Samuel L and Dherin, Benoit and Barrett, David and De, Soham},
  title      = {On the Origin of Implicit Regularization in Stochastic Gradient Descent},
  booktitle  = {International Conference on Learning Representations},
  year       = {2021},
}

@article{beneventano2024neural,
  author     = {Pierfrancesco Beneventano and Andrea Pinto and Tomaso Poggio},
  title      = {How Neural Networks Learn the Support is an Implicit Regularization Effect of {SGD}},
  journal    = {arXiv preprint arXiv:2406.11110},
  year       = {2024},
}

@inproceedings{frankle2019lottery,
  author     = {Frankle, Jonathan and Carbin, Michael},
  title      = {The Lottery Ticket Hypothesis: Finding Sparse, Trainable Neural Networks},
  booktitle  = {International Conference on Learning Representations},
  year       = {2019},
}

@inproceedings{sekhari2021sgd,
  author     = {Sekhari, Ayush and Sridharan, Karthik and Kale, Satyen},
  title      = {{SGD}: The Role of Implicit Regularization, Batch-size and Multiple-epochs},
  booktitle  = {Advances in Neural Information Processing Systems},
  volume     = {34},
  pages      = {27422--27433},
  year       = {2021},
}

@inproceedings{he2016deep,
  author     = {He, Kaiming and Zhang, Xiangyu and Ren, Shaoqing and Sun, Jian},
  title      = {Deep Residual Learning for Image Recognition},
  booktitle  = {Proceedings of the IEEE Conference on Computer Vision and Pattern Recognition (CVPR)},
  pages      = {770--778},
  year       = {2016},
}

@inproceedings{ronneberger2015unet,
  author     = {Ronneberger, Olaf and Fischer, Philipp and Brox, Thomas},
  title      = {{U-Net}: Convolutional Networks for Biomedical Image Segmentation},
  booktitle  = {Medical Image Computing and Computer-Assisted Intervention (MICCAI)},
  series     = {Lecture Notes in Computer Science},
  volume     = {9351},
  pages      = {234--241},
  publisher  = {Springer},
  year       = {2015},
}

@inproceedings{wang2025signed,
  author     = {Wang, Jiaqi and Wu, Xinyi and Cheng, James and Wang, Yifei},
  title      = {A Signed Graph Approach to Understanding and Mitigating Oversmoothing in Graph Neural Networks},
  booktitle  = {Advances in Neural Information Processing Systems},
  volume     = {38},
  year       = {2025},
}

@inproceedings{rusch2022graph,
  author     = {Rusch, T. Konstantin and Chamberlain, Benjamin P. and Rowbottom, James and Mishra, Siddhartha and Bronstein, Michael M.},
  title      = {Graph-Coupled Oscillator Networks},
  booktitle  = {Proceedings of the 39th International Conference on Machine Learning (ICML)},
  series     = {Proceedings of Machine Learning Research},
  volume     = {162},
  pages      = {18888--18909},
  publisher  = {PMLR},
  year       = {2022},
}

@inproceedings{ioffe2015batch,
  author     = {Ioffe, Sergey and Szegedy, Christian},
  title      = {Batch Normalization: Accelerating Deep Network Training by Reducing Internal Covariate Shift},
  booktitle  = {Proceedings of the 32nd International Conference on Machine Learning (ICML)},
  series     = {Proceedings of Machine Learning Research},
  volume     = {37},
  pages      = {448--456},
  publisher  = {PMLR},
  year       = {2015},
}

@article{jin2025oversmoothing,
  author     = {Yufei Jin and Xingquan Zhu},
  title      = {Oversmoothing Alleviation in Graph Neural Networks: A Survey and Unified View},
  journal    = {Knowledge and Information Systems},
  volume     = {67},
  number     = {12},
  pages      = {11259--11285},
  year       = {2025},
  doi        = {10.1007/s10115-025-02548-6},
}

@inproceedings{zhang2025rank,
  author     = {Kaicheng Zhang and Piero Deidda and Desmond Higham and Francesco Tudisco},
  title      = {Are We Measuring Oversmoothing in Graph Neural Networks Correctly?},
  booktitle  = {International Conference on Learning Representations},
  year       = {2026},
}

@article{sen2008collective,
  author     = {Sen, Prithviraj and Namata, Galileo and Bilgic, Mustafa and Getoor, Lise and Galligher, Brian and Eliassi-Rad, Tina},
  title      = {Collective Classification in Network Data},
  journal    = {AI Magazine},
  volume     = {29},
  number     = {3},
  pages      = {93--106},
  year       = {2008},
}

@inproceedings{yang2016revisiting,
  author     = {Yang, Zhilin and Cohen, William W. and Salakhutdinov, Ruslan},
  title      = {Revisiting Semi-Supervised Learning with Graph Embeddings},
  booktitle  = {Proceedings of the 33rd International Conference on Machine Learning (ICML)},
  series     = {Proceedings of Machine Learning Research},
  volume     = {48},
  pages      = {40--48},
  publisher  = {PMLR},
  year       = {2016},
}

@article{rozemberczki2021multi,
  author     = {Rozemberczki, Benedek and Allen, Carl and Sarkar, Rik},
  title      = {Multi-scale Attributed Node Embedding},
  journal    = {Journal of Complex Networks},
  volume     = {9},
  number     = {2},
  pages      = {cnab014},
  year       = {2021},
}

@inproceedings{de2020batchnormalizationbiasesresidual,
  author     = {Soham De and Samuel L. Smith},
  title      = {Batch Normalization Biases Residual Blocks Towards the Identity Function in Deep Networks},
  booktitle  = {Advances in Neural Information Processing Systems},
  volume     = {33},
  year       = {2020},
}

@inproceedings{loshchilov2019decoupled,
  author     = {Ilya Loshchilov and Frank Hutter},
  title      = {Decoupled Weight Decay Regularization},
  booktitle  = {International Conference on Learning Representations},
  year       = {2019},
  url        = {https://openreview.net/forum?id=Bkg6RiCqY7},
}

@article{cai2020note,
  author     = {Chen Cai and Yusu Wang},
  title      = {A Note on Over-Smoothing for Graph Neural Networks},
  journal    = {arXiv preprint arXiv:2006.13318},
  year       = {2020},
}

@inproceedings{Derrow_Pinion_2021,
  author     = {Derrow-Pinion, Austin and She, Jennifer and Wong, David and Lange, Oliver and Hester, Todd and Perez, Luis and Nunkesser, Marc and Lee, Seongjae and Guo, Xueying and Wiltshire, Brett and Battaglia, Peter W. and Gupta, Vishal and Li, Ang and Xu, Zhongwen and Sanchez-Gonzalez, Alvaro and Li, Yujia and Veli{\v{c}}kovi{\'c}, Petar},
  title      = {{ETA} Prediction with Graph Neural Networks in {Google} {Maps}},
  booktitle  = {Proceedings of the 30th ACM International Conference on Information \& Knowledge Management},
  series     = {CIKM ’21},
  pages      = {3767--3776},
  publisher  = {ACM},
  year       = {2021},
  doi        = {10.1145/3459637.3481916},
}

@inproceedings{yang2019meanfield,
  author     = {Yang, Greg and Pennington, Jeffrey and Rao, Vinay and Sohl-Dickstein, Jascha and Schoenholz, Samuel S.},
  title      = {A Mean Field Theory of Batch Normalization},
  booktitle  = {International Conference on Learning Representations},
  year       = {2019},
}

@inproceedings{chen_measuring_2020,
  author     = {Chen, Deli and Lin, Yankai and Li, Wei and Li, Peng and Zhou, Jie and Sun, Xu},
  title      = {Measuring and Relieving the Over-Smoothing Problem for Graph Neural Networks from the Topological View},
  booktitle  = {Proceedings of the AAAI Conference on Artificial Intelligence},
  volume     = {34},
  pages      = {3438--3445},
  year       = {2020},
}

@inproceedings{huang_how_2024,
  author     = {Huang, Keke and Wang, Yu Guang and Li, Ming and Li{\`o}, Pietro},
  title      = {How Universal Polynomial Bases Enhance Spectral Graph Neural Networks: Heterophily, Over-Smoothing, and Over-Squashing},
  booktitle  = {Proceedings of the 41st International Conference on Machine Learning (ICML)},
  series     = {Proceedings of Machine Learning Research},
  volume     = {235},
  publisher  = {PMLR},
  year       = {2024},
}

@misc{ba2016layernormalization,
      title={Layer Normalization}, 
      author={Jimmy Lei Ba and Jamie Ryan Kiros and Geoffrey E. Hinton},
      year={2016},
      eprint={1607.06450},
      archivePrefix={arXiv},
      primaryClass={stat.ML},
      url={https://arxiv.org/abs/1607.06450}, 
}

@misc{li2020deepergcn,
  author     = {Li, Guohao and Xiong, Chenxin and Thabet, Ali and Ghanem, Bernard},
  title      = {{DeeperGCN}: All You Need to Train Deeper {GCNs}},
  year       = {2020},
  eprint     = {2006.07739},
  archivePrefix = {arXiv},
  primaryClass = {cs.LG},
  howpublished = {arXiv preprint arXiv:2006.07739},
}

@inproceedings{scholkemper2025residual,
  author     = {Scholkemper, Michael and Wu, Xinyi and Jadbabaie, Ali and Schaub, Michael T.},
  title      = {Residual Connections and Normalization Can Provably Prevent Oversmoothing in {GNNs}},
  booktitle  = {International Conference on Learning Representations},
  year       = {2025},
  url        = {https://proceedings.iclr.cc/paper_files/paper/2025/file/6c473e69ba261200dd595d07494c1a73-Paper-Conference.pdf},
}

@inproceedings{luo2025classicgraph,
  author     = {Luo, Yuankai and Shi, Lei and Wu, Xiao-Ming},
  title      = {Can Classic {GNNs} Be Strong Baselines for Graph-level Tasks? Simple Architectures Meet Excellence},
  booktitle  = {Proceedings of the 42nd International Conference on Machine Learning},
  series     = {Proceedings of Machine Learning Research},
  volume     = {267},
  year       = {2025},
  url        = {https://proceedings.mlr.press/v267/luo25h.html},
}

@inproceedings{chen2020gcnii,
  author     = {Chen, Ming and Wei, Zhewei and Huang, Zengfeng and Ding, Bolin and Li, Yaliang},
  title      = {Simple and Deep Graph Convolutional Networks},
  booktitle  = {Proceedings of the 37th International Conference on Machine Learning},
  series     = {Proceedings of Machine Learning Research},
  volume     = {119},
  pages      = {1725--1735},
  year       = {2020},
  url       = {https://proceedings.mlr.press/v119/chen20v.html}
}

@misc{nichani2021increasingdepthleadsushaped,
      title={Increasing Depth Leads to U-Shaped Test Risk in Over-parameterized Convolutional Networks}, 
      author={Eshaan Nichani and Adityanarayanan Radhakrishnan and Caroline Uhler},
      year={2021},
      eprint={2010.09610},
      archivePrefix={arXiv},
      primaryClass={cs.LG},
      url={https://arxiv.org/abs/2010.09610}, 
}

@inproceedings{he2015delving,
  author     = {He, Kaiming and Zhang, Xiangyu and Ren, Shaoqing and Sun, Jian},
  title      = {Delving Deep into Rectifiers: Surpassing Human-Level Performance on {ImageNet} Classification},
  booktitle  = {Proceedings of the IEEE International Conference on Computer Vision (ICCV)},
  pages      = {1026--1034},
  year       = {2015},
}

\appendix
\section{GenAI Usage Statement}
We used AI agents to write the scripts to pull logged results from Weights and Biases and render figures. We also used LLMs to help with latex formatting and tables, to help identify relevant literature and to check grammar and polish language usage. All generated content was reviewed by the authors. 

\section{Abbreviations}
\begin{table}[htbp]
  \centering\small
  \begin{tabular}{ll}
    \toprule
    Abbreviation & Full name \\
    \midrule
    AFRC & Augmented Forman--Ricci curvature (rewiring) \\
    AUC & Area under the ROC curve \\
    BN & Batch normalization \\
    DE & Dirichlet energy \\
    GAT & Graph attention network \\
    GCN & Graph convolutional network \\
    GraphCON & Graph-coupled oscillator network \\
    GraphConv & Message-passing layer of \citet{morris2019weisfeiler} \\
    MAD & Mean average distance \\
    OSM & Oversmoothing \\
    RQ & Research question \\
    SBP & Structurally balanced propagation \\
    $g_0$ & Gradient ratio at initialization, $\log_{10}\lVert\nabla\text{first}\rVert/\lVert\nabla\text{last}\rVert$ \\
    $\tau$ & Interpolation threshold on seed-mean training accuracy (0.99) \\
    \bottomrule
  \end{tabular}
  \caption{Abbreviations used in the paper.}
  \label{tab:abbreviations}
\end{table}

\section{Experimental setup details}\label{app:setup}
\label{sec:experimental_setup_continued}

\textbf{Architecture.} Every model is a linear encoder to width 128, $L$ message-passing layers (PyTorch Geometric \texttt{GraphConv}, \texttt{GCNConv} or \texttt{GATConv} with one head), each followed by ReLU, dropout (if $p>0$) and the strategy's update, and a linear decoder. Graph-level models apply mean pooling before the decoder. The encoder and decoder use He initialization with zero biases. The message-passing layers keep their PyTorch Geometric defaults.

\begin{table}[h]
  \centering\small
  \caption{\textbf{Training recipe per dataset} (all runs in the main grid, width 128). All runs use AdamW without weight decay, a cosine schedule with 5\% linear warm-up decaying to zero, cross-entropy (binary cross-entropy for Peptides-func) and bf16 mixed precision.}
  \label{tab:app-recipe}
  \begin{tabular}{lcccc}
    \toprule
    Dataset & peak LR & epochs & batch & split \\
    \midrule
    Amazon-ratings     & $10^{-3}$ & 2{,}000 & full graph & official, split 0 of 10 \\
    ogbn-arxiv         & $10^{-2}$ & 2{,}000 & full graph & official OGB \\
    PubMed             & $10^{-2}$ & 2{,}000 & full graph & Planetoid public \\
    Roman-empire       & $10^{-3}$ & 2{,}000 & full graph & official, split 0 of 10 \\
    Chameleon          & $10^{-2}$ & 2{,}000 & full graph & geom-gcn, split 0 of 10 \\
    Chameleon-filtered & $10^{-3}$ & 2{,}000 & full graph & official, split 0 of 10 \\
    Peptides-func      & $10^{-3}$ & 100     & 128 graphs & official LRGB \\
    \bottomrule
  \end{tabular}
\end{table}

\textbf{Chameleon and Chameleon-filtered.} The original Chameleon~\citep{rozemberczki2021multi} contains duplicated nodes~\citep{platonov2023critical}, which cap the training accuracy attainable without dropout of any model that does not modify the graph at 0.956 (1{,}044 of 1{,}092 training nodes). On Chameleon we therefore also report interpolation relative to this ceiling, $\overline{\mathrm{acc}}_{\mathrm{train}}\geq0.99\times1044/1092=0.9465$. Chameleon-filtered~\citep{platonov2023critical}, which removes the duplicates (890 nodes remain), is reported alongside it in this appendix with $\tau=0.99$. The duplicates in the original dataset also leak across the split. In RQ3, the median change on Chameleon uses the ceiling-relative threshold, while counts pooled over all datasets use $\tau=0.99$.

\textbf{Measurement notes.}
(i) Training accuracy is computed in the training step, so dropout and BN batch statistics are active. DropEdge was recomputed in eval mode with no edges dropped and running BN statistics.
(ii) Runs whose loss or feature norm became non-finite (528 runs, almost all GraphConv without BN at depth $\geq16$ and BN+DropEdge) keep their accuracies, but their collapse metrics are treated as missing, since metrics computed on overflowed features would read as rank collapse. Per-layer gradient norms are logged every 100 optimizer steps. 
(iii) SBP signs edges between two training nodes by label agreement, in training and evaluation. On Roman-empire and Amazon-ratings this concerns about a quarter of all edges.

\textbf{Hardware.} Runs were coordinated with Weights \& Biases sweeps and were run on the DTU HPC cluster, mainly on 16 and 32\,GB NVIDIA V100 GPUs with 4 CPU cores and 4\,GB RAM per core. The largest runs (ogbn-arxiv at depth 64) used 80\,GB NVIDIA A100 GPUs.

\subsection{Message passing and architectures}\label{sec:GNNs}
A message-passing layer updates the embedding of node $u$ from its own embedding and an aggregate of its neighbours' embeddings~\citep{gilmer2017neuralmessagepassingquantum,hamilton2020a},
\begin{equation}
  \vh_u^{(\ell+1)}=\mathrm{UPDATE}^{(\ell)}\Bigl(\vh_u^{(\ell)},\,\mathrm{AGGREGATE}^{(\ell)}\bigl(\{\vh_v^{(\ell)}:v\in\mathcal{N}(u)\}\bigr)\Bigr).
\end{equation}
For node classification the decoder maps each final embedding to class logits. For graph property prediction, the final embeddings of each graph are mapped to a single vector through a readout function, presently the mean over nodes. The three layers we use differ in the aggregation.

\textbf{GraphConv}~\citep{morris2019weisfeiler}:
\begin{equation}
  \vh_u'=\mW_1\vh_u+\mW_2\sum_{v\in\mathcal{N}(u)}\vh_v,
\end{equation}
an unnormalized sum, which makes the forward signal grow with degree and depth.

\textbf{GCN}~\citep{kipf2017semisupervisedclassificationgraphconvolutional}:
\begin{equation}
  \mH'=\tilde{\mD}^{-1/2}\tilde{\mA}\tilde{\mD}^{-1/2}\mH\mW,
\end{equation}
with $\tilde{\mA}=\mA+\mI$, a symmetric-normalized average including a self-loop.

\textbf{GAT}~\citep{velickovic2018graphattentionnetworks}:
\begin{equation}
  \vh_u'=\sum_{v\in\mathcal{N}(u)\cup\{u\}}\alpha_{uv}\mW\vh_v,
\end{equation}
with attention weights
\begin{equation}
  \alpha_{uv}=\mathrm{softmax}_v\bigl(\mathrm{LeakyReLU}(\va^\top[\mW\vh_u\Vert\mW\vh_v])\bigr).
\end{equation}
We use a single attention head.

\subsection{Additional representation-collapse metrics}\label{app:collapse_metrics}
Besides effective rank (Section~\ref{sec:collapse_metrics}), we compute four established metrics on the same final-layer embedding $\mH\in\R^{|V|\times d}$, with rows $\mH_i$ and entries $H_{ic}$.

\textbf{1. Dirichlet energy}~\citep{cai2020note,rusch2022graph} measures smoothness over edges as the mean squared difference between connected node embeddings:
\begin{equation}
  \mathcal{E}(\mH)=\frac{1}{|E|}\sum_{(i,j)\in E}\lVert\mH_i-\mH_j\rVert_2^2 .
\end{equation}
It reaches $0$ when all connected nodes share one representation. Because it scales with the features, we also report the scale-free version DE$/\lVert h\rVert^2=\mathcal{E}(\mH)/\nu(\mH)^2$, with $\nu$ the feature norm below.

\textbf{2. Mean average distance (MAD)}~\citep{chen_measuring_2020} measures local smoothness as the average cosine distance between neighboring embeddings:
\begin{equation}
  \mathrm{MAD}(\mH)=\frac{1}{|E|}\sum_{(i,j)\in E}\Bigl(1-\frac{\mH_i^{\top}\mH_j}{\lVert\mH_i\rVert_2\,\lVert\mH_j\rVert_2}\Bigr).
\end{equation}
A low MAD means neighbors point in similar directions and thus indicates smoothness. We use the neighbor variant rather than the global MADGap.

\textbf{3. Zero fraction}~\citep{park2025fallacy} is the share of (near-)zero entries in the embedding:
\begin{equation}
  z_\epsilon(\mH)=\frac{1}{|V|\,d}\sum_{i=1}^{|V|}\sum_{c=1}^{d}\1\bigl[\,|H_{ic}|<\epsilon\,\bigr].
\end{equation}
A high value signals \emph{zero collapse}, collapse towards the zero vector rather than a nonzero constant. It is $\approx0$ by construction when batch normalization (BN) is the last operation, so we interpret it only without BN.

\textbf{4. Feature norm}~\citep{Keriven2025} is the mean $\ell_2$ norm of the node embeddings:
\begin{equation}
  \nu(\mH)=\frac{1}{|V|}\sum_{i=1}^{|V|}\lVert\mH_i\rVert_2 .
\end{equation}
It shrinks under zero collapse and diverges under an exploding forward signal.

\subsection{Gradient ratio at initialization}
\label{app:g0}

Our convention of how we summarize the gradient flow of a run, is given by the log ratio of the gradient norms of the first, as well as the last, message-passing layer at initialization: 
\begin{equation}
  g_0=\log_{10}\frac{\|\nabla_{\bm W^{(1)}}\mathcal L\|}{\|\nabla_{\bm W^{(L)}}\mathcal L\|},
  \label{eq:g0}
\end{equation}
where $\|\nabla_{\bm W^{(\ell)}}\mathcal L\|$ is the $\ell_2$ norm of the gradient over all parameters of layer $\ell$ (weights, bias and, for GAT, this includes attention vectors), at he first optimizer step ($t=0$). For $g_0<0$ the gradient shrinks towards the input, vice versa, for $g_0>0$ it grows.

\textbf{Relation to signal-propagation theory.} \citep{poole2016exponential,schoenholz2017deep} studies how Mean-field theory can be used to analyze training behavior at depth in NNs. We refer our choice of naming conventions of vanishing, critical and exploding gradients: A network is classified by the factor $\chi_1$ by which each layer scales the mean squared gradient: ordered ($\chi_1<1$, vanishing), critical ($\chi_1=1$) or chaotic ($\chi_1>1$, exploding). With a constant per-layer factor, $g_0\approx\frac{L-1}{2}\log_{10}\chi_1$, so $g_0$ is the measured, cumulative counterpart of $\chi_1$. \citep{yang2019meanfield} further studies the Mean-field theory of BN, finding that BN makes gradients explode at initialization. In a ReLU network with BN the squared gradient norm grows by $\pi/(\pi-1)$ per layer in the large-batch limit, giving $0.083$ orders of magnitude per layer.

\textbf{Related gradient measures.} \citet{philipp2018exploding} define the gradient scale coefficient in MLPs \& Resnets at depth, which is to some extend comparable our studies over GNNs, especially in relation to Identity Paths and relates them to the exploding gradient problem. They define it as a Jacobian norm rescaled by the ratio of activation norms, and call gradients exploding when it grows exponentially with depth. For deep GCNs, \citet{wang2025exploring} studies Signal Propagation in relation to initialization: Choosing initialization variances so that the expected squared weight-gradient norms of the second and the second-to-last layer are equal. \citet{jaiswal2022old} studies how gradient flow can benefit the trainability of deep GCNs, by tracking the mean per-layer gradient norm during training. Gradient norms at initialization also serve as zero-cost proxies that rank architectures before training \citep{abdelfattah2021zero}. Our choice of $g_0$ is the simplest of these quantities: It needs only the logged per-layer gradients, so it exists for every run, but unlike the gradient scale coefficient it is not scale-invariant, because activation norms are not logged.

\textbf{Thresholds.} There is no objective threshold beyond which exploding gradients become pathological \citep{philipp2018exploding}. As a reporting convention we call a run \emph{vanishing} if $g_0<-2$, \emph{balanced} if $|g_0|\le2$ and \emph{exploding} if $g_0>2$. More than two orders of magnitude between the first and the last layer. Because $g_0$ is cumulative, this gives a per-layer rate of $\pm2/(L-1)$ orders of magnitude ($\pm0.29$ at $L=8$, $\pm0.032$ at $L=64$). A network at the mean-field BN rate crosses $g_0=2$ at $L\approx25$. 

\subsection{AFRC: choice hyperparameters}\label{app:afrc}
In our experiments, we set $n=20, h = l = 1$, which is of a similar order of magnitude to the hyperparameters used in \citep{fesser2024afrc}, although not tuned. Applying the heuristic proposed in \citep{fesser2024afrc}, however, increases $h$ and $l$ dramatically. For chameleon, the authors report the hyperparameters $n=3, h = l = 20$ for GCN after a grid search. Here n is the number of iterations, h is the number of edges added, and l is the number of edges removed. The heuristic meanwhile sets $n=1, h=4{,}161, l=3{,}158$, relative to 31,371 undirected edges in the original graph. Here we report AFRC results for $n = 20, h = l = 1$ and for $h$ and $l$ set using the proposed heuristic.

\begin{figure}[ht]
  \centering
  \includegraphics[width=\linewidth]{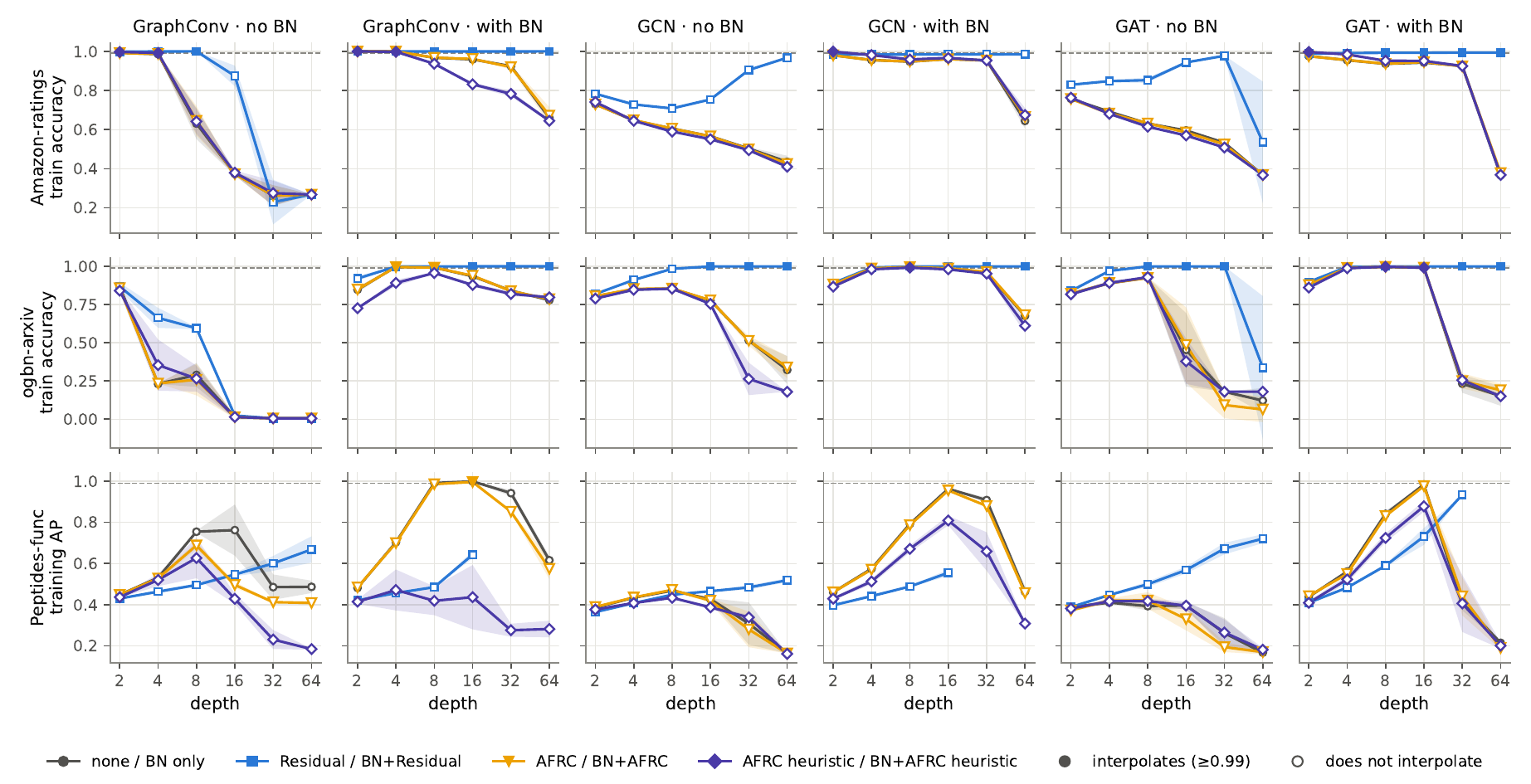}
  \caption{\textbf{AFRC: Final training accuracy against depth, main datasets}. Only AFRC, AFRC heuristic and residual, with and without BN. Layout as in Figure~\ref{fig:train-focus}.}
  \label{fig:app-afrc-train}
\end{figure}

\begin{figure}[ht]
  \centering
  \includegraphics[width=\linewidth]{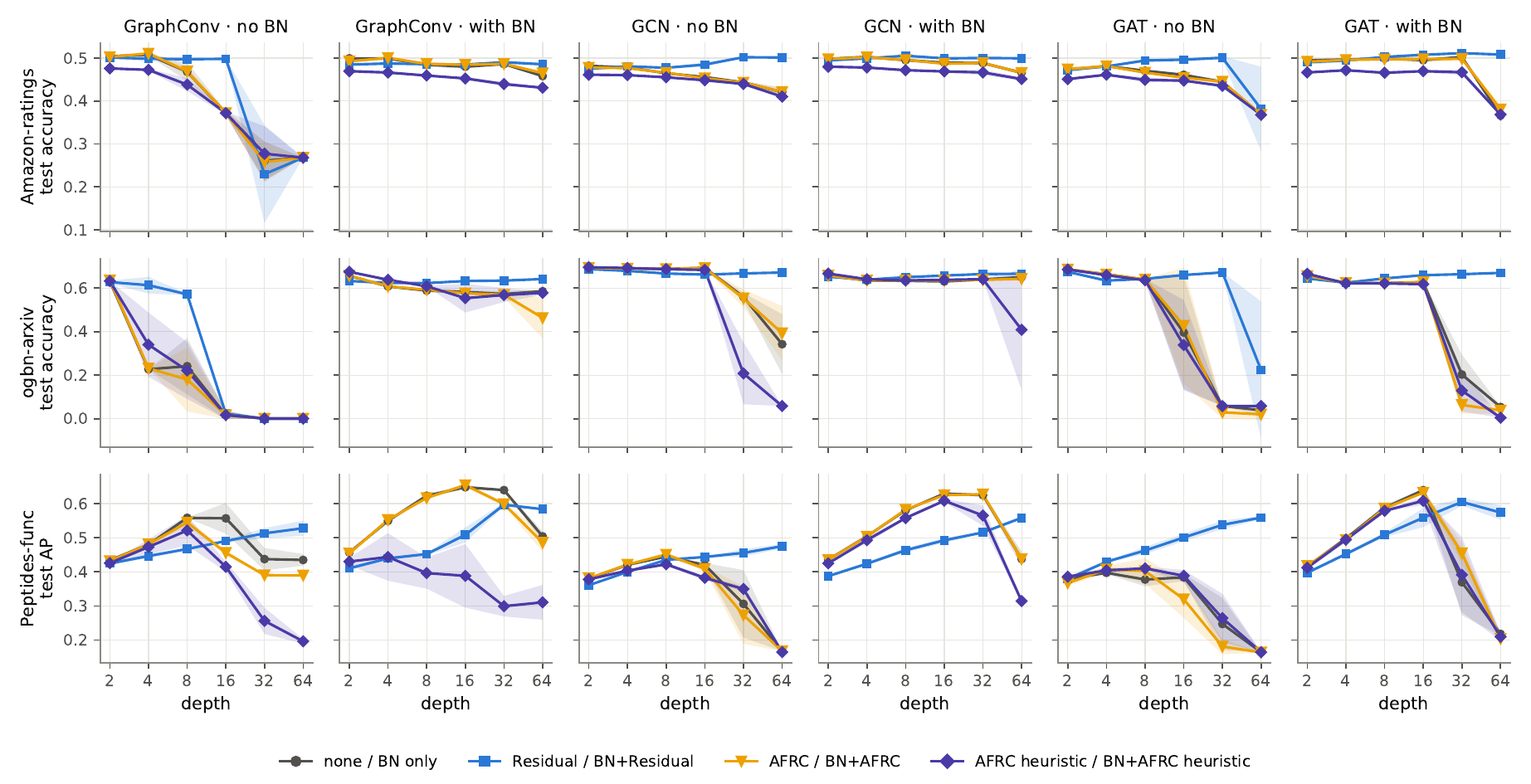}
  \caption{\textbf{AFRC: Final test accuracy against depth, main datasets}. Only AFRC, AFRC heuristic and residual, with and without BN. Layout as in Figure~\ref{fig:train-focus}.}
  \label{fig:app-afrc-test}
\end{figure}

\newpage
\section{Supplementary results for RQ1}\label{app:rq1}

\subsection{Trainability frontier}
\begin{figure}[h]
  \centering
  \includegraphics[width=0.9\linewidth]{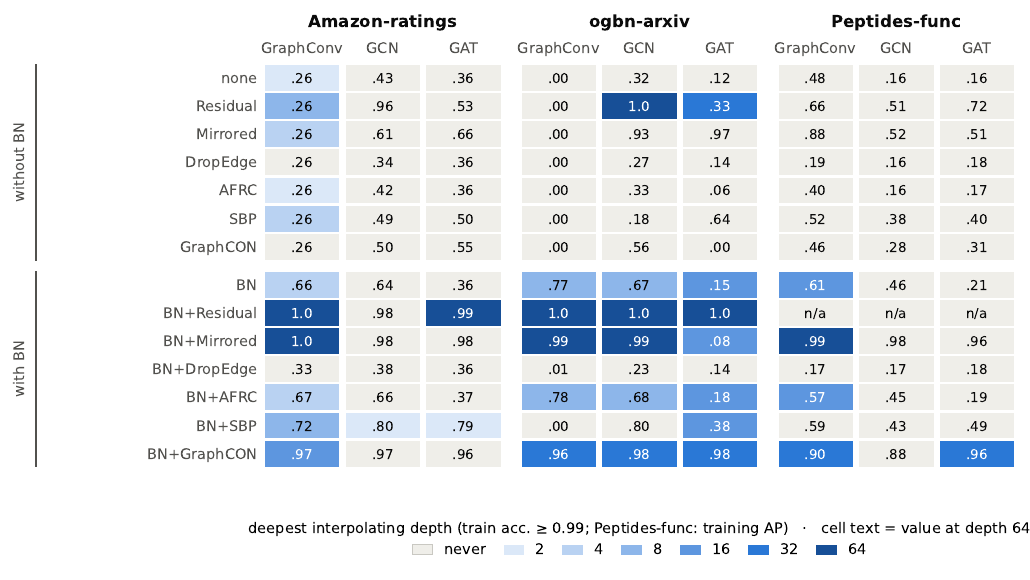}
  \caption{\textbf{Trainability frontier.} Colour indicates deepest depth at which the configuration interpolates (seed-mean training accuracy $\geq0.99$). Only BN combined with an identity path (Residual, Mirrored, GraphCON) keeps training accuracy near 1 at depth 64 across datasets and architectures (on Peptides-func deep BN + Residual have undefined AP). GCN on Amazon-ratings and all architectures on Peptides-func sit at 0.95--0.98, just below $\tau=0.99$ (Appendix~\ref{app:tau}).}
  \label{fig:app-frontier}
\end{figure}

\subsection{Training accuracy against depth}
\begin{figure}[ht]
  \centering
  \includegraphics[width=\linewidth]{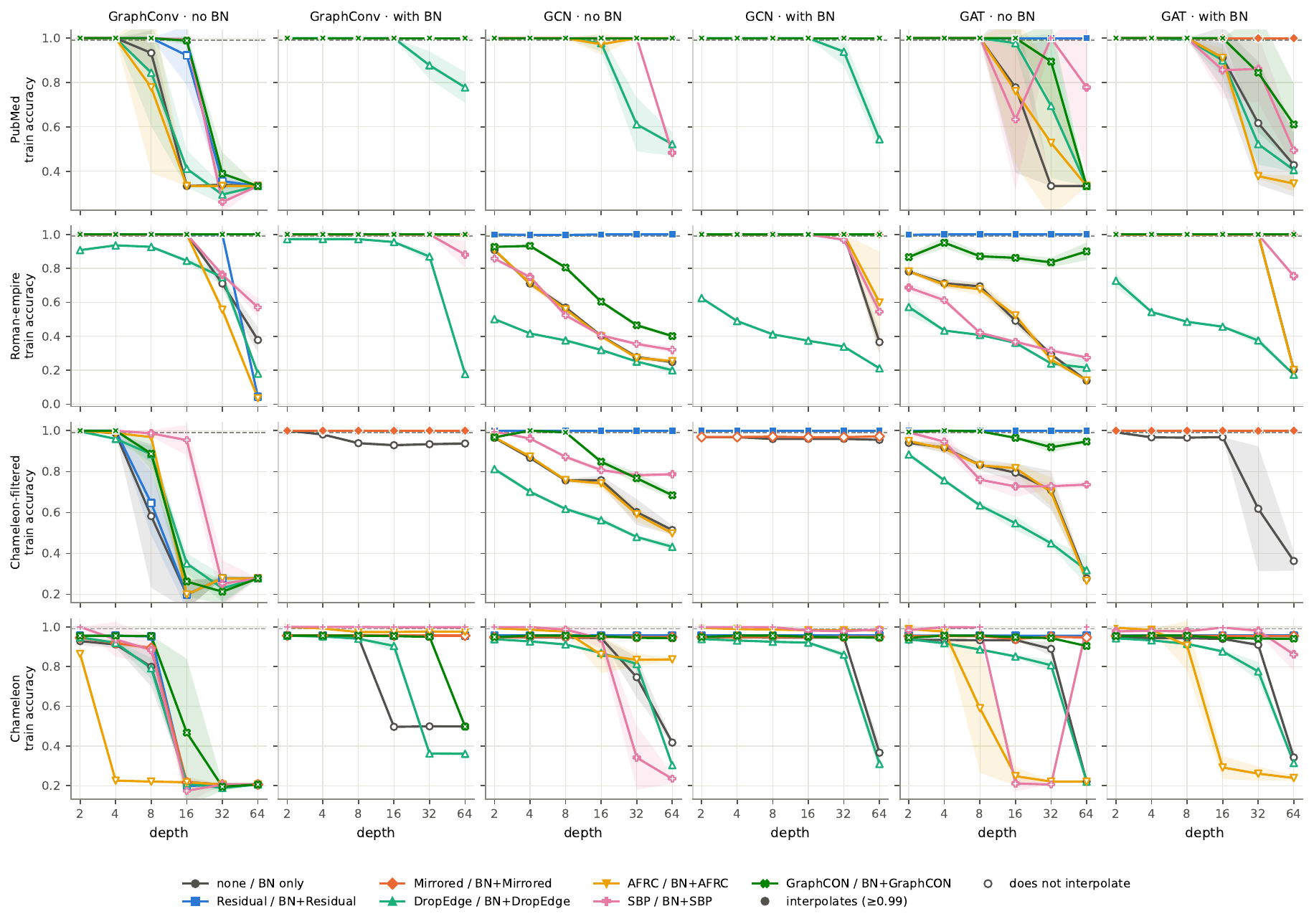}
  \caption{\textbf{Final training accuracy against depth, PubMed, Roman-empire, Chameleon-filtered and Chameleon}, $p=0$. On Chameleon, curves saturate at the duplicate-node ceiling of 0.956 unless the strategy modifies the graph (SBP, AFRC). Layout as in Figure~\ref{fig:train-focus}.}
  \label{fig:app-train-appendix}
\end{figure}

Figure~\ref{fig:train-focus} in the main text shows the main datasets. Training accuracies for the supplementary datasets are shown here (Figure~\ref{fig:app-train-appendix}).

\subsection{Dropout}\label{app:dropout}
\begin{figure}[h]
  \centering
  \includegraphics[width=\linewidth]{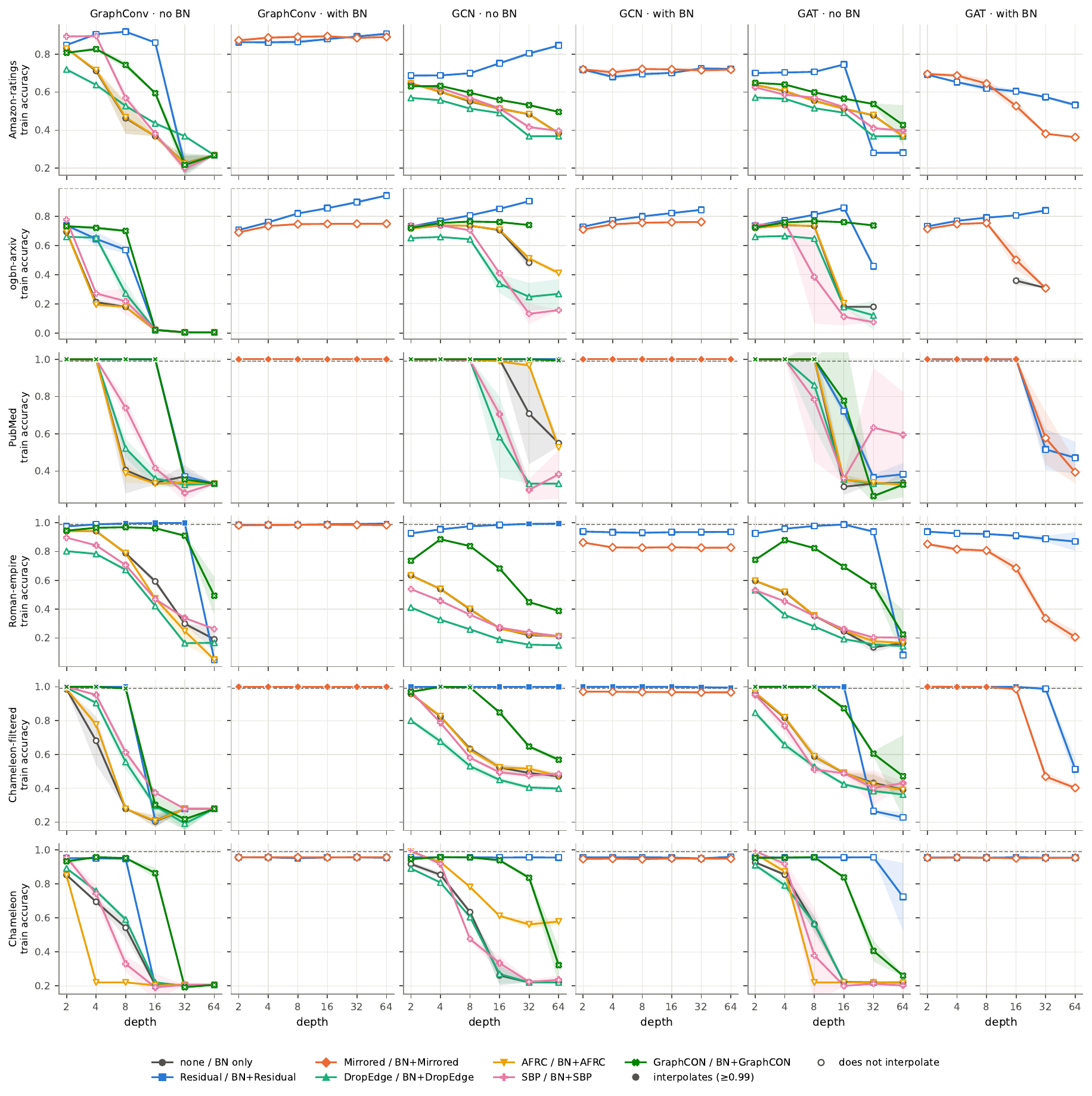}
  \caption{\textbf{Final training accuracy against depth with dropout $p=0.5$}, all datasets. Training accuracy is measured with dropout active. Layout as in Figure~\ref{fig:train-focus}.}
  \label{fig:app-train-p05}
\end{figure}

With dropout $p=0.5$, training accuracy (measured with dropout active) falls by 0.104 on average over matched configurations (median $-0.041$), and the interpolating range shrinks for every strategy (Figure~\ref{fig:app-train-p05}). BN alone and BN + most strategies was not swept with dropout. Dropout does not improve final test accuracy in matched configurations (979 pairs, median difference 0.000, Wilcoxon $p=0.084$); only Roman-empire ($+0.065$) and ogbn-arxiv ($+0.02$) gain.

\subsection{Chameleon: the training accuracy ceiling, and what exceeds it}\label{app:chameleon}
On Chameleon every configuration that leaves the graph and labels untouched stays at or below 0.956, the duplicate-node ceiling, so none interpolates at $\tau=0.99$. Relative to the ceiling (0.951), we see the same pattern as for the main datasets. BN+Residual reaches the ceiling at depth 64 with all three architectures, BN+Mirrored with two, and plain Residual with GCN and GAT, while no intervention, DropEdge and BN alone fall to 0.21--0.50. Only SBP and AFRC exceed the ceiling (up to 1.000), because they change the graph the model sees: SBP signs edges between training nodes by their labels, and the AFRC routine rebuilds Chameleon's directed graph as undirected without self-loops. Their apparent advantage on Chameleon is therefore an artifact of the dataset, not evidence of better trainability.

\subsection{Sensitivity to the interpolation threshold}\label{app:tau}
\begin{figure}[h]
  \centering
  \includegraphics[width=0.75\linewidth]{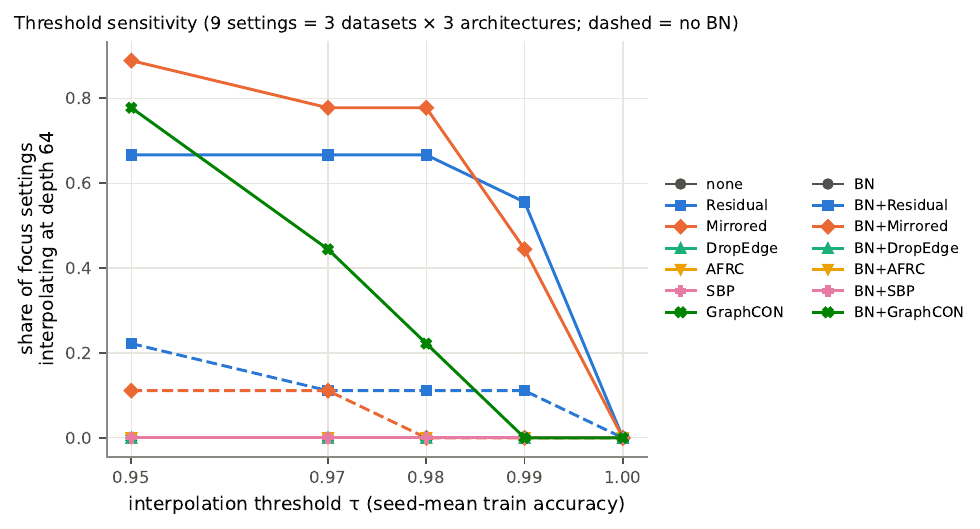}
  \caption{\textbf{Threshold sensitivity.} Share of the nine main dataset--architecture settings whose configuration interpolates at depth 64, as a function of $\tau$. BN+GraphCON moves from 0/9 at $\tau=0.99$ to 9/9 at $\tau=0.95$.}
  \label{fig:app-tau}
\end{figure}

Figure \ref{fig:app-tau}.

\textbf{Seed agreement.} The binary label is sensitive near the threshold. Seeds disagree on whether a configuration interpolates in 48 of 1{,}759 configurations at $p=0$ (5 configurations had undefined AP and are ignored). 105 configurations have a seed-mean training accuracy (AP on Peptides-func) in $[0.97,0.99)$: 43 on Amazon-ratings, where GCN with BN + Residual leaves 180--200 of 12{,}246 training nodes misclassified at every depth, 23 on Chameleon, 16 on ogbn-arxiv, 10 on Peptides-func, and 13 on the remaining datasets.

\subsection{Learning-rate sensitivity}
\label{app:lr-sensitivity}

\begin{figure}[ht]
    \centering
    \includegraphics[width=\linewidth]{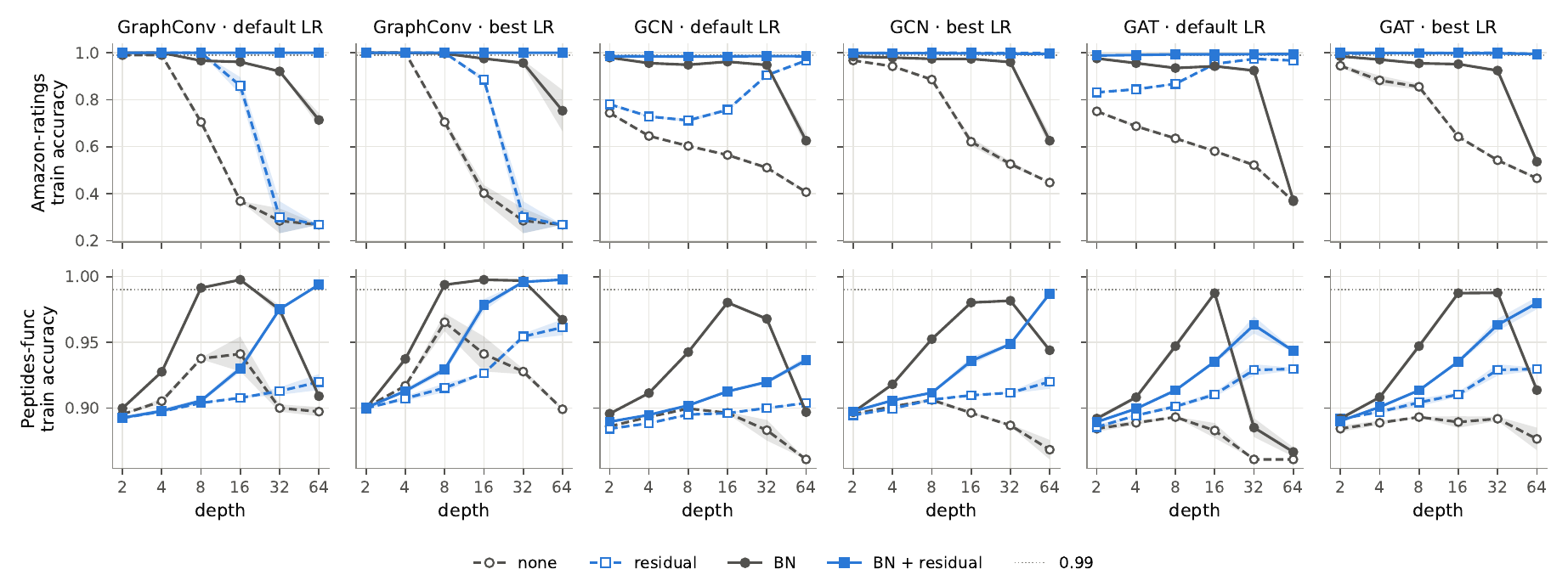}
    \caption{Final training accuracy over depth at the default learning rate ($10^{-3}$) and at the best of five learning rates, chosen per point by training accuracy. Mean of two seeds. Points with a failed seed are omitted, which affects BN + residual at depths 32 and 64 on Peptides-func.}
    \label{fig:lr-train}
\end{figure}

The study was limited in terms of compute resources and the capacity to tune the learning rate for each individual configuration. Instead the main experiments use a fixed learning rate per dataset: $10^{-2}$ on ogbn-arxiv, PubMed and Chameleon and $10^{-3}$ on all others, and results are interpreted given a certain learning rate for a certain dataset. 
To see whether our conclusions depend on this choice of learning rate, we train models with no intervention, residual connections, BatchNorm (BN), and BN with residual connections at five learning rates from $10^{-4}$ to $10^{-2}$, on Amazon-ratings and Peptides-func (default $10^{-3}$), with two seeds each. Figure~\ref{fig:lr-train} compares the default with the best learning rate, chosen per configuration, by training accuracy for the chosen 4 strategies.
The results generally agree in terms of the monotonicity of the curves and the relative training accuracies of the different interventions, with the exception that residual connections achieve a much higher training accuracy and consistently interpolates on Amazon-ratings for GCN and GAT.

\begin{figure}[ht]
    \centering
    \includegraphics[width=\linewidth]{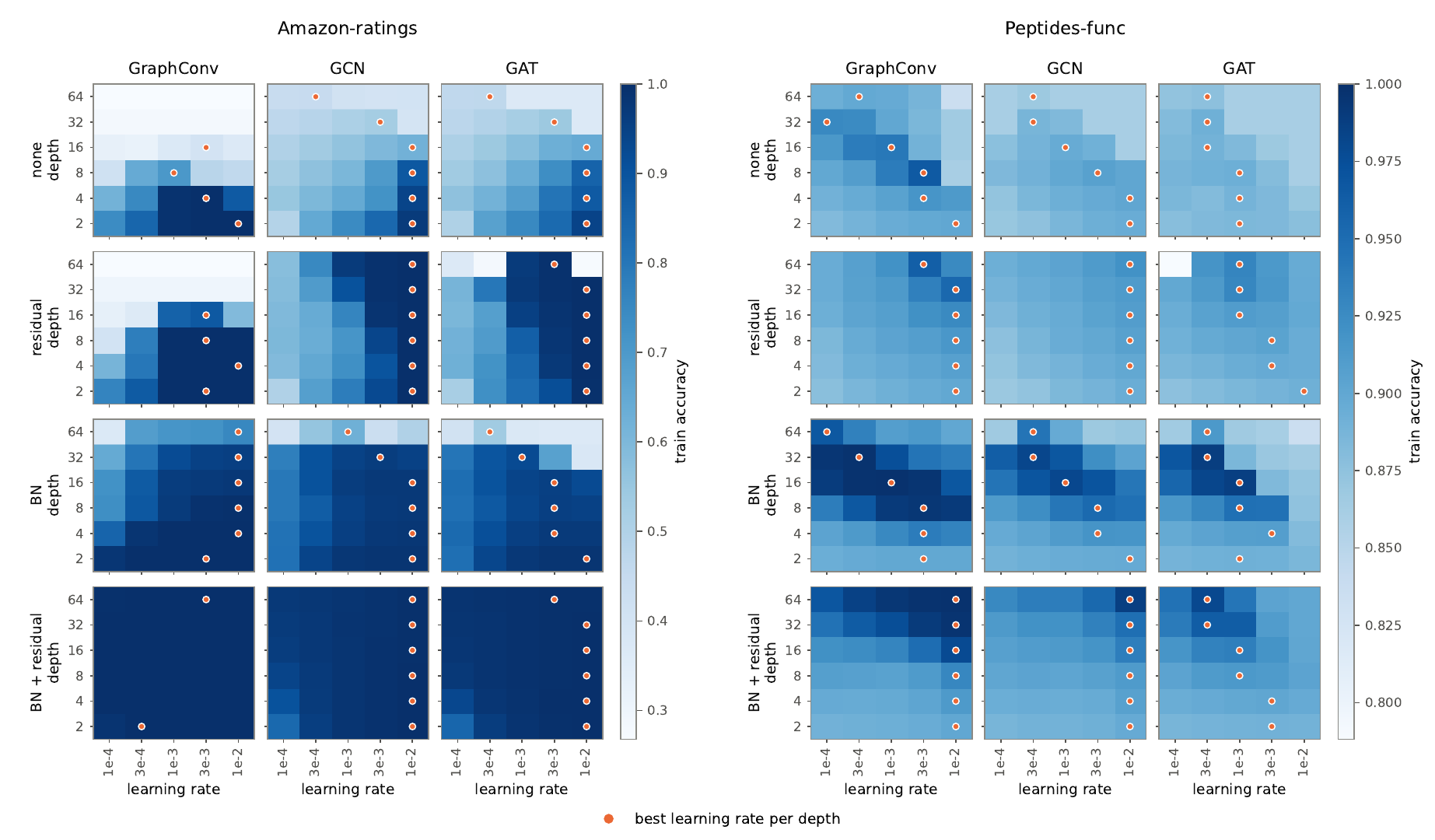}
    \caption{Final training accuracy for each learning rate and depth (mean of two seeds). Dots mark the best learning rate per depth. Hatched cells have at least one failed seed.}
    \label{fig:lr-heatmap}
\end{figure}

\begin{figure}[ht]
    \centering
    \includegraphics[width=0.75\linewidth]{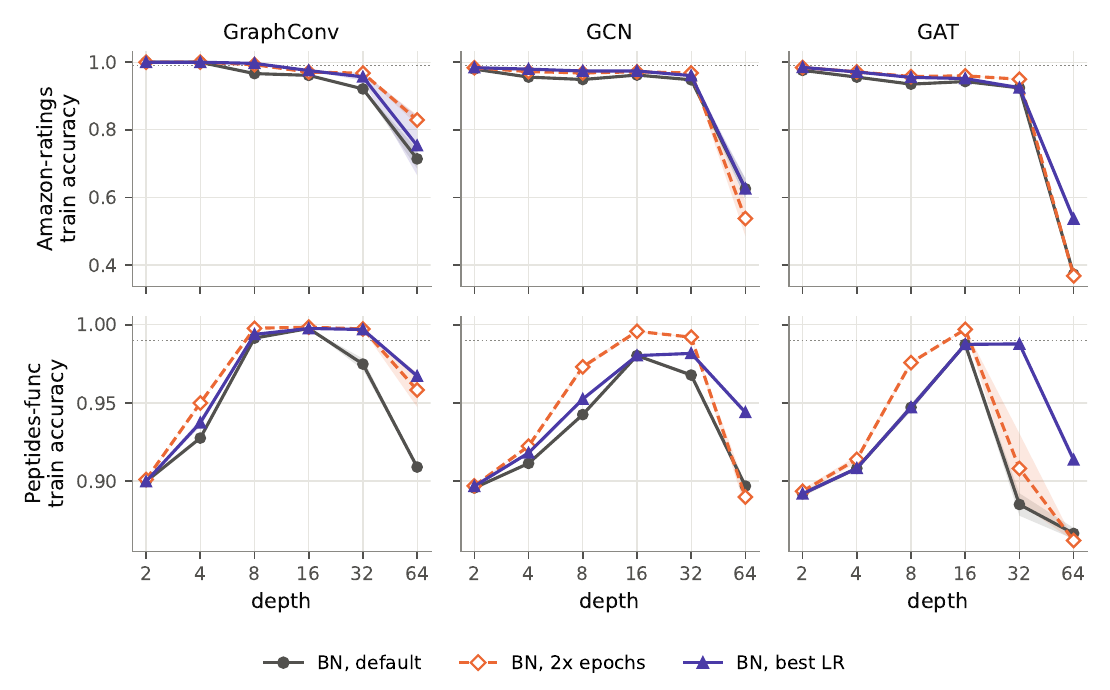}
    \caption{Training accuracy of BN models at the default settings, with twice the number of epochs, and with the best learning rate. Mean of two seeds.}
    \label{fig:lr-budget}
\end{figure}

Figure~\ref{fig:lr-heatmap} shows that without residual connections, the best learning rate decreases with depth in most cases, so a fixed learning rate can overstate the degradation of deep models. For example on Peptides-func, a GAT with BN at depth 32 improves from $0.885$ to $0.988$ when the learning rate is lowered to $3 \cdot 10^{-4}$. 
Neither tuning nor doubling the number of epochs removes the drop of BN models at depth 64 (Figure~\ref{fig:lr-budget}). 
On Peptides-func, most runs with BN and residual connections at depths 32 and 64 are missing because of non-finite outputs.

\newpage
\section{Supplementary results for RQ2}\label{app:rq2}

\subsection{Full diagnostics table}
\begin{table}[h]
  \centering\small
  \caption{\textbf{Diagnostics of interpolation.} (a) Median Spearman $\rho$ between final-epoch metric and final training accuracy within (dataset $\times$ architecture) groups ($n=21$, all seven datasets), pooled over interventions, depths and seeds, 95\% cluster-bootstrap CIs. Diverged runs excluded. The BN + identity path column uses 17 of the 21 groups: in the other four, all runs reach a training accuracy of 1.0, so $\rho$ is undefined. Identity path: Residual, Mirrored or GraphCON. Zero fraction is $\approx0$ by construction with BN. (b) AUC for predicting that a run interpolates (final training accuracy $\geq0.99$), main datasets, $p=0$, depth $\geq16$, averaged over dataset $\times$ architecture $\times$ depth strata (weighted by size). The $g_0$ rows exclude runs with non-finite gradients. On Peptides-func, training accuracy is average precision (AP).}
  \label{tab:app-diagnostics}
  \begin{tabular}{lcccc}
    \multicolumn{5}{l}{\emph{(a) Correlation with training accuracy}}\\
    \toprule
    metric & all models & without BN & with BN & BN + identity path \\
    \midrule
    Effective rank          & $+0.70$ [$+0.44,+0.74$] & $+0.73$ [$+0.60,+0.84$] & $+0.38$ [$+0.15,+0.54$] & $+0.04$ [$-0.39,+0.12$] \\
    Zero fraction           & $-0.40$ [$-0.56,-0.24$] & $-0.66$ [$-0.72,-0.59$] & -- & -- \\
    Dirichlet energy        & $+0.22$ [$+0.00,+0.45$] & $+0.45$ [$+0.21,+0.59$] & $+0.34$ [$-0.02,+0.48$] & $+0.38$ [$+0.16,+0.54$] \\
    DE$/\lVert h\rVert^2$   & $+0.08$ [$-0.14,+0.27$] & $+0.02$ [$-0.27,+0.18$] & $-0.08$ [$-0.25,+0.19$] & $+0.15$ [$-0.23,+0.41$] \\
    Feature norm            & $+0.18$ [$+0.11,+0.43$] & $+0.45$ [$+0.21,+0.62$] & $+0.40$ [$+0.22,+0.55$] & $+0.46$ [$+0.13,+0.61$] \\
    MAD                     & $+0.40$ [$+0.24,+0.46$] & $+0.20$ [$+0.10,+0.44$] & $+0.24$ [$+0.11,+0.49$] & $+0.08$ [$-0.13,+0.37$] \\
    \bottomrule
  \end{tabular}

  \vspace{1.2em}

  \begin{tabular}{lc}
    \multicolumn{2}{l}{\emph{(b) Predicting interpolation (AUC)}}\\
    \toprule
    predictor & AUC \\
    \midrule
    Family label: number of \{BN, identity path\} (0/1/2) & 0.92 \\
    Effective rank, final epoch                         & 0.81 \\
    \quad within BN + identity path                     & 0.38 \\
    $-|g_0|$ (gradient ratio at init.)                  & 0.74 \\
    \quad within BN + identity path                     & 0.66 \\
    \midrule
    \emph{Reference:} training accuracy at 10\% of the budget & 0.98 \\
    \bottomrule
  \end{tabular}
\end{table}

\newpage
\subsection{Gradient regimes}\label{app:grad_regime}
Tables \ref{tab:gradregimes}, \ref{tab:gradstrategies} and \ref{tab:gradinterpolation}. 

\begin{table}[ht]
\centering
\small
\caption{Gradient regimes at initialization: vanishing ($g_0 < -2$), balanced ($|g_0| \leq 2$) and exploding ($g_0 > 2$). Percentages exclude runs with non-finite gradients, counted in the last column.}
\label{tab:gradregimes}
\begin{tabular}{lrrrrrr}
\toprule
Group & Depth & Vanishing & Balanced & Exploding & Median $g_0$ [25--75\%] & Non-finite \\
\midrule
Without BN & 2 & 0\% & 100\% & 0\% & $0.0$ [$-0.1$, $0.1$] & 0/189 \\
 & 4 & 0\% & 100\% & 0\% & $-0.1$ [$-0.2$, $0.0$] & 0/189 \\
 & 8 & 3\% & 95\% & 2\% & $-0.2$ [$-0.5$, $0.0$] & 0/189 \\
 & 16 & 22\% & 78\% & 0\% & $-0.5$ [$-1.8$, $-0.1$] & 21/189 \\
 & 32 & 54\% & 46\% & 0\% & $-2.7$ [$-4.7$, $-0.3$] & 36/188 \\
 & 64 & 63\% & 33\% & 4\% & $-6.6$ [$-10.1$, $-0.3$] & 42/189 \\
\midrule
BN, no identity path & 2 & 0\% & 100\% & 0\% & $0.2$ [$0.1$, $0.6$] & 0/108 \\
 & 4 & 0\% & 97\% & 3\% & $0.3$ [$0.2$, $0.7$] & 0/108 \\
 & 8 & 0\% & 97\% & 3\% & $0.8$ [$0.4$, $1.1$] & 0/108 \\
 & 16 & 0\% & 84\% & 16\% & $1.5$ [$1.0$, $1.8$] & 0/108 \\
 & 32 & 0\% & 4\% & 96\% & $2.9$ [$2.3$, $3.3$] & 3/108 \\
 & 64 & 0\% & 0\% & 100\% & $5.5$ [$5.0$, $6.6$] & 3/108 \\
\midrule
BN + identity path & 2 & 0\% & 100\% & 0\% & $0.3$ [$0.2$, $0.4$] & 0/81 \\
 & 4 & 0\% & 100\% & 0\% & $0.4$ [$0.3$, $0.6$] & 0/81 \\
 & 8 & 0\% & 98\% & 2\% & $0.6$ [$0.4$, $1.0$] & 0/81 \\
 & 16 & 0\% & 91\% & 9\% & $0.8$ [$0.6$, $1.4$] & 0/81 \\
 & 32 & 0\% & 75\% & 25\% & $1.3$ [$0.7$, $2.0$] & 0/81 \\
 & 64 & 0\% & 50\% & 50\% & $2.0$ [$0.9$, $3.1$] & 0/80 \\
\bottomrule
\end{tabular}
\end{table}

\begin{table}[ht]
\centering
\small
\caption{Median $g_0$ [min, max] per strategy at depth 64, over three datasets and three seeds. GraphConv without BN is omitted, as most of its runs have non-finite gradients.}
\label{tab:gradstrategies}
\begin{tabular}{lrrrrr}
\toprule
 & \multicolumn{2}{c}{Without BN} & \multicolumn{3}{c}{With BN} \\
\cmidrule(lr){2-3} \cmidrule(lr){4-6}
Strategy & GCN & GAT & GCN & GAT & GraphConv \\
\midrule
None & $-10.1$ [$-10.5$, $-8.3$] & $-10.1$ [$-10.5$, $-7.7$] & $5.0$ [$4.5$, $5.4$] & $4.9$ [$4.8$, $5.8$] & $6.6$ [$4.5$, $8.3$] \\
DropEdge & $-9.9$ [$-10.5$, $-8.3$] & $-10.2$ [$-10.6$, $-7.8$] & $5.1$ [$5.0$, $6.6$] & $5.5$ [$5.0$, $6.4$] & $6.5$ [$6.1$, $7.8$] \\
AFRC & $-10.1$ [$-10.5$, $-8.3$] & $-10.1$ [$-10.5$, $-7.7$] & $4.9$ [$4.5$, $5.5$] & $5.0$ [$4.7$, $5.8$] & $6.4$ [$4.6$, $7.7$] \\
SBP & $-9.4$ [$-11.9$, $-2.4$] & $-11.8$ [$-12.9$, $-9.2$] & $6.6$ [$6.1$, $7.2$] & $6.6$ [$5.9$, $6.7$] & $5.8$ [$4.9$, $6.7$] \\
\midrule
Residual & $-0.5$ [$-0.7$, $-0.3$] & $3.1$ [$-0.4$, $5.5$] & $1.1$ [$0.7$, $3.3$] & $1.5$ [$0.9$, $4.9$] & $0.9$ [$0.3$, $3.5$] \\
Mirrored & $0.2$ [$0.0$, $0.3$] & $0.2$ [$0.0$, $0.3$] & $0.7$ [$0.4$, $1.4$] & $0.8$ [$0.7$, $1.9$] & $1.9$ [$1.0$, $3.7$] \\
GraphCON & $-6.0$ [$-6.7$, $-4.5$] & $-6.0$ [$-6.7$, $-4.6$] & $2.7$ [$2.2$, $4.2$] & $2.8$ [$2.2$, $4.2$] & $3.4$ [$3.1$, $4.8$] \\
\bottomrule
\end{tabular}
\end{table}

\begin{table}[ht]
\centering
\small
\caption{Share of runs at depth $\geq 16$ that interpolate, by gradient regime at initialization (Table~\ref{tab:gradregimes}). Runs with undefined training AP are excluded.}
\label{tab:gradinterpolation}
\begin{tabular}{lrrr}
\toprule
Regime & All runs & Without BN & With BN \\
\midrule
Vanishing & 0\% (0/212) & 0\% (0/212) & -- \\
Balanced & 25\% (129/518) & 7\% (17/249) & 42\% (112/269) \\
Exploding & 6\% (17/280) & 17\% (1/6) & 6\% (16/274) \\
Non-finite & 0\% (0/105) & 0\% (0/99) & 0\% (0/6) \\
\bottomrule
\end{tabular}
\end{table}

\subsection{Collapse rates at initialization}
\begin{figure}[h]
  \centering
  \includegraphics[width=\linewidth]{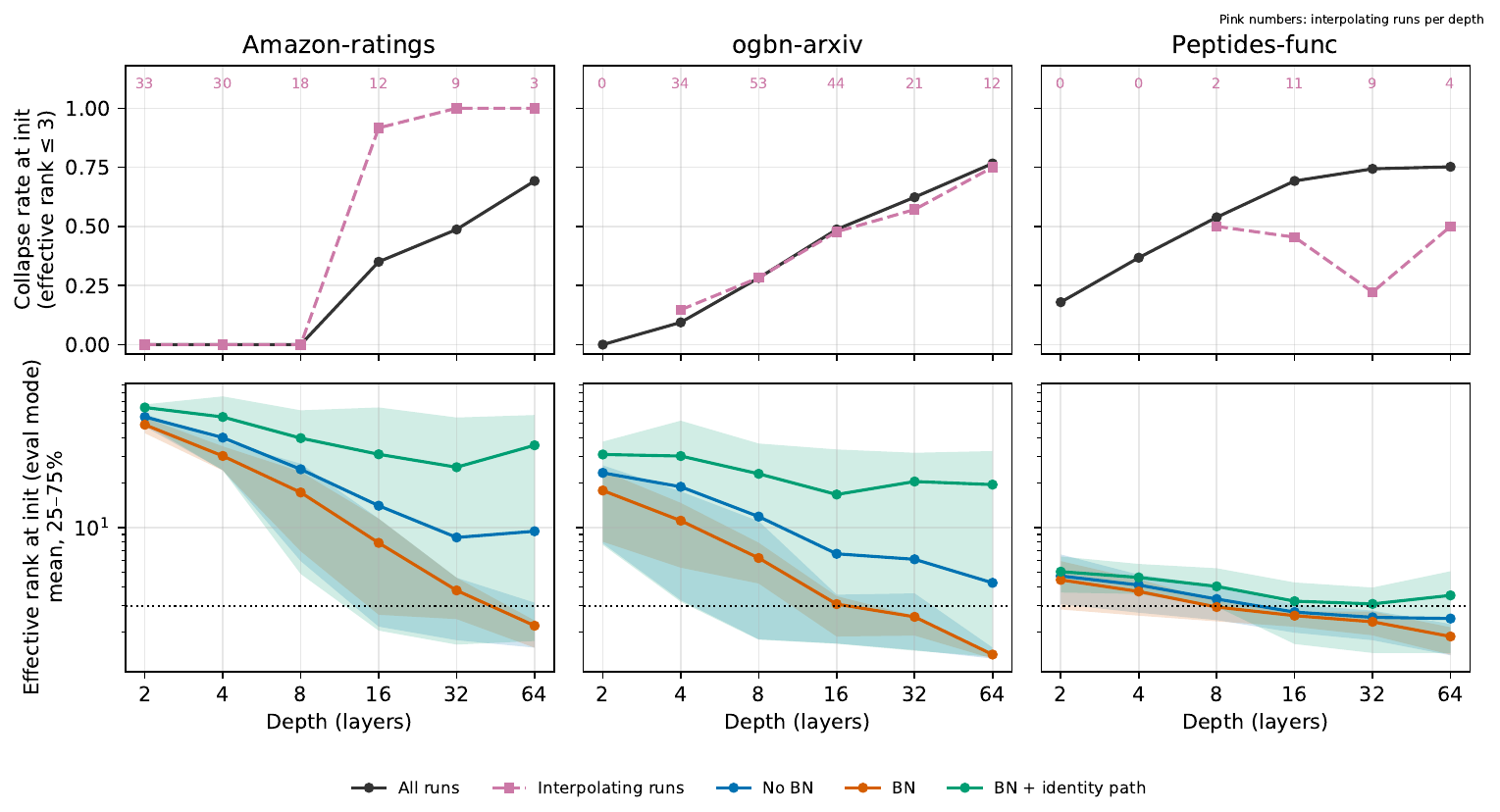}
  \caption{\textbf{Mean effective rank at initialization}. Pink numbers in the top row correspond to number of interpolating runs per depth.}
  \label{fig:app-init-collapse}
\end{figure}

Table \ref{tab:init-collapse-eval-by-depth} and Figure \ref{fig:app-init-collapse}.

\begin{table}[h]
\centering
\caption{\textbf{Rank collapse at initialization} by depth (eval mode). A run is collapsed if its effective rank is at most 3. Non-finite runs are excluded.}
\label{tab:init-collapse-eval-by-depth}
\begin{tabular}{lrrrrrr}
\toprule
 & \multicolumn{3}{c}{Collapse rate} & \multicolumn{3}{c}{Mean effective rank} \\
\cmidrule(lr){2-4} \cmidrule(lr){5-7}
Depth & Amazon-ratings & ogbn-arxiv & Peptides-func & Amazon-ratings & ogbn-arxiv & Peptides-func \\
\midrule
2 & 0.0\% & 0.0\% & 17.9\% & 55.3 & 23.3 & 4.7 \\
4 & 0.0\% & 9.4\% & 36.8\% & 40.5 & 19.1 & 4.1 \\
8 & 0.0\% & 28.2\% & 53.8\% & 25.8 & 12.7 & 3.4 \\
16 & 35.0\% & 48.7\% & 69.2\% & 16.1 & 7.9 & 2.8 \\
32 & 48.7\% & 62.3\% & 74.4\% & 11.0 & 8.3 & 2.6 \\
64 & 69.2\% & 76.6\% & 75.2\% & 13.3 & 6.7 & 2.5 \\
\midrule
All & 22.9\% & 33.4\% & 54.6\% & 27.8 & 13.7 & 3.4 \\
\bottomrule
\end{tabular}
\end{table}

\subsection{Collapse metrics against depth}\label{sec:AEfficacy_of_oversmoothing}
\begin{figure}[h]
  \centering
  \includegraphics[width=\linewidth]{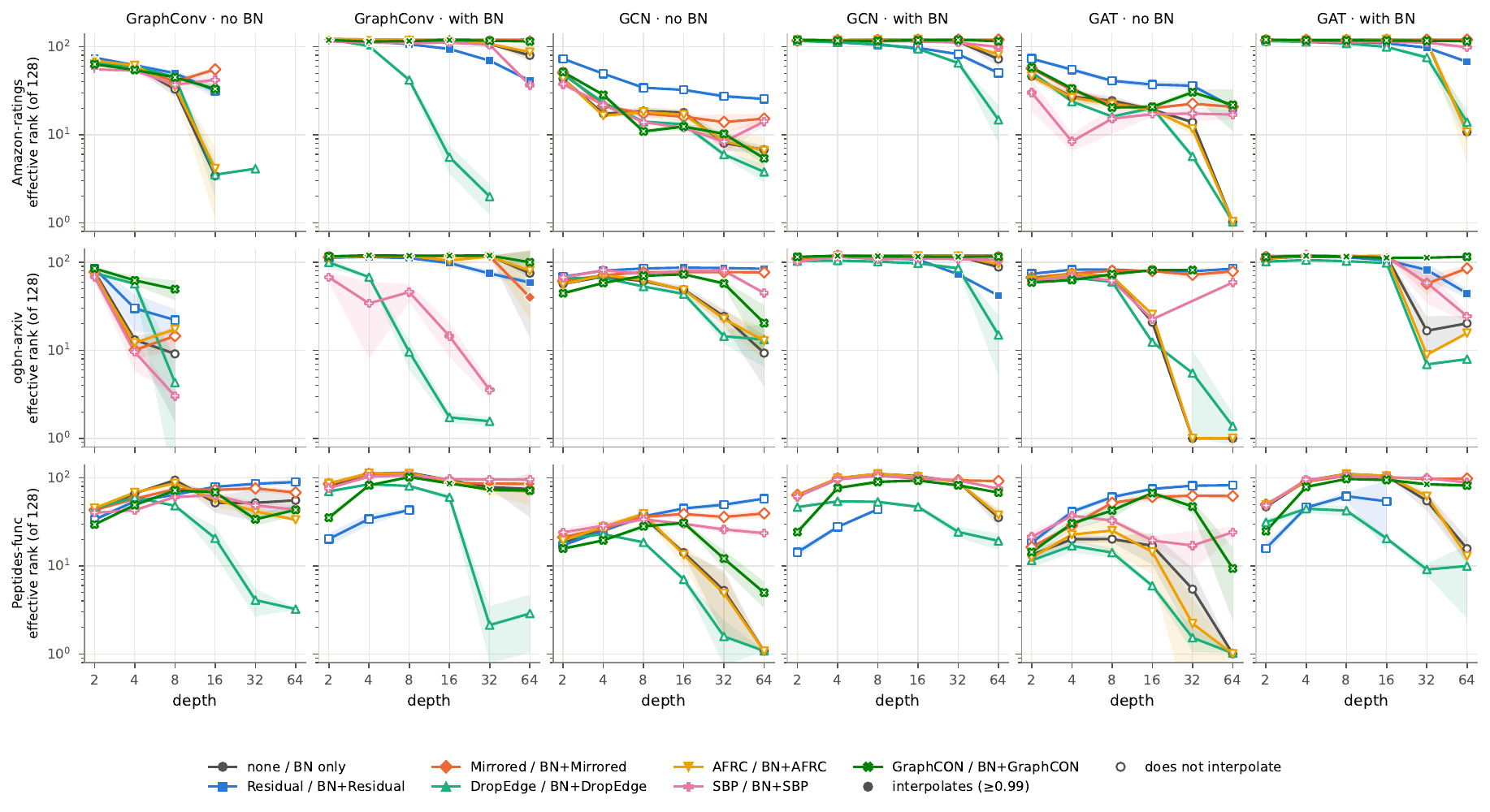}
  \caption{\textbf{Effective rank} of the final-layer embedding (log scale, maximum 128). BN models keep a high rank, including some that do not interpolate; at depth 64 the median over BN+identity-path configurations is 62, not full rank. Layout as in Figure~\ref{fig:train-focus}.}
  \label{fig:app-erank}
\end{figure}

\begin{figure}[h]
  \centering
  \includegraphics[width=\linewidth]{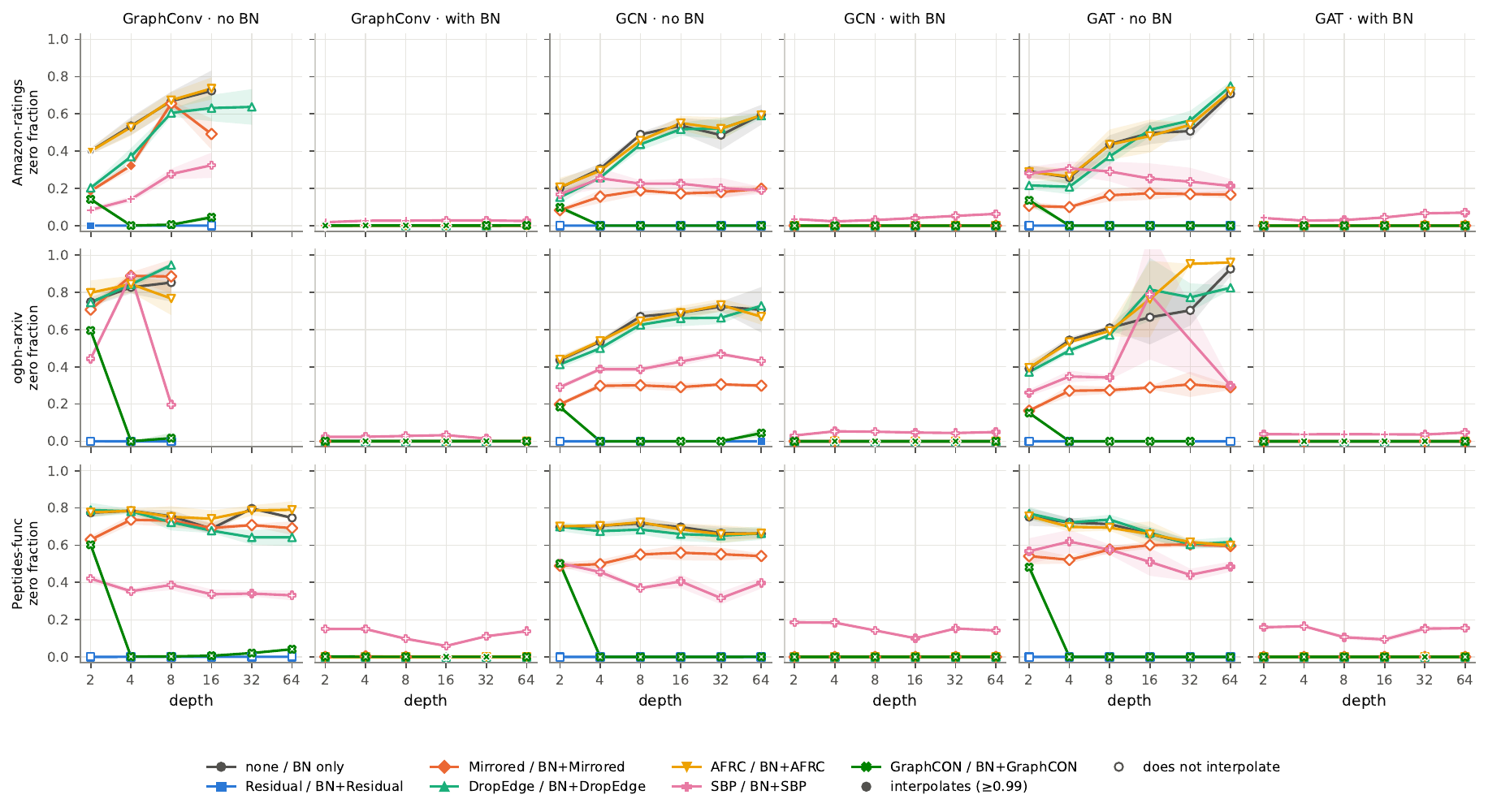}
  \caption{\textbf{Zero fraction.} With BN it is $\approx0$ by construction. GraphConv curves without BN fall back to 0 at depth 32-64 because those runs overflow, so the value is not meaningful there.}
  \label{fig:app-zerofrac}
\end{figure}

\begin{figure}[h]
  \centering
  \includegraphics[width=\linewidth]{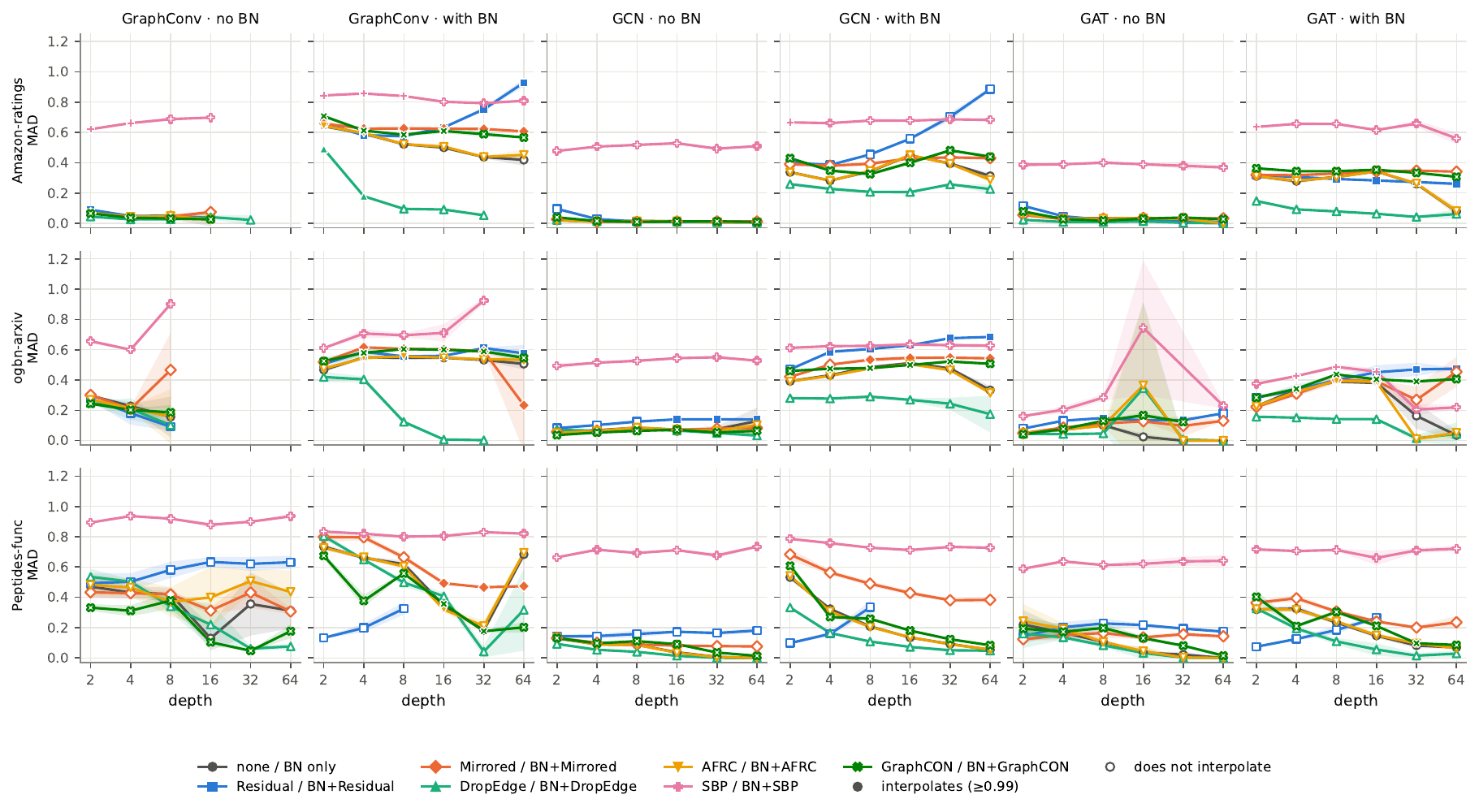}
  \caption{\textbf{MAD.} MAD is high for SBP by construction, also where SBP fails to interpolate.}
  \label{fig:app-mad}
\end{figure}

\begin{figure}[h]
  \centering
  \includegraphics[width=\linewidth]{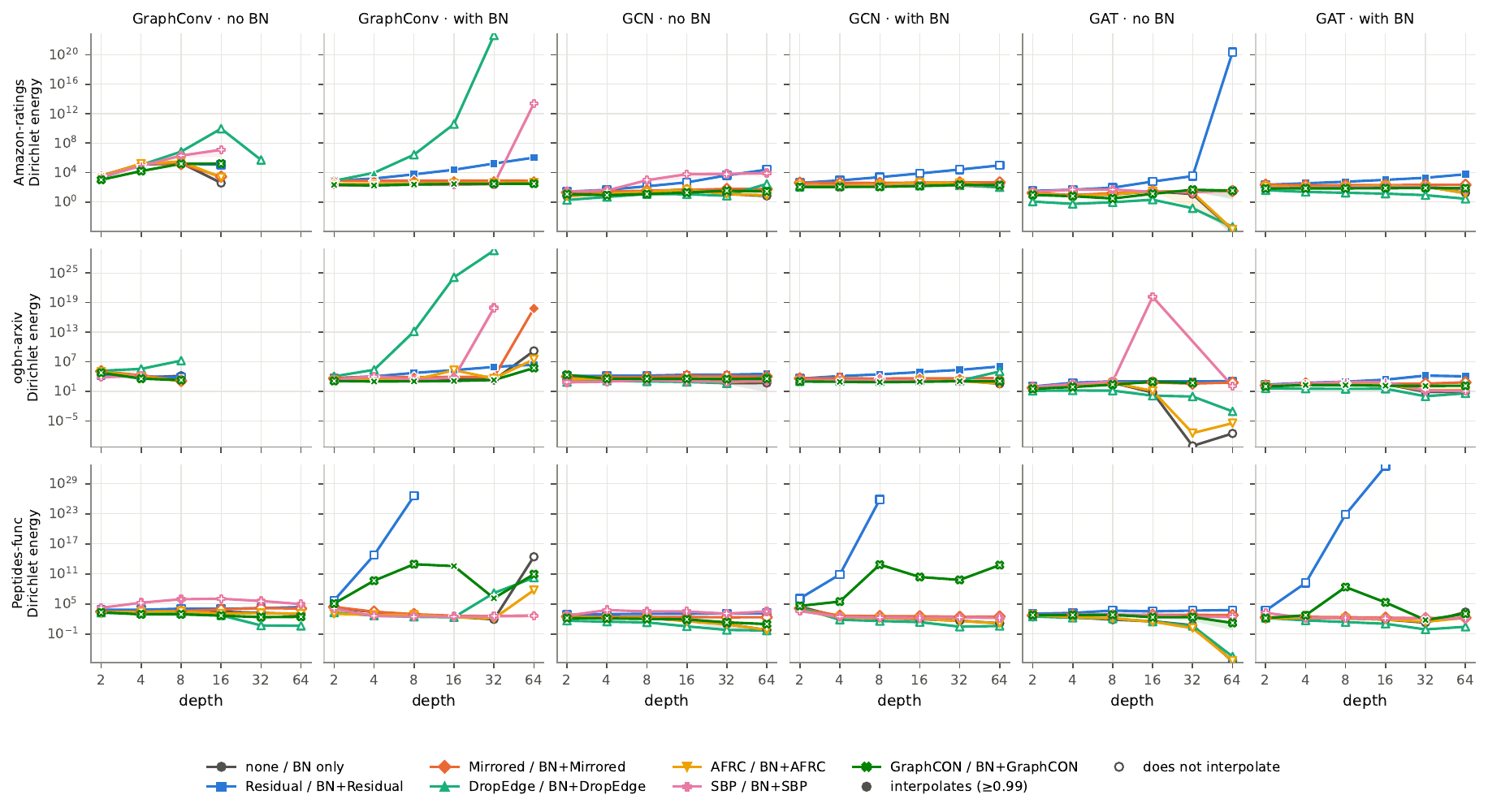}
  \caption{\textbf{Dirichlet energy} (log scale). The energy grows with depth for several interpolating BN models because their feature norm grows (Figure~\ref{fig:app-featnorm}).}
  \label{fig:app-dirichlet}
\end{figure}

\begin{figure}[h]
  \centering
  \includegraphics[width=\linewidth]{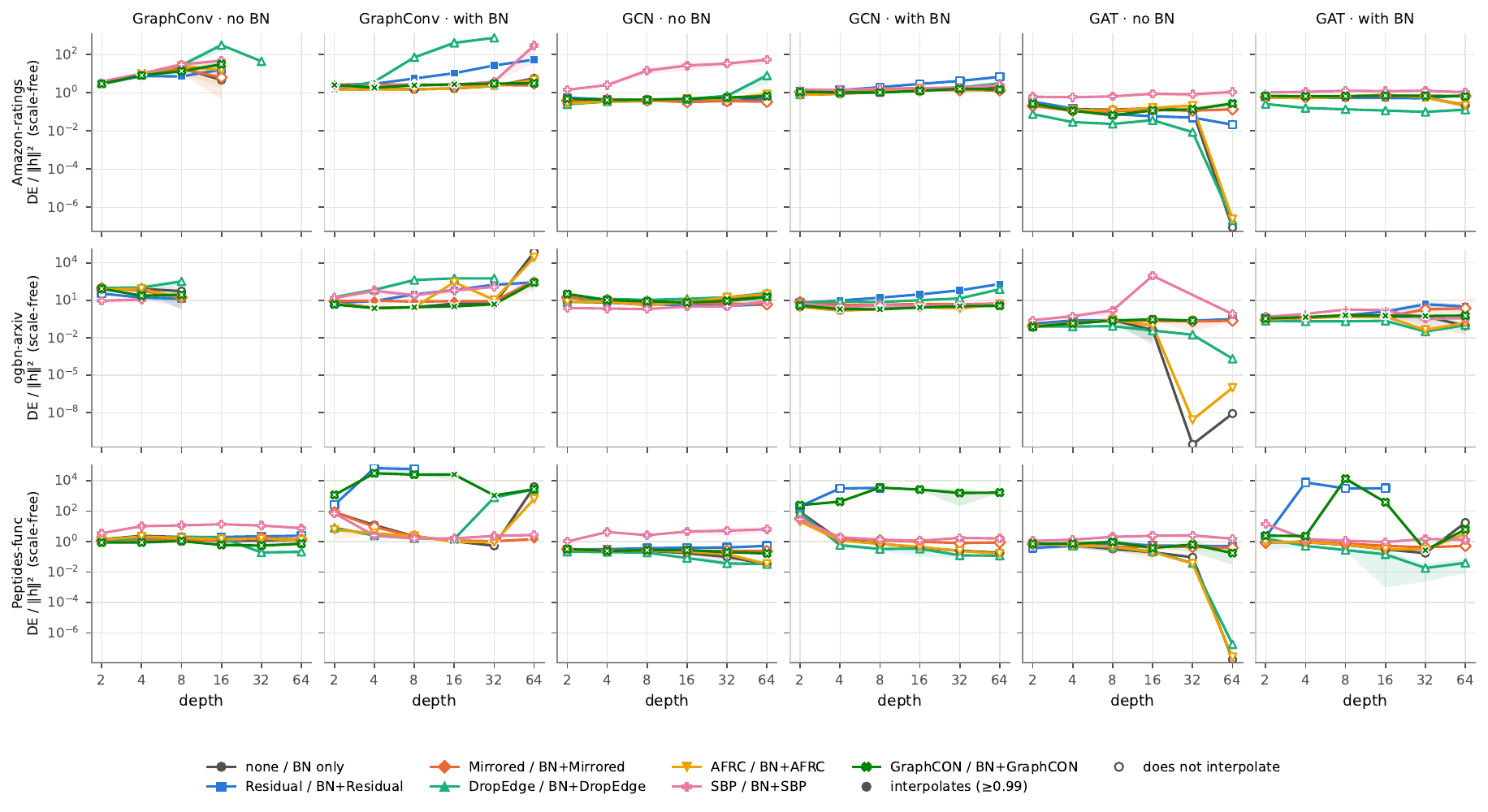}
  \caption{\textbf{Scale-free Dirichlet energy} DE$/\lVert h\rVert^2$ (log scale).}
  \label{fig:app-denorm}
\end{figure}

\begin{figure}[h]
  \centering
  \includegraphics[width=\linewidth]{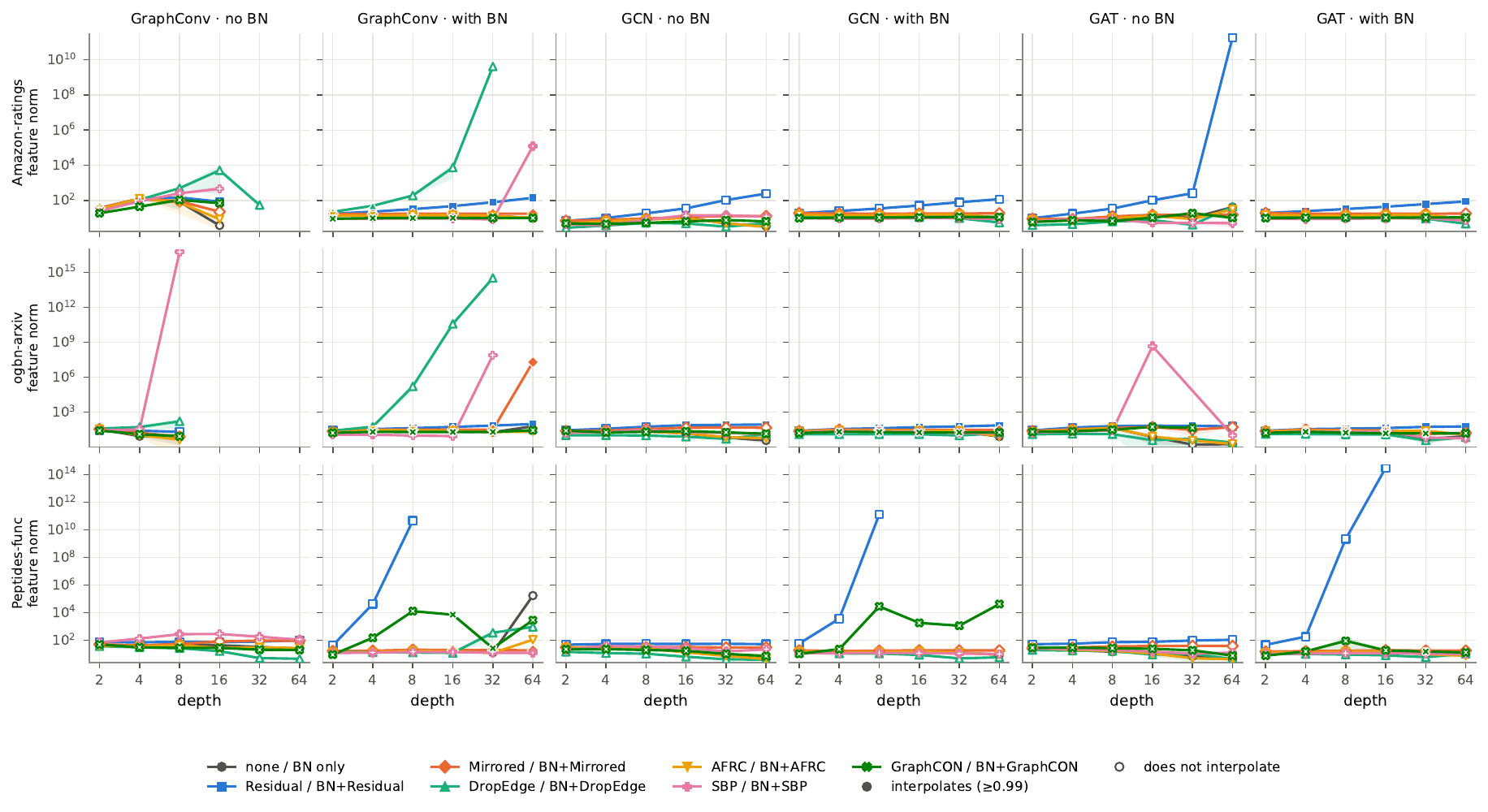}
  \caption{\textbf{Feature norm} (log scale). BN does not keep the norm bounded in general: 61 of 864 BN configurations reach a norm above $10^4$ or become non-finite, e.g.\ BN+Residual and BN+GraphCON on Peptides-func and BN+DropEdge on Amazon-ratings and ogbn-arxiv. Missing points are non-finite.}
  \label{fig:app-featnorm}
\end{figure}

Figures~\ref{fig:app-erank}--\ref{fig:app-featnorm} show each collapse metric against depth on the main datasets, with filled markers wherever the configuration interpolates.


\subsection{Failure-mode taxonomy}\label{app:regimes}
\begin{figure}[h]
  \centering
  \includegraphics[width=\linewidth]{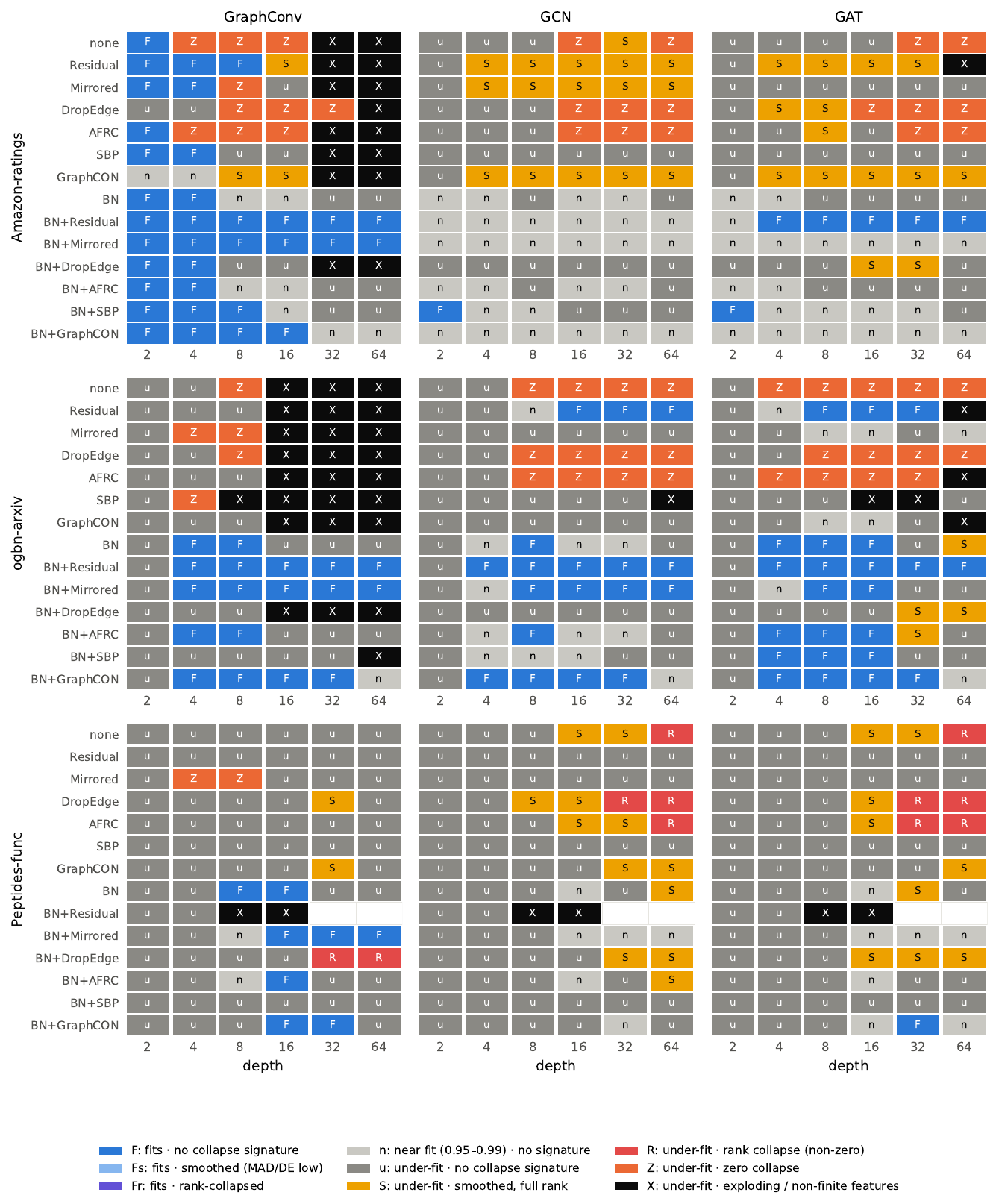}
  \caption{\textbf{Regime of each configuration}, main-datasets, $p=0$.}
  \label{fig:app-regime-focus}
\end{figure}

We assign every configuration (seed means) to one regime by the first matching rule. Configurations that interpolate are labeled \emph{F}, or \emph{Fr} / \emph{Fs} if they also carry a rank-collapse or smoothing signature. Configurations that do not interpolate are labeled, in order: \emph{X} exploding or non-finite (feature norm $>10^8$ or non-finite, or non-finite loss); \emph{Z} zero collapse (zero fraction $\geq0.5$ and at least 0.1 above its depth-2 value); \emph{R} rank collapse (effective rank $\leq3$ and at most half its depth-2 value); \emph{S} smoothed at full rank (MAD $<0.05$ or DE$/\lVert h\rVert^2<0.2$, at most half its depth-2 value); \emph{n} near fit (training accuracy $\geq0.95$); \emph{u} under-fit without a signature. The depth-relative condition prevents ordinary ReLU sparsity or architecture-level smoothing already present at depth 2 from being counted as a depth effect. Labels agree with the baseline in 92--99\% of configurations under ten alternative threshold settings.
Figure~\ref{fig:app-regime-focus} in the main text shows the main datasets.

\begin{figure}[h]
  \centering
  \includegraphics[width=0.85\linewidth]{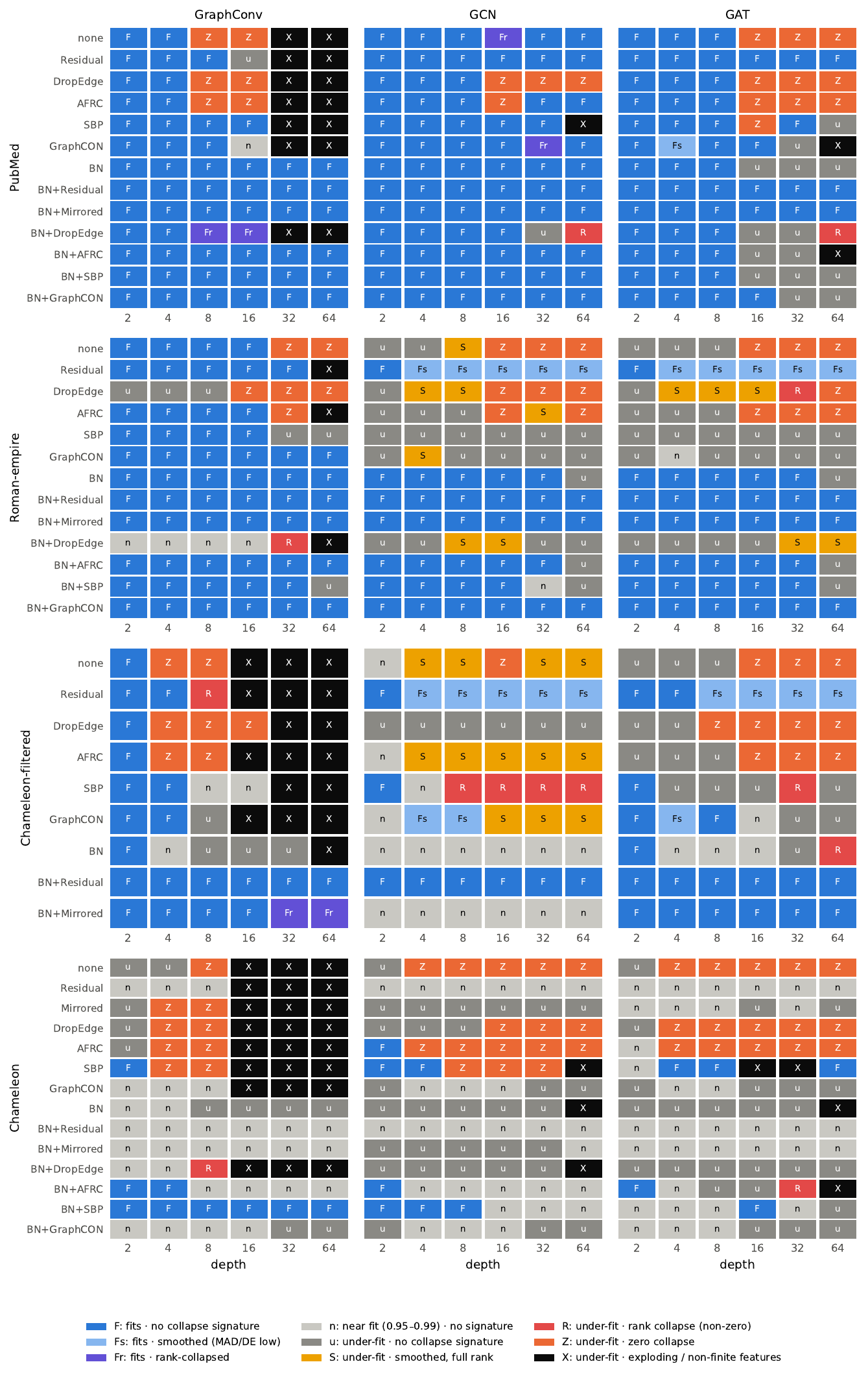}
  \caption{\textbf{Regime of each configuration}, PubMed, Roman-empire, Chameleon-filtered and Chameleon, $p=0$.}
  \label{fig:app-regime-appendix}
\end{figure}
\begin{figure}[h]
  \centering
  \includegraphics[width=\linewidth]{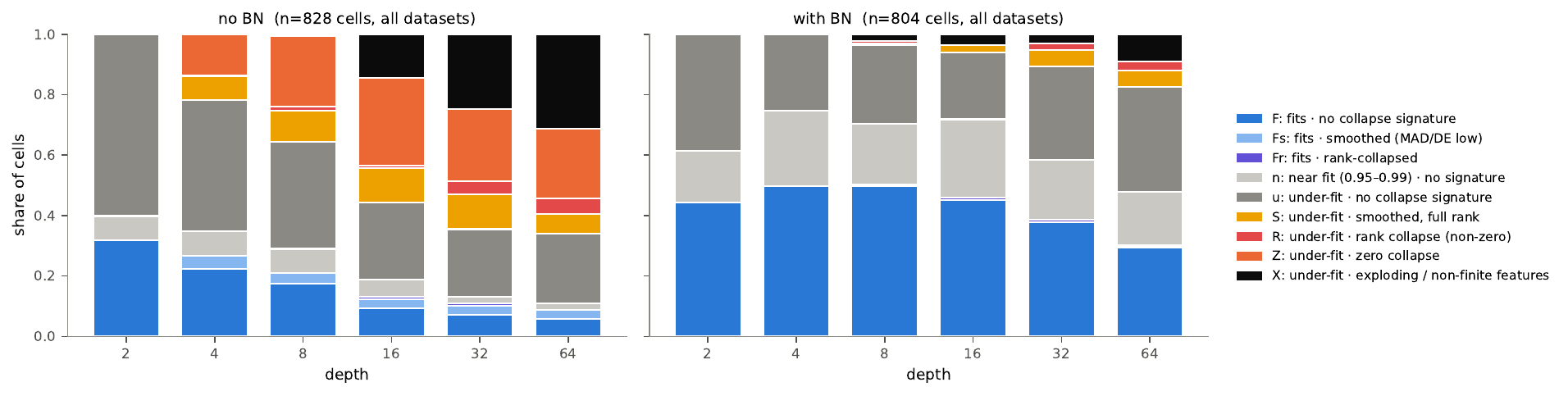}
  \caption{\textbf{Regime shares by depth}, all datasets, $p=0$, without and with BN.}
  \label{fig:app-regime-shares}
\end{figure}
\begin{figure}[h]
  \centering
  \includegraphics[width=0.85\linewidth]{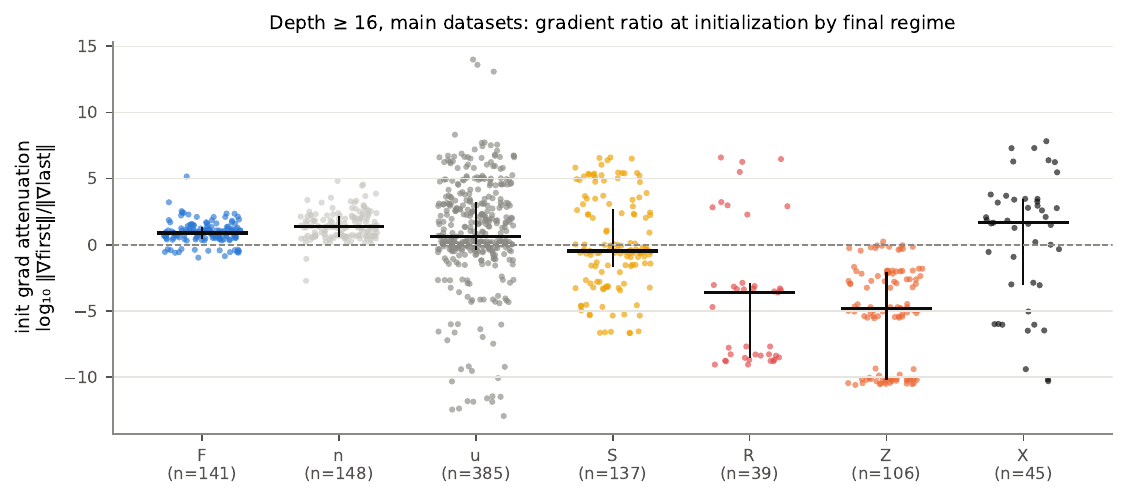}
  \caption{\textbf{Gradient ratio at initialization by final regime}, depth $\geq16$. $g_0$ for every run by the regime of its configuration. Zero collapse (median $g_0=-4.9$) and rank collapse ($-4.1$) both start from vanishing gradients; interpolating runs have $g_0\approx+1$.}
  \label{fig:app-regime-grad}
\end{figure}
\begin{figure}[h]
  \centering
  \includegraphics[width=\linewidth]{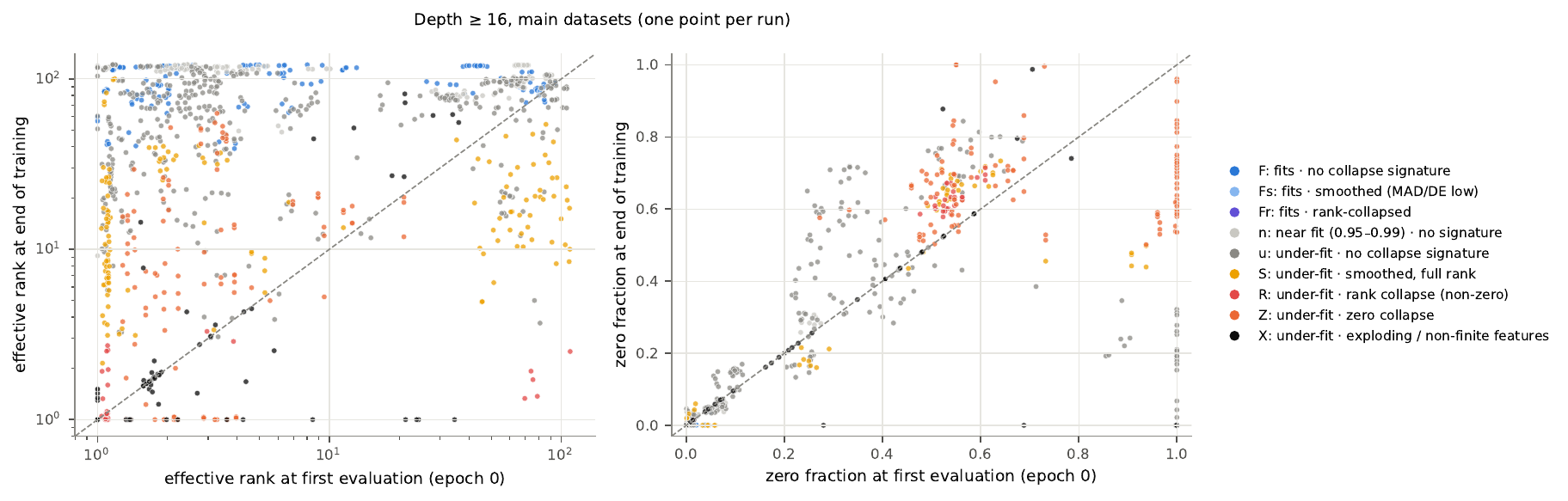}
  \caption{\textbf{Collapse metrics at the first against the last evaluation.} Effective rank and zero fraction at the first evaluation ($x$) against the end of training ($y$); points on the diagonal did not change during training.}
  \label{fig:app-collapse-timing}
\end{figure}

\subsection{Gradient profiles and collapse timing}
\begin{figure}[t]
  \centering
  \includegraphics[width=\linewidth]{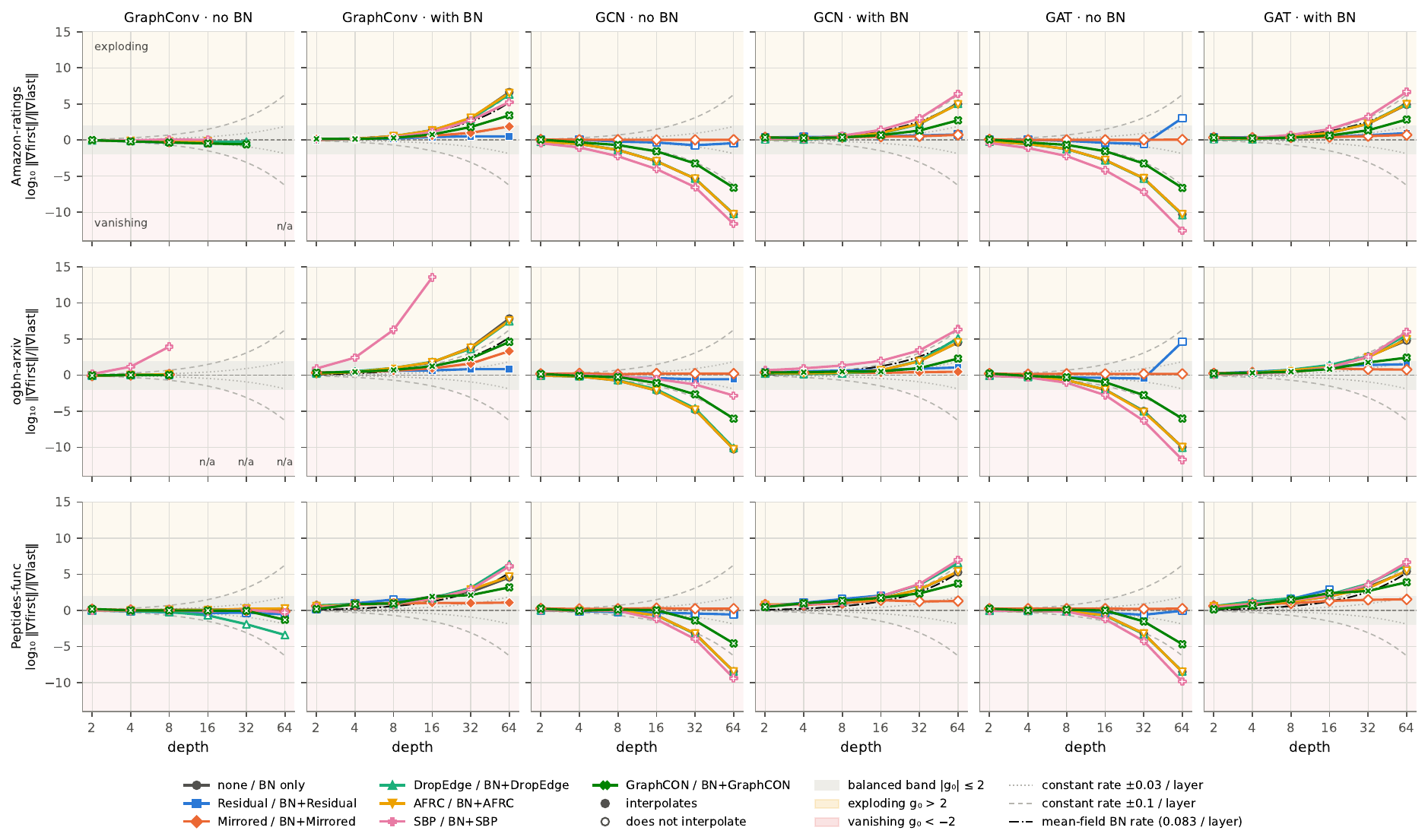}
  \caption{\textbf{Gradient ratio at initialization} $g_0=\log_{10}\lVert\nabla\text{first}\rVert/\lVert\nabla\text{last}\rVert$ against depth (seed mean). Filled markers: the configuration interpolates. Grey band: $|g_0|\le2$ (balanced). Below the band gradients vanish, above it they explode \citep{philipp2018exploding}. Dotted and dashed curves: constant rates of $\pm0.03$ and $\pm0.1$ orders of magnitude per layer \citep{schoenholz2017deep}. Dash-dotted: the mean-field rate for BN, $0.083$ per layer \citep{yang2019meanfield}. Without BN, GCN and GAT gradients vanish towards the input by up to $10^{-12}$ at depth 64, except with Residual. With BN alone they grow towards the input by $10^{4.5}$--$10^{8}$, close to the mean-field rate, and leave the band from depth 32. BN+Residual and BN+mirroed skips stay near $g_0=0$. n/a: no strategy has finite gradients (GraphConv without BN at depth 64 on Amazon-ratings and at depth $\geq16$ on ogbn-arxiv).}
  \label{fig:gradinit}
\end{figure}

Figure \ref{fig:gradinit}.

\section{Supplementary results for RQ3}\label{app:rq3}

\subsection{Depth beyond interpolation and test accuracy against depth}

\begin{table}[h]
  \centering\small
  \caption{\textbf{Test accuracy change from the shallowest to the deepest interpolating depth}, per dataset, for configurations that interpolate at $\geq2$ depths ($p=0$). Wilcoxon signed-rank test against zero, Holm-corrected. For Peptides-func, average precision replaces accuracy for both the interpolation threshold and $\Delta$test.}
  \label{tab:app-rq3}
  \begin{tabular}{lrrrc}
    \toprule
    dataset & configurations & median $\Delta$test & share $<0$ & $p_\mathrm{Holm}$ \\
    \midrule
    Amazon-ratings     & 11 & $+0.001$ & 0.45 & 1.0 \\
    ogbn-arxiv         & 16 & $+0.004$ & 0.31 & 1.0 \\
    Peptides-func (AP) & 3  & $+0.017$ & 0.00 & -- \\
    PubMed             & 39 & $-0.063$ & 0.85 & $<10^{-4}$ \\
    Roman-empire       & 25 & $-0.344$ & 1.00 & $<10^{-4}$ \\
    Chameleon-filtered & 12 & $+0.000$ & 0.50 & 1.0 \\
    Chameleon ($\tau=0.99$, rewiring only) & 5 & $+0.051$ & 0.20 & 1.0 \\
    Chameleon (ceiling-relative, 0.951) & 26 & $+0.004$ & 0.46 & 0.96 (unadj.) \\
    \bottomrule
  \end{tabular}
\end{table}

\textbf{Roman-empire negative effect.} All 25 configurations interpolate from depth 2 and lose test accuracy with depth. Degenerate fits do not explain this (excluding fits below the majority-class rate gives a median of $-0.32$), and neither does the choice of checkpoint ($-0.35$ at the minimum-validation-loss checkpoint) or smoothing alone. At depth 64, GCN and GAT with BN and an identity path are much less smoothed than with Residual alone (MAD $0.27$--$0.42$ against $0.01$--$0.02$) but generalize worse ($0.11$--$0.33$ against $0.41$--$0.47$). 
Our hypothesis, which we have not tested directly, is that deep unregularized models overfit on this dataset, rather than that depth itself is harmful.

\subsection{Test accuracy against depth}
\begin{figure}[ht]
  \centering
  \includegraphics[width=\linewidth]{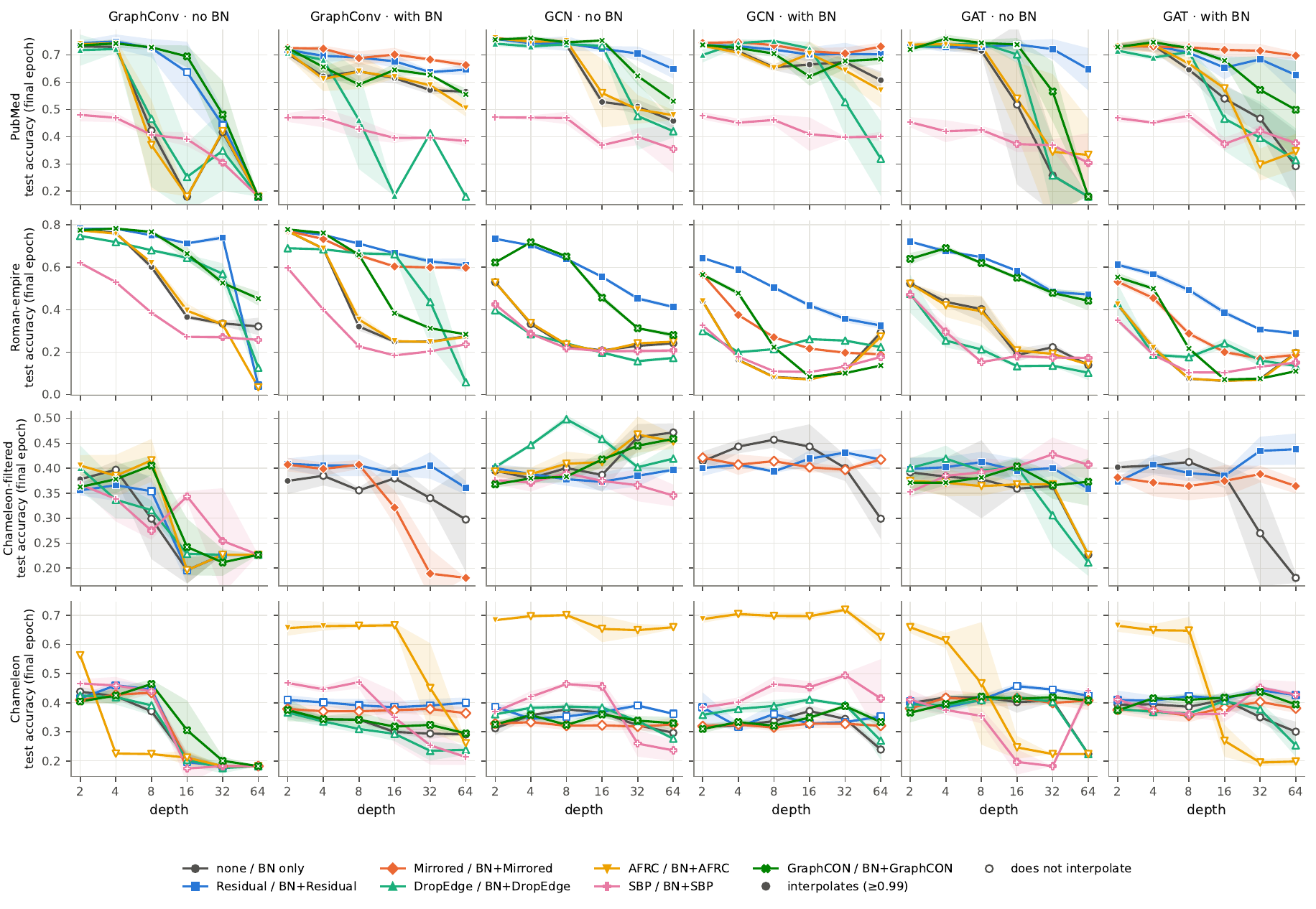}
  \caption{\textbf{Final test accuracy against depth, PubMed, Roman-empire, Chameleon-filtered and Chameleon}, $p=0$. Chameleon includes duplicate nodes which allows strategies that modify the graph (SBP, AFRC) to achieve higher test accuracies than other strategies. Layout as in Figure~\ref{fig:app-test-focus}.}
  \label{fig:app-test-appendix}
\end{figure}

Figure~\ref{fig:app-test-focus} in the main text shows the main datasets. Test accuracies for the supplementary datasets are shown here (Figure~\ref{fig:app-test-appendix}).

\section{Related work}\label{app:related}

\subsection{Training deep GNNs}
Depth in GNNs has been limited by oversmoothing~\citep{li2018deeperinsightsgraphconvolutional,Oono2020,rusch_survey_2023} and by optimization difficulties. Benchmarks of tricks for training deep GNNs find residual connections and normalization most effective~\citep{chen2022bagtrickstrainingdeeper}. Recent work argues that the failure of deep GNNs is mainly an optimization problem: \citet{park2025fallacy} attribute it to vanishing gradients and zero collapse and show that skip connections and BN resolve it, \citet{Park2025} analyse gradient oversmoothing and expansion, and \citet{Keriven2025} show that oversmoothing also acts on the backward pass. Rank-based views~\citep{roth2023rank,zhang2025rank} argue for rank rather than energy as the measure of collapse. Our study complements these works with a large controlled grid, an outcome-level measure of trainability, and gradient measurements at initialization.

\subsection{Double descent and the modern regime}
\textbf{\citet{belkin_reconciling_2019}:}
Their major finding is the presence of inductive bias, which in Neural Networks (NNs) is created by the optimization technique through SGDs, by regulation towards so-called minimum-norm-solutions. Belkin's basis of SGD's going towards min-norm is from the paper "Implicit Regularization in Matrix Factorization" by \citet{matrixfactorization} This serves as significant empirical and theoretical evidence.
\citet{belkin_reconciling_2019}'s main finding is the proposition through their empirical results and others' that larger, complex models are easier to optimize as "local methods, such as SGD, converge
to global minima of the training risk in over-parametrized regimes" - while still getting better test risk. This opened the possibility of "large interpolating models can have low test risk and be easy to optimize at the same time, in particular
with SGD " - having large practical use case. This has empirically been proven by a multitude of papers, for example, the work of \citet{nakkiran_deep_2019} directly builds upon and verifies Belkin's work.

\textbf{\citet{nakkiran_deep_2019}:}
Our work is closely motivated by this work. This is likely the most pronounced and first large-scale empirical study on Double Descent \& overparameterization in the context of Deep Learning (DL). Besides showcasing Double Descent in Resnets and Transformers, and the fact that overparameterization enhances test performance both epoch- and model-complexity-wise, their work introduced the hypothesis: Effective Model Complexity (EMC). The theoretical framework of the modern view of relative model complexity. This is in direct opposition to the Bias-variance-tradeoff, classic view, where models are limited to a sweet spot between under- and over-fitting. Their hypothesis is proposed as a universal "law" of model behavior under training, though only empirically tested in the DL domain. \citet{shi2024homophily} have built on this towards GNNs with limited scope and success.
The modern regime proposed is split into three stages of relative model complexity: Under-parameterized (high bias, cannot fit training set),
Critical/interpolation (train error $\approx$ 0 first time, unknown test error behavior) \& Over-parameterized (train error 0, capacity further increased, test performance monotonously decreasing compared to the past two regimes.)
Nakkiran et al. find the DL networks tested to fit under their hypothesis; larger networks allows for overparameterized models enhancing model test performance by both training for more epochs and over enlarging model complexity explicitly - positive overparameterization. 

\textbf{\citet{shi2024homophily}:}
Shi et al. is the first (to the best of our knowledge) to study Double Descent in the context of GNNs, though in limited scale and diversity. The work utilized random matrix theory to recreate the double descent phenomena in GNNs. The paper acknowledges two key domain-specific issues within GNNs: heterogeneity and oversmoothing, which are both related to the message-passing algorithm.
Heterogeneity is due to data being heterogeneous, often by having different edges and oversmoothing due to continuous aggregation of neighbor nodes. Their paper proposes relative model complexity, which isolates from oversmoothing issues, by using shallow GNNs, but instead varies the dataset size to tune model complexity - A clever method building on the fundamentals of the effective model complexity (EMC) hypothesis.
One major drawback by an implicit, relative model complexity is it does not tackle the oversmoothing issue which real-world models are affected by. Making it somewhat synthetic/a lab test, their findings do not research or use the upsides of better generalization from positive overparameterization.
Though their ability to show results of the critical regime under EMC and Double Descent in GNNs, by increasing relative model complexity in heterogeneous datasets, is an important step in the possibility and potential of overparameterized GNNs.

\subsection{Overparameterization in neural networks}
\label{sec:A_Overparameterization}

Overparameterization is a large part of the main paper, this section contextualizes literature of various causes of overparameterization in both DL and GNNs and how this is tied to literature improving generalization - An optimistic outlook of our contribution.

Overparameterization is described by \citet{ONETO2023126227} to be an increase in generalization performance when the number of parameters is above the interpolation threshold. This definition aligns well with current literature and is well described in the context of DL~\citep{NEURIPS2022_69a07672,NEURIPS2022_f115f619,NEURIPS2022_690ddbee,nakkiran_deep_2019,NEURIPS2022_94b472a1,pmlr-v139-min21c,pmlr-v97-allen-zhu19a,JMLR:v22:20-603,arora2019fine,jacot2018neural,allen2018learning,duzgun2024how,models2020mathematical}.
The traditional bias-variance tradeoff has been reconceptualized~\citep{dar2021farewell}, as both bias and variance can simultaneously decrease with increased parameters in overparameterized regimes, contradicting classical statistical learning assumptions~\citep{belkin_reconciling_2019,nakkiran_deep_2019,nakkiran2021optimalregularizationmitigatedouble}.
Large-scale empirical validation across architectures confirms that overparameterized models exhibit sophisticated implicit regularization through SGD's structured noise effects~\citep{zhang2017understandingdeeplearningrequires} and internal ensemble mechanisms leading to improved generalization.
While these phenomena have been extensively documented in transformers and CNNs, Graph Neural Networks exhibit unique domain-specific behaviors where homophily levels, smoothing and graph structure provide natural implicit regularization through message passing dynamics.
Graph research related to overparameterization \& learning dynamics are limited, there is some~\citep{DONGHI2024128281,LIN202377,yang2024graphneuralnetworkslearn}.
Recent work demonstrates that double descent  in GNNs, related to overparameterization and learning behavior, is modulated by graph properties and can be predicted through spectral analysis, although oversmoothing remains a critical impediment to achieving positive overparameterization effects~\citep{shi2024homophily}.

\textbf{Bias-Variance Trade-off: }

Mathematically, bias and variance can be formally decomposed using Mean Squared Error (MSE)~\citep{yang2020rethinkingbiasvariancetradeoffgeneralization}:
\[
\mathbb{E}\left[(y - \hat{f}(x))^2\right] = \text{Bias}[\hat{f}(x)]^2 + \text{Var}[\hat{f}(x)] + \sigma^2
\]
New research in recent years has shown contradictions to the trade-off~\citep{dar2021farewell,yang2020rethinkingbiasvariancetradeoffgeneralization}, which involves techniques like implicit regularization \& implicit ensemble.
Where bias shows systematic mistakes caused by oversimplifying assumptions, variance shows how sensitive the model is to changes in the training data, and \(\sigma^2\) shows noise that can't be reduced. Fundamentally, Bias-variance can be seen in the light of effective \& relative model complexity, which is commonly seen in the literature, for example, \citet{nakkiran_deep_2019,shi2024homophily}. It's closely tied to statistical uncertainty research of epistemic \&  aleatoric uncertainty addressed in~\citep{H_llermeier_2021,smith2025rethinkingaleatoricepistemicuncertainty}. Recent works including the work of \citet{liu_double_2021} have expanded this decomposition, providing theoretical insights into generalization behaviors and suggesting that variance plays a critical role in phenomena observed in complex models, increasing generalization. These findings lay the groundwork for extending such analyses to Graph Neural Networks (GNNs), fostering deeper theoretical understanding across diverse machine learning architectures.

\textbf{SGD and Implicit Regularization: }

A key property of SGD is its tendency to converge toward \textit{minimum-norm solutions}~\citep{hochreiter_flat_1997} that not only minimize training loss but also have lower complexity~\citep{matrixfactorization,zhang2017understandingdeeplearningrequires,pmlr-v139-min21c,pmlr-v97-allen-zhu19a,NEURIPS2021_bcb41ccd,pmlr-v119-mulayoff20a}. In overparameterized linear models, this corresponds to the solution with the smallest \( \ell_2 \) norm:
\[
\min_w \|w\|^2 \quad \text{subject to } X w = y,
\]
which is obtained by the Moore-Penrose pseudoinverse: \( w^* = X^+ y \)~\citep{hegde2022implicit,tibshirani2023ridgeless}. When initialized at or near zero, gradient descent (GD) and SGD naturally converge to this solution~\citep{zhang2017understandingdeeplearningrequires,soudry2018implicit}.

This implicit bias generalizes beyond linear models. In deep linear networks, SGD tends to find low-rank solutions whose effect strengthens with network depth and affected by learning rate~\citep{smith2021origin,beneventano2024neural}. As shown by \citet{arora_implicit_2019}, increasing depth slows down smaller singular values and accelerates larger ones, aligning with a low-rank preference. In nonlinear settings, SGD favors flatter minima (regions of the loss surface with low curvature) which are associated with better generalization. However, Sekhari et al. suggest that implicit regularization is not the sole explanation~\citep{sekhari2021sgd}.

Recent work by \citet{arora_implicit_2019}, \citet{neyshabur_implicit_2017} and \citet{matrixfactorization} highlights how this phenomenon, termed \textit{implicit regularization}, explains why deeper or overparameterized networks can still generalize well despite their high capacity. Gunasekar's singular value decomposition (SVD)-based analyses show that deeper models emphasize fewer, stronger directions in parameter space, effectively compressing the learned representations.
These findings suggest that the trajectory induced by SGD plays a critical role in shaping learning \& generalization. A recent study by \citet{yang2024graphneuralnetworkslearn} introduces \textit{kernel-graph alignment} phenomenon, affected by SGD, to explain why the learned GNN functions generalize in the overparameterized regime.

\textbf{Implicit Ensembling in Large Models: }
Ensembling has long been a standard technique in machine learning for improving generalization and reducing epistemic uncertainty by aggregating predictions from multiple models. In classification tasks, this typically involves majority vote, while in regression, averaging or weighted averaging is used. High disagreement among ensemble members signals epistemic uncertainty, which often stems from limited data~\citep{kirsch_implicit_2024}.

Recent findings by \citet{kirsch_implicit_2024} reveal that large neural networks inherently behave like ensembles, with complex models implicitly composed of smaller sub-models. This structure explains the observed collapse of epistemic uncertainty in overparameterized models. Each layer or group of neurons can be viewed as contributing to a hierarchical ensemble in large DL models, leading to better robustness and generalization, key characteristics of the overparameterized regime. 

This implicit ensembling helps explain phenomena like improved performance beyond the interpolation threshold. It aligns with results of \citet{ghojogh_theory_2019} \& \citet{frankle2019lottery}, who highlight the ensemble-like behavior of large models and their role in reducing variance. Furthermore, \citet{belkin_reconciling_2019} draw connections between ensembling and the bias-variance trade-off, reinforcing the view that implicit ensemble effects are foundational to understanding generalization in modern overparameterized models.
A recent model architecture, Two-Level GNN~\citep{ai_two-level_2024} of emergent, implicit sub-models ensembled by having parallel node-level and a subgraph-level GNN by attention weighting, both explicitly and implicitly uses the properties of this phenomenon with promising results.



\end{document}